\documentclass[11pt]{article}
\usepackage[margin=1in]{geometry}
\usepackage[T1]{fontenc}
\usepackage{times}
\usepackage{amsmath,amssymb,amsfonts,mathtools,amsthm}
\usepackage{booktabs,multirow,makecell}
\usepackage{graphicx,subcaption}
\usepackage{xcolor}
\usepackage{placeins}
\usepackage{tikz}
\usetikzlibrary{arrows.meta,positioning,fit,backgrounds,shapes.geometric,calc}
\usepackage{pgfplots,pgfplotstable}
\usepgfplotslibrary{groupplots,fillbetween}
\pgfplotsset{compat=1.18}
\usepackage{algorithm}
\usepackage[noend]{algpseudocode}
\usepackage[numbers,sort&compress]{natbib}
\usepackage[colorlinks=true,citecolor=blue!60!black,linkcolor=blue!60!black,urlcolor=blue!60!black]{hyperref}
\usepackage[capitalise,noabbrev]{cleveref}

\definecolor{expBlue}{HTML}{0072B2}
\definecolor{expOrange}{HTML}{D55E00}
\definecolor{expGreen}{HTML}{009E73}
\definecolor{expGray}{HTML}{4B5563}
\pgfplotsset{
  experiment axis/.style={
    grid=major,
    major grid style={black!14},
    tick align=outside,
    label style={font=\scriptsize},
    tick label style={font=\scriptsize},
    legend style={font=\scriptsize}
  },
  experiment interval/.style={error bars/y dir=both,error bars/y explicit}
}



\makeatletter\@secpenalty=0\makeatother

\newtheorem{theorem}{Theorem}
\newtheorem{proposition}[theorem]{Proposition}
\newtheorem{lemma}[theorem]{Lemma}
\newtheorem{corollary}[theorem]{Corollary}
\newtheorem{definition}{Definition}

\newcommand{\E}{\mathbb{E}}
\newcommand{\R}{\mathbb{R}}
\renewcommand{\Pr}{\mathbb{P}}
\newcommand{\cA}{\mathcal{A}}
\newcommand{\cS}{\mathcal{S}}

\newcommand{\cM}{\mathcal{M}}

\newcommand{\KL}{\mathrm{KL}}
\newcommand{\TV}{\mathrm{TV}}

\newcommand{\pistar}{\pi^{\star}}

\newcommand{\pihat}{\hat{\pi}}
\newcommand{\rstar}{r^{\star}}

\newcommand{\Ccov}{C_{\mathrm{cov}}}
\newcommand{\ebar}{\bar{\varepsilon}}
\newcommand{\ebarsh}{\bar{\varepsilon}^{\mathrm{sh}}}
\newcommand{\ebarord}{\bar{\varepsilon}^{\mathrm{ord}}}
\newcommand{\eprm}{\varepsilon_{\mathrm{prm}}}
\newcommand{\Fpi}{\mathrm{F}_{\Pi}}
\newcommand{\Fpiord}{\mathrm{F}_{\Pi}^{\mathrm{ord}}}
\newcommand{\Bpi}{\mathcal B_{\Pi}}
\newcommand{\dpi}[1]{d_{h}^{#1}}
\newcommand{\proc}{\mathrm{proc}}
\newcommand{\out}{\mathrm{out}}

\title{The Price of Imperfect Process Rewards:\\Bias Floors and Finite-Budget Reversals}

\author{
  Yunhe Li\textsuperscript{1,*}, Yuke Wang\textsuperscript{1,2,*},
  Mengzhe Ruan\textsuperscript{3}, Hao Shi\textsuperscript{4},\\
  Congliang Chen\textsuperscript{2}, Linqi Song\textsuperscript{1,\textdagger}\\[0.5em]
  {\normalsize\textsuperscript{1}City University of Hong Kong\quad
  \textsuperscript{2}Shenzhen Loop Area Institute}\\
  {\normalsize\textsuperscript{3}Ant Group\quad
  \textsuperscript{4}Tsinghua University}
}

\date{}

\begin{document}

\maketitle

\begingroup
\renewcommand{\thefootnote}{\fnsymbol{footnote}}
\footnotetext[1]{Equal contribution.}
\footnotetext[2]{Corresponding author.}
\endgroup

\begin{abstract}
A learned process reward model (PRM) provides feedback at each step, whereas
its reward estimates may be inaccurate, which can lead to suboptimal policies.
We compare policy learning from a fixed PRM with learning from unbiased outcome
feedback under the same downstream rollout budget. On task families where
the PRM preserves most preferences, we establish a reversal through matching
bounds: process feedback has lower minimax regret at small positive budgets,
while outcome feedback has lower minimax regret at large budgets. With an
unknown transition model, the minimax regret of the process learner decreases
toward an exact bias floor. Our lower bound accounts for the transition
estimation error, establishing the reversal even when actions have an
arbitrarily small effect on transition probabilities. In the known-transition
family, for trajectories of $H$ steps, the crossover budget scales as
$\Theta(H^2/b^2)$ for the largest process regret $b$ over a range of per-stage
reward gap. For finite tabular MDPs with compact convex occupancy sets, we give
exact bounds on the loss in cumulative true reward under policy comparisons
with a specified tolerance in PRM value. These bounds account for potential
shaping and reward scale, and policy constraints can make these class-specific
certificates arbitrarily smaller than the corresponding global STARC
guarantees. For a weighted combination of process and outcome rewards, the
bias term in the regret bound is proportional to the PRM weight. Our tabular
experiments vary PRM accuracy at a fixed true reward, examining how horizon
length and transition estimation affect policy regret.
\end{abstract}

\section{Introduction}
\label{sec:intro}

Reinforcement learning with verifiable rewards (RLVR) uses a terminal verifier to evaluate completed responses. This signal provides little direct guidance about which intermediate decisions contributed to success~\citep{deepseek2025r1,shao2024deepseekmath}. Learned process reward models (PRMs) provide feedback at each step and can guide policy optimization in long reasoning tasks~\citep{lightman2023verify,uesato2022solving,wang2024mathshepherd}. Existing theory compares the statistical efficiency of per-step and terminal feedback~\citep{chen2025outcome,jia2025verify}. Evaluations on ProcessBench reveal limitations in PRMs' ability to identify erroneous steps in mathematical reasoning~\citep{zheng2024processbench}.
The value of these intermediate scores depends on how they guide policy learning. Systematic overvaluation of particular steps by a PRM can steer policy optimization toward those steps, thereby altering the distribution of subsequent trajectories. Errors that appear small in isolated evaluations can hence have a larger effect on true performance~\citep{pan2022misspecification,gao2023scaling,laidlaw2024occupancy}.

We compare two downstream training protocols on the same task family under a common rollout budget. The process learner uses a fixed PRM, while the outcome learner receives an unbiased terminal observation for each trajectory. The budget excludes the data used to train the PRM. We ask which protocol achieves lower  policy regret as the training budget grows.
When the transition model is unknown, both learners estimate how actions affect state transitions by collecting trajectories. For the process learner,  more rollouts cannot help distinguish between different preferences of the true reward  and the PRM. Outcome feedback can resolve this ambiguity, whereas each observation provides less  guidance about intermediate decisions. The lower  policy regret of the process learner  can therefore persist until the outcome learner estimates reward preferences more accurately than the PRM.

\begin{figure*}[t]
    \centering
    \IfFileExists{PRM_AB.pdf}{%
      \includegraphics[width=0.92\textwidth]{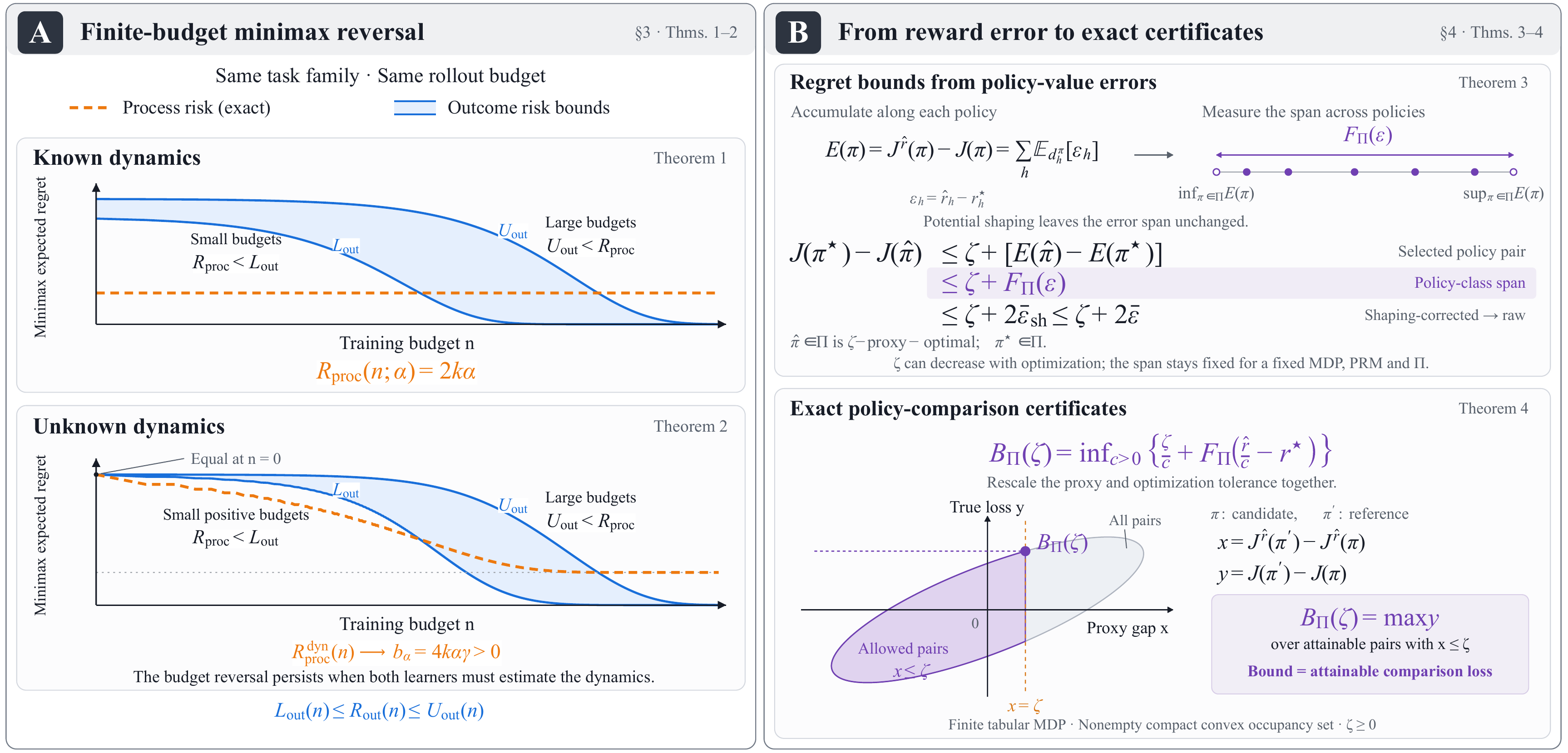}%
    }{%
      \PackageWarningNoLine{paper}{PRM_AB.pdf not found; using a figure placeholder}%
      \fbox{\parbox[c][175.19bp][c]{\dimexpr0.92\textwidth-2\fboxsep-2\fboxrule\relax}{%
        \centering Missing figure: \texttt{PRM\_AB.pdf}}}%
    }
    \caption{\textbf{Theoretical overview.} (A) On the constructed task families, the process--outcome comparison reverses with rollout budget. (B) The fixed-PRM bound and the exact scaled loss.}
    \label{fig:theoretical_overview}
\end{figure*}

We construct task families in which the PRM preserves most local preferences with the true reward and reverses some at unknown stages. With an unknown transition model, both learners estimate how actions affect state probabilities. The policy regret of the process learner decreases toward a nonzero bias floor as these estimates improve, while outcome learning eventually achieves lower regret. In section~\ref{sec:reversal}, we  prove strict minimax comparisons at small and large budgets on the same task family. 
The bounds include a common term for errors in estimating the transition model. The
reversal holds even when actions have an arbitrarily small effect on transition probabilities.

We relate the bias floor to reward error through the span of accumulated error over the policy class, denoted by $\Fpi$ (Section~\ref{sec:floor}). A common shift in all policy values preserves their ordering, whereas unequal errors can make a policy with lower true return optimal under the PRM. The resulting bounds separate policy optimization error under the PRM from the loss caused by incorrect reward preferences. Potential shaping and positive scaling preserve policy ordering~\citep{ng1999policy,gleave2021epic,skalse2023invariance}, hence we account for both when comparing rewards. For finite tabular MDPs with compact convex occupancy sets, we optimize the bound over positive PRM scales to obtain the maximum true-return loss allowed by an approximate PRM comparison.
The hybrid objective combines process and outcome feedback, and the bias term in its regret bound is proportional to the PRM weight (Section~\ref{sec:joint}). The experiments examine how PRM accuracy, horizon, and transition estimation affect the learning curves (Section~\ref{sec:experiments}). Figure~\ref{fig:theoretical_overview} summarizes the finite-budget reversal, exact policy-comparison certificates, and the effect of policy constraints.

Our contributions are summarized as follows.
\begin{itemize}
\item We prove that process feedback has lower minimax regret at small budgets, while outcome feedback has lower regret at large budgets. On the same task families with informative, imperfect PRMs, we give matching crossover bounds and characterize the exact bias floor under unknown transition model.
\item We derive exact policy-comparison certificates for a specified policy class and PRM tolerance. They account for reward scale and potential shaping. Under policy constraints, they can be arbitrarily smaller than the corresponding global STARC guarantee even with bounded coverage ratios, while under the full class and zero tolerance they remain within a constant factor of the return-span normalization.
\item We give regret guarantees for hybrid training with process and outcome feedback. The bias term is proportional to the PRM weight, and our budget-dependent hybrid learner achieves lower mean regret than both single-signal estimators on the fixed task used in our experiments.
\end{itemize}

\section{Related Work}
\label{sec:related}

Process reward models learn to score individual reasoning steps using step-level supervision~\citep{lightman2023verify,uesato2022solving,wang2024mathshepherd}. ProcessBench evaluates whether models can identify the first erroneous step in a solution or determine that all steps are correct~\citep{zheng2024processbench}. For policy optimization, \citet{setlur2024rewarding} assign step rewards based on changes in the probability of a correct final answer under a separate prover policy. PURE uses min-form credit assignment to reduce reward hacking during PRM-guided training~\citep{cheng2025stop}, while PRPO and PROGRS combine process and outcome signals~\citep{ding2026prpo,rezaei2026progrs}. \citet{rohatgi2026taming} analyze test-time sampling with imperfect process verifiers. For a broader review of credit assignment in reinforcement learning for LLMs, see \citet{caa2026survey}.

Prior work studies RL with cumulative rewards or losses for each trajectory~\citep{efroni2021trajectory,cohen2021aggregate} and binary episode labels~\citep{chatterji2021once}. In offline RL, \citet{jia2025verify} compare total-reward feedback with true per-step rewards under reward realizability and state-action coverage. They show that outcome supervision is statistically no harder than process supervision, up to polynomial factors in the horizon. \citet{chen2025outcome} give online learning guarantees for outcome feedback and establish statistical separations from per-step reward feedback. \citet{huang2025imperfect} use imperfect reward models to improve sample efficiency in KL-regularized contextual-bandit RLHF. For data collection, their transfer procedure selects among source policies and a policy fitted to the preference data collected so far. Our minimax comparison identifies the budget ranges in which process or outcome learning has lower regret, including when both learners must estimate the transition dynamics.

Policy optimization can increase the expected proxy return while reducing the expected true return~\citep{pan2022misspecification,gao2023scaling}. \citet{fluri2025perils} show that distribution shift can produce high policy regret despite low reward error under the data distribution. In preference-based learning, \citet{zhu2023principled} and \citet{zhan2023provable} derive policy guarantees under coverage assumptions, while \citet{huang2024chipo} use regularization to control overoptimization. \citet{laidlaw2024occupancy} analyze occupancy-measure regularization when proxy and true rewards are correlated under a reference policy. \citet{shang2026beneficial} categorize reward errors by how they affect improvements in true return during policy-gradient learning. Our certificates measure how accumulated reward error affects comparisons within a policy class.

Potential-based reward shaping redistributes rewards across stages while preserving optimal policies~\citep{ng1999policy}. EPIC compares rewards up to shaping and positive scaling~\citep{gleave2021epic}, and DARD incorporates transition dynamics into the comparison~\citep{wulfe2022dard}. STARC gives a general family of normalized reward distances with upper and lower bounds on worst-case regret~\citep{skalse2023starc}. For compact convex occupancy sets in finite tabular MDPs, our certificate gives the maximum loss in expected true return allowed by an additive tolerance in PRM value comparisons. Policy constraints can then yield sharper guarantees than comparisons over the full policy class.

\section{Preliminaries}
\label{sec:setup}

In this section, we introduce the MDP framework and the two feedback protocols considered in this paper. We then define the policy regret  and explain how the learning problem changes depending on whether the transition model is known.

\subsection{MDP Setup and Feedback Protocols}


A Markov decision process (MDP) is specified by the tuple $\cM=(\cS,\cA,H,\{P_h\},\{\rstar_h\},\rho)$~\citep{puterman1994markov}.
Here, $\cS$ is the state space, $\cA$ is the action space, and $H$ is the horizon.
For each stage $h\in\{1,\ldots,H\}$, $P_h(\cdot\mid s,a)$ denotes the transition model, and $\rstar_h:\cS\times\cA\to[0,1]$ is the expected true reward for that state--action pair.
The distribution $\rho$ specifies how the initial state is sampled.
A trajectory $\tau=(s_1,a_1,\ldots,s_H,a_H,s_{H+1})$ records the sequence of states and actions in a rollout, including the final state $s_{H+1}$, which is the deterministic terminal state. We define the cumulative reward along the trajectory as $R(\tau)=\sum_{h=1}^H r_h(s_h,a_h)$ under some reward model $r:\cS\times\cA\to[0,1]$, which can be the true reward or any other learned reward model.
A Markov policy $\pi=\{\pi_h\}_{h=1}^H$ is a sequence of maps $\pi_h:\cS\to\Delta(\cA)$, where $\Delta(\cA)$ denotes the space of probability distributions over actions. 
Starting from $s_1\sim\rho$, a trajectory is generated by sampling $a_h\sim\pi_h(\cdot\mid s_h)$ and then $s_{h+1}\sim P_h(\cdot\mid s_h,a_h)$ at each stage.
Given a policy $\pi$, we denote the expected cumulative reward by:
\begin{equation}
    J^{r}(\pi) = \E_{\tau\sim\pi}[R(\tau)]
    = \sum_{h=1}^{H}\E_{(s,a)\sim \dpi{\pi}}[r_h(s,a)],
    \label{eq:value}
\end{equation}
where $\dpi{\pi}$ is the state--action occupancy distribution at stage $h$, with $\dpi{\pi}(s,a):=\Pr^{\pi}(s_h=s,a_h=a)$. 
We abbreviate $J^{\rstar}(\pi)$ as $J(\pi)$ and assume that an optimal policy $\pistar\in\arg\max_\pi J(\pi)$ exists. We also  assume that $R(\tau) \in[0,1]$ for any trajectory.

In this paper, we focus on two feedback protocols in reinforcement learning: outcome feedback and process feedback.
Outcome reward provides feedback for a completed trajectory~\citep{jia2025verify}.
The learner observes the pair $(\tau,Y)$, where $Y\in[0,1]$ is a single value of the outcome reward received after the final step.
We allow this observation to be noisy and assume $\E[Y\mid\tau]=R(\tau)$, with $Y=R(\tau)$ in the noiseless case.
Thus, the expected outcome reward is equal to the policy's expected cumulative true reward, i.e., $\E_{\pi,Y}[Y]=J(\pi)$.
Under the process feedback protocol, the learner has access to a fixed learned PRM $\hat r=\{\hat r_h\}$. 
The PRM provides a reward at each step. For complex multi-step reasoning tasks, this finer-grained feedback can help identify suboptimal decisions and guide corrections to intermediate errors, even when the reasoning leads to a correct final answer~\citep{lightman2023verify,uesato2022solving,wang2024mathshepherd}.

In practice, a learned PRM generally includes estimation errors.
Summation-based credit assignment can exacerbate reward hacking in PRM-guided policy optimization~\citep{cheng2025stop}. The relevant error is the deviation of the additive reward used for policy optimization from the true reward:
\begin{equation}
    \hat r_h(s,a) = \rstar_h(s,a) + \varepsilon_h(s,a),\qquad \varepsilon_h:\cS\times\cA\to\R.
    \label{eq:prm_error}
\end{equation}
We measure the downstream training budget $n$ by the number of complete trajectories collected for policy learning, excluding the data used to train the PRM. The PRM will remain fixed throughout policy training.

\subsection{Policy Regret and Training Budget}


We measure performance by the expected policy regret $\E[J(\pistar)-J(\pihat)]$, where the expectation is taken over the training data and any randomization. 
At the same budget $n$, we compare the two feedback protocols through their minimax risk on the same task family. For a fixed learning algorithm, the worst-case risk is the largest expected regret
over the tasks in that family. We then minimize this worst-case expected regret over all learning algorithms
allowed by the protocol and budget.
The learning problem also depends on whether the transition model $\{P_h\}$ is known.  With known transition dynamics, the trained PRM is enough to select a PRM-optimal policy before collecting
a subsequent policy-training trajectory for the process learner. 
With unknown transition dynamics, the transition model  is not available to the learners.  A trained PRM
may assign a high reward to a state while leaving the learner uncertain about which action is most
likely to reach it. 
 The
outcome learner receives outcome feedback from which it can learn the true reward preferences.

\section{Process and Outcome Learning}
\label{sec:reversal}

The fixed PRM supplies the process learner with step-level reward information before downstream training begins. We construct task families to determine how the value of this information changes with the training budget, first with known transitions and then with unknown transitions.

\subsection{Learning with Known Transition Model}
\label{sec:finite_budget}

To isolate the role of reward information, consider an action-independent chain with $H\ge4$ binary decisions $x_h\in\{-1,+1\}$. Every rollout visits the same sequence of states, so the reward preferences determine the optimal actions.
Fix $1\le k\le H/4$ and $0<\alpha\le1/(4H)$. Each task has true action preferences $\omega\in\{-1,+1\}^H$ and PRM preferences $z$ that differ from $\omega$ at exactly $k$ unknown stages.
We define the rewards by
\begin{equation}
r_h^\omega(x_h)=\tfrac{1}{2H}+\alpha\omega_hx_h,
\qquad
\hat r_h^z(x_h)=\tfrac{1}{2H}+\alpha z_hx_h.
\label{eq:informative_chain}
\end{equation}
Here $k$ counts the incorrect PRM preferences, while $\alpha$ sets the action-reward gap $2\alpha$. The action opposite to $\omega_h$ incurs a true-return loss of exactly $2\alpha$ at stage $h$. The outcome feedback follows $Y\mid x\sim\operatorname{Bernoulli}(1/2+\alpha\langle\omega,x\rangle)$, so $\alpha$ also controls the outcome signal. Both cumulative returns lie in $[1/4,3/4]$.
For each protocol $q\in\{\proc,\out\}$, let $\mathcal R_q(n;\alpha)$ be the smallest worst-case expected regret over possibly randomized adaptive algorithms that use at most $n$ trajectories and return a Markov policy. The two risks use the same task family in~\eqref{eq:informative_chain}, with pairs $(\omega,z)$ that differ at exactly $k$ stages. The theorem compares the exact process risk with outcome-feedback bounds and identifies the budgets at which each protocol has lower minimax regret.

\begin{theorem}[Finite-budget feedback separation]
\label{thm:finite_budget}
For the family in~\eqref{eq:informative_chain} and every $n\ge0$,
\begin{align}
\mathcal R_{\proc}(n;\alpha)&=2k\alpha,\nonumber\\
\tfrac{27}{32}H\alpha e^{-64n\alpha^2/3}
\le\mathcal R_{\out}(n;\alpha)
&\le H\alpha e^{-2n\alpha^2}.
\label{eq:finite_budget_risks}
\end{align}
There are universal constants $0<c<C$ such that process feedback has strictly smaller minimax regret for $n\le c\alpha^{-2}\log(H/k)$, and outcome feedback has strictly smaller minimax regret for $n\ge C\alpha^{-2}\log(H/k)$.
\end{theorem}


The process risk is constant because trajectories with different error locations have the same process observations. The learner cannot identify the $k$ incorrect stages, so following the PRM is minimax optimal and the risk stays at the bias floor $2k\alpha$. On the other hand, outcome feedback reveals the true preferences. If one preference is reversed, the Bernoulli mean changes by $2\alpha$, hence identifying that preference requires $\Theta(\alpha^{-2})$ observations.
Fewer PRM errors lower the process floor and therefore delay the reversal. We show the proof and the expected regret of the estimator in Appendices~\ref{app:finite_process_risk}--\ref{app:finite_reversal}.

\subsection{Learning with Unknown Transition Model}
\label{sec:learning_dynamics}

Under unknown transition model, the learner must also learn which actions reach high-reward states. We therefore compare the two protocols on a family in which both use training trajectories.
Divide the horizon into $m$ decision--reward blocks with $H=2m$. In block $j$, the learner chooses $x_j\in\{-1,+1\}$ and then observes reward state $u_{j,v_j}$ with label $v_j\in\{-1,+1\}$. The transition signs $\theta\in\{-1,+1\}^m$ determine how actions affect these states, while the reward preferences $\omega\in\{-1,+1\}^m$ determine which state is better. The transition probabilities and true rewards are
\begin{equation}
\Pr(v_j=v\mid x_j)=\tfrac12+\gamma\theta_jx_jv,
\qquad
r_{2j}^\omega(u_{j,v},a)=\tfrac{1}{2m}+\alpha\omega_jv.
\label{eq:learning_model_main}
\end{equation}
The parameter $\gamma$ controls the effect of an action on state probabilities, while the two reward states differ by $2\alpha$. Decision states have zero reward, and actions at reward states have identical effects, so only the decision actions affect policy value.


The true-optimal action is $x_j=\theta_j\omega_j$; the opposite action incurs regret $4\alpha\gamma$. Each rollout provides one noisy observation $x_jv_j$ of $\theta_j$, and  we  can estimate its sign by majority voting. The process learner combines this estimate with $z_j$, while the outcome learner also estimates $\omega_j$ from state labels and outcome feedback.
Let $q_n$ be the probability that majority voting gives the wrong transition sign after $n$ trajectories, with uniform tie-breaking. Even with known reward preferences, transition uncertainty results in regret $D_n=4m\alpha\gamma q_n$. The theorem retains this shared term when comparing the two protocols.


\begin{theorem}[Feedback separation with unknown dynamics]
\label{thm:learning_dynamics}
Let $m\ge4$, $1\le k\le m/4$, $0<\gamma\le1/4$, and $0<\alpha\le1/(4m)$. For every $n\ge0$, define $q_n=\Pr[\operatorname{Bin}(n,1/2+\gamma)<n/2]+\frac12\Pr[\operatorname{Bin}(n,1/2+\gamma)=n/2]$, $s_n=1-2q_n$, and $D_n=4m\alpha\gamma q_n$. Then
\begin{equation}
\begin{aligned}
\mathcal R_{\proc}^{\rm dyn}(n;\alpha,\gamma)
&=4\alpha\gamma\,[k+(m-2k)q_n],\\
\mathcal R_{\out}^{\rm dyn}(n;\alpha,\gamma)
&\ge D_n+\tfrac{27}{16}s_nm\alpha\gamma e^{-64n\alpha^2/3},\\
\mathcal R_{\out}^{\rm dyn}(n;\alpha,\gamma)
&\le D_n+2s_nm\alpha\gamma e^{-2n\alpha^2}.
\end{aligned}
\label{eq:learning_risks_main}
\end{equation}
For universal $0<c<C$, process has strictly smaller minimax regret for $1\le n\le c\alpha^{-2}\log(m/k)$, and outcome has strictly smaller minimax regret for $n\ge C\alpha^{-2}\log(m/k)$.
\end{theorem}

On the $m-k$ blocks where the PRM is correct, the process learner chooses the suboptimal action when its transition estimate is wrong, with probability $q_n$. On the $k$ incorrect blocks, it chooses the suboptimal action when the transition estimate is correct, with probability $1-q_n$. Since most PRM preferences are correct, the process risk decreases with $n$ and approaches the bias floor $b_\alpha=4k\alpha\gamma$.
We show the lower bound by conditioning on the transition observations in Appendix~\ref{app:learning_outcome_bounds}.

\section{Reward Error and Policy Regret}
\label{sec:floor}

 We fix the MDP, PRM, and policy class, and bound the resulting loss through differences in policy-value error, following the view that reward error should be evaluated through the policies and occupancies it affects~\citep{fluri2025perils,laidlaw2024occupancy}. We consider the policy ordering based on expected cumulative rewards. The bounds then account for reward transformations that leave policy ordering unchanged and for constraints that restrict the available policy comparisons.

\subsection{Policy-Relevant Error Span}

Consider two policies with true values $0.6$ and $0.5$. A common shift of $0.1$ preserves their ordering, whereas errors of $-0.1$ and $+0.1$, respectively, reverse it. Both PRMs have the same maximum absolute value error, but the second favors the policy with lower true value. The difference between the accumulated errors is therefore crucial for policy selection.
The sum of the expected per-step errors under a policy gives the error in its value under the PRM. By linearity of expectation, for a policy $\pi$, we have
\begin{equation}
    J^{\hat r}(\pi)-J(\pi)=\mathcal E(\pi),
    \qquad
    \mathcal E(\pi):=\sum\nolimits_{h=1}^H\E_{\dpi{\pi}}[\varepsilon_h].
    \label{eq:accumulated_error}
\end{equation}
Thus, the PRM changes the value difference between $\pi$ and $\pi'$ by $\mathcal E(\pi)-\mathcal E(\pi')$. To bound this change for any learned policy, we take the supremum over all pairs in the policy class.

\begin{definition}[Policy-relevant error span]
\label{def:floor_span}
For a nonempty policy class $\Pi$, define
\begin{equation}
    \Fpi(\varepsilon)
    :=\sup_{\pi,\pi'\in\Pi}\big[\mathcal E(\pi)-\mathcal E(\pi')\big]
    =\sup_{\pi,\pi'\in\Pi}\sum\nolimits_{h=1}^H
      \big(\E_{\dpi{\pi}}-\E_{\dpi{\pi'}}\big)[\varepsilon_h].
    \label{eq:floor_span}
\end{equation}
Equivalently, $\Fpi(\varepsilon)=\sup_{\pi\in\Pi}\mathcal E(\pi)-\inf_{\pi\in\Pi}\mathcal E(\pi)$. This is the range of policy-value errors over the policies available to the optimizer.
\end{definition}

The span is zero whenever all policies in the class have the same accumulated error. Errors on state--action pairs that no policy in the class can reach do not affect the span. Constraints on action probabilities can limit the span even when every action remains reachable. For example, if the policy class requires equal probabilities for two actions at a state, equal and opposite reward errors cancel in every policy value. Both actions can remain reachable while their errors contribute nothing to the span.

For comparison, we write $\ebar=\sum_h\|\varepsilon_h\|_\infty\le H\eprm$, where $\eprm=\max_h\|\varepsilon_h\|_\infty$. This quantity uniformly bounds the absolute PRM-induced value error of every policy, yielding $\Fpi(\varepsilon)\le2\ebar$. This guarantee is conservative because it depends only on error magnitudes and does not account for whether the errors change the relative policy ordering.

\subsection{Shaping-Invariant Regret Bounds}
\label{sec:shaping_inv}

Potential-based reward shaping is a classical way to redistribute reward across stages while preserving policy ordering~\citep{ng1999policy,wiewiora2003principled,gleave2021epic,skalse2023invariance,gupta2022unpacking}. Ng et al. established the policy-invariance result for shaping terms generated by state potentials~\citep{ng1999policy}.
In our setting, this invariance separates policy-independent shifts in value from reward errors that alter relative policy values.


Let $\{\Phi_h\}$ be bounded state potentials satisfying $\Phi_{H+1}=0$. The corresponding shaping reward is $g_h^\Phi(s,a)=\E_{s'\sim P_h(\cdot\mid s,a)}[\Phi_{h+1}(s')]-\Phi_h(s)$. Under any policy, its expected cumulative contribution is $-\E_\rho\Phi_1(s_1)$, which is independent of the policy. The span hence remains unchanged after we subtract $g^\Phi$ from the error. We denote the shaping subspace by $\mathcal G$ and  give the definition of this subspace and the cancellation identity in Appendix~\ref{app:potential_shaping}.
We define the shaping-corrected residual by
\begin{equation}
    \ebarsh\;=\;\inf\nolimits_{\{\Phi_h\}:\,\Phi_{H+1}\equiv0}\ \sum\nolimits_{h=1}^H\big\|\varepsilon_h-g_h^\Phi\big\|_\infty\ \le\ \ebar.
    \label{eq:residual}
\end{equation}
The residual measures how closely a potential shaping term approximates the reward error. The choice $\Phi=0$ recovers the uniform error bound. For each choice of potential, the sum of the residual norms bounds the absolute accumulated residual error for each policy. The bound gives the factor of two for a pair of policies.

To include optimization error, we suppose $J^{\hat r}(\pihat)\ge\sup_{\pi\in\Pi}J^{\hat r}(\pi)-\zeta$. We call such a policy $\zeta$-PRM-optimal (Appendix~\ref{app:reward_optimization_errors}). The tolerance $\zeta$ measures the optimization error. When $\zeta=0$, the bound isolates the regret induced by the PRM preferences, which the error span bounds.

\begin{theorem}[Regret bound for a fixed PRM]
\label{thm:upper}
Let $\pihat$ be any $\zeta$-PRM-optimal policy for the learned process reward $\hat r$, and suppose that $\pistar\in\Pi$. Then
\begin{equation}
    J(\pistar)-J(\pihat)\;\le\; \zeta \;+\; \big[\mathcal{E}(\pihat)-\mathcal{E}(\pistar)\big]
    \;\le\; \zeta+\Fpi(\varepsilon)
    \;\le\; \zeta \;+\; 2\,\ebarsh
    \;\le\; \zeta+2\ebar.
    \label{eq:upper}
\end{equation}
\end{theorem}

The first inequality decomposes the regret into the PRM optimization tolerance and the value-error difference between $\pihat$ and $\pistar$. The supremum over policy pairs gives the span bound. The last two inequalities follow from uniform per-step norms and do not use policy occupancies. Proof details and tabular computation are given in Appendices~\ref{app:upper} and~\ref{app:certificate_properties}.
Additional training trajectories can reduce $\zeta$, whereas the error bounds remain fixed for a given PRM and policy class. The bound therefore separates the two effects discussed in Section~\ref{sec:learning_dynamics}: optimization of the PRM reward by the learner and regret induced by PRM preferences.

\paragraph{Connection to the bias floors.}
In the task family with unknown transition model, the raw error bound is
$\ebar=2k\alpha$, while the shaping-corrected residual is
$\ebarsh=4k\alpha\gamma$.
This residual equals the limiting process regret and reflects the effect of
actions on the probability of reaching states that the PRM misranks.
Appendix~\ref{app:unknown_family_certificates} derives these quantities and
shows that no positive PRM scale gives a smaller residual.
The certificate therefore recovers the bias scale used in the finite-budget
comparison.

\paragraph{Horizon dependence and tightness.}
Aligned errors accumulate across stages and can produce a worst-case floor of
order $H\eprm$. This floor matches the horizon
dependence of the upper certificate, even after optimization over potential
shaping and positive PRM scales (Appendix~\ref{app:lower}). Small, repeated
PRM errors can therefore cause persistent regret even when additional training
removes the optimization error.

\subsection{Exact Certificates and Policy Constraints}
\label{sec:exact_class}

The optimization tolerance $\zeta$ is measured on the same scale as the cumulative PRM return. A positive rescaling of all PRM rewards multiplies every PRM value gap by the same factor. Thus, a policy that is $\zeta$-optimal for $\hat r$ is $(\zeta/c)$-optimal for $\hat r/c$ for any $c>0$. Theorem~\ref{thm:upper} therefore yields the following bound at scale $c$:
\begin{equation}
J(\pistar)-J(\pihat)
\le\inf\nolimits_{c>0}\left\{
        \frac{\zeta}{c}
        +\Fpi\!\left(\frac{\hat r}{c}-r^\star\right)
    \right\}\le\zeta+\Fpi(\varepsilon),
\label{eq:upper_scale}
\end{equation}
where the last inequality uses $c=1$. We denote this infimum by $\Bpi(\zeta)$. This certificate is unchanged by a common positive rescaling of the PRM reward and optimization tolerance, or by potential shaping of either reward. At zero tolerance, $\Bpi(0)=\Fpiord\le2\ebarord$, where $\Fpiord$ and $\ebarord$ are the scale-optimized span and residual defined in Appendix~\ref{app:certificate_properties}. Both zero-tolerance certificates vanish when $\hat r=c_0r^\star+g^\psi$ with $c_0>0$. Appendix~\ref{app:upper} gives the proof.

The bound in~\eqref{eq:upper_scale} applies whenever a candidate policy has a PRM value at most $\zeta$ below that of a reference policy. To assess its tightness, we fix the rewards and maximize true-return loss over all policy pairs that satisfy this comparison. When the occupancy set is compact and convex, this maximum equals $\Bpi(\zeta)$. This condition holds for the full tabular Markov class and for mixtures of finitely many fixed policies.

\begin{theorem}[Exact policy-comparison certificate]
\label{thm:exact_comparison}
In a finite tabular MDP, suppose that the stacked occupancy set $K_\Pi=\{d^\pi:\pi\in\Pi\}$ is nonempty, compact, and convex. For every $\zeta\ge0$,
\begin{equation}
\Bpi(\zeta)
=\max_{\substack{\pi,\pi'\in\Pi:\\ J^{\hat r}(\pi)\ge J^{\hat r}(\pi')-\zeta}}
\big[J(\pi')-J(\pi)\big].
\label{eq:exact_comparison}
\end{equation}
\end{theorem}

The exactness concerns the largest loss over all policy pairs that satisfy the PRM comparison constraint. A particular approximately PRM-optimal output is a special case and can have smaller loss because it must also be close to the best PRM value in the class.

When $\pistar\in\Pi$, we use it as the reference policy in~\eqref{eq:exact_comparison} to obtain the regret guarantee for approximate PRM optimization. In the proof, we write the occupancy difference as $v=d^{\pi'}-d^\pi$ and maximize $\langle r^\star,v\rangle$ subject to $\langle\hat r,v\rangle\le\zeta$. The inverse PRM scale $1/c$ serves as the Lagrange multiplier for this constraint and converts the PRM tolerance into true-return units. Appendix~\ref{app:exact_comparison_loss} gives the detailed proof and explains the role of convexity.

\paragraph{Policy constraints and the STARC separation.} At zero tolerance, STARC bounds the true-return loss in these comparisons over the full policy class~\citep{skalse2023starc}. We use the return span as both the normalization norm and the distance norm. After rescaling by the true-return span, the resulting distance lies within a factor of two of $\mathcal B_{\rm all}(0)$ (Appendix~\ref{app:return_span_normalization}). A restricted policy class $\Pi$ excludes some comparisons and can yield a certificate arbitrarily smaller than the global guarantee. This unbounded separation compares a restricted class with the global full-class guarantee; under the same full policy class and zero tolerance, the two quantities remain within the constant-factor relation above. We also show a four-action construction with fixed rewards, true-return range one, and coverability at most four in Appendix~\ref{app:four_action_separation}. The uniform policy provides a reference distribution with occupancy ratios of at most four.

\section{Hybrid Policy Learning}
\label{sec:joint}
\label{sec:hybrid}

On the task families in Section~\ref{sec:reversal}, the protocol with lower minimax regret changes with the training budget. 
Prior work combines process and outcome feedback in policy optimization~\citep{setlur2024rewarding,ding2026prpo}. We use Theorem~\ref{thm:upper} to quantify the contribution of PRM error when a learner combines both signals.
For fixed reward scales and a PRM weight $\lambda\in[0,1]$, we define the hybrid training objective as
\begin{equation}
J_\lambda(\pi):=(1-\lambda)J(\pi)+\lambda J^{\hat r}(\pi)
=J(\pi)+\lambda\mathcal E(\pi).
\label{eq:hybrid_objective}
\end{equation}
The hybrid reward has error $\lambda\varepsilon$, so Theorem~\ref{thm:upper} gives the following guarantee.

\begin{corollary}[Hybrid reward bound]
\label{cor:hybrid}
Let $\lambda\in[0,1]$, $\zeta\ge0$, and suppose that $\pistar\in\Pi$. If $\pihat_\lambda\in\Pi$ satisfies $J_\lambda(\pihat_\lambda)\ge\sup_{\pi\in\Pi}J_\lambda(\pi)-\zeta$ for $J_\lambda=J+\lambda\mathcal E$, then
\begin{equation}
J(\pistar)-J(\pihat_\lambda)
\le\zeta+\lambda\Fpi(\varepsilon)
\le\zeta+2\lambda\ebarsh.
\label{eq:hybrid}
\end{equation}
The bias term is proportional to $\lambda$: it equals the process-only term at $\lambda=1$ and vanishes at the outcome-only endpoint $\lambda=0$.
\end{corollary}

We prove the corollary in Appendix~\ref{app:hybrid_objectives}.
Table~\ref{tab:hybrid_main} compares this learner with the process majority and outcome moment estimators on a fixed task from the family in Section~\ref{sec:learning_dynamics}. All three methods use the same training budget, and the hybrid learner achieves lower mean regret than both baselines at all five evaluated budgets. The experimental details are given in Appendix~\ref{app:control_hybrid_learning}.
\begin{table}[htbp]
\centering
\caption{Mean regret ($\times10^{-3}$) on the fixed task with $m=8$, $k=1$, $\alpha=1/256$, and $\gamma=1/4$. Entries report means over $2{,}048$ independent runs.}
\label{tab:hybrid_main}
\begin{tabular}{rccc}
\toprule
Budget $n$ & Process & Outcome & Hybrid (Algorithm~\ref{alg:hybrid_learning}) \\
\midrule
4,096 & $3.906$ & $9.697$ & $3.832$ \\
8,192 & $3.906$ & $7.627$ & $3.462$ \\
16,384 & $3.906$ & $4.982$ & $2.640$ \\
32,768 & $3.906$ & $2.413$ & $1.404$ \\
65,536 & $3.906$ & $0.685$ & $0.441$ \\
\bottomrule
\end{tabular}
\end{table}

\section{Experiments}
\label{sec:experiments}

The main experiments test the learning-curve predictions in Section~\ref{sec:reversal}. We vary PRM accuracy at a fixed true reward, compare sample requirements across horizons, and evaluate both learners under unknown dynamics. We measure performance by regret, $J(\pistar)-J(\pihat)$, and report its mean and sample standard deviation across independent runs. Additional results on potential shaping are reported in Appendix~\ref{app:additional_shaping}. We also evaluate the certificates from Section~\ref{sec:floor} on the same random MDPs, including the exact primal--dual certificate from Theorem~\ref{thm:exact_comparison}.

For the $512$ random MDPs, Table~\ref{tab:exact_certificates} compares the exact certificate with the best of the raw-error, shaping-corrected, fixed-scale span, and return-span-normalized bounds. The exact certificate agrees with the direct primal problem to numerical precision and is consistently tighter than these bounds. The improvement is modest but increases with the comparison tolerance.

\begin{table}[t]
\centering
\caption{Mean exact certificate and best standard bound on $512$ random MDPs}
\label{tab:exact_certificates}
\vspace{3.5pt}
\begin{tabular}{ccccc}
\toprule
Tolerance & Exact $\mathcal B_\Pi(\zeta)$ & Best standard bound & Reduction & Global max $|W_\Pi-\mathcal B_\Pi|$ \\
\midrule
$0$ & $0.01930$ & $0.02050$ & $5.9\%$ & $1.1\times10^{-9}$ \\
$0.05$ & $0.02095$ & $0.02248$ & $6.8\%$ & $1.1\times10^{-9}$ \\
$0.10$ & $0.02256$ & $0.02446$ & $7.8\%$ & $1.1\times10^{-9}$ \\
$0.20$ & $0.02564$ & $0.02833$ & $9.5\%$ & $1.1\times10^{-9}$ \\
\bottomrule
\end{tabular}
\end{table}

\subsection{PRM Accuracy at a Fixed True Reward}

\begin{figure}[!t]
\centering
\begin{tikzpicture}
\pgfplotstableread{
n mean std lower upper exact
16 0.238800048828125 0.046828782799481106 0.19197126602864389 0.28562883162760611 0.23773320038035922
18 0.23614501953125 0.045047705492690451 0.19109731403855956 0.28119272502394044 0.2369675855876609
20 0.237335205078125 0.045318367545544774 0.19201683753258023 0.28265357262366975 0.23624468148347125
23 0.237518310546875 0.043289127611912399 0.19422918293496261 0.28080743815878739 0.23490286771492741
26 0.23577880859375 0.043364045706390381 0.19241476288735962 0.27914285430014041 0.23427509941975919
29 0.236602783203125 0.041625447298923889 0.1949773359042011 0.27822823050204887 0.23308984222135487
33 0.2352294921875 0.043477388086113747 0.19175210410138627 0.27870688027361373 0.23198304315424717
37 0.23529052734375 0.042114119674337917 0.19317640766941208 0.27740464701808792 0.23094104098996887
41 0.23284912109375 0.044091987400708216 0.18875713369304178 0.27694110849445819 0.22995373588022053
47 0.231658935546875 0.043273949450752559 0.18838498609612245 0.27493288499762758 0.22855892339324807
53 0.229339599609375 0.044247255882339874 0.18509234372703512 0.27358685549171485 0.22725068829881503
59 0.22674560546875 0.043890047502699814 0.18285555796605019 0.27063565297144981 0.22601486370190552
67 0.226898193359375 0.04401958018579432 0.18287861317358067 0.27091777354516933 0.22446165273873964
75 0.226165771484375 0.045027763277705454 0.18113800820666953 0.27119353476208047 0.22299948040086465
85 0.2247314453125 0.043906585424076196 0.18082485988842381 0.26863803073657622 0.22127868096423636
96 0.22186279296875 0.041769176577342609 0.18009361639140739 0.26363196954609258 0.219657870575064
108 0.21966552734375 0.043498116179548574 0.17616741116420143 0.26316364352329857 0.21782366374594639
121 0.2158203125 0.045378298859020179 0.17044201364097983 0.26119861135902017 0.21581201705227596
137 0.2152099609375 0.045576429280573968 0.16963353165692602 0.26078639021807398 0.2136541610507883
154 0.21124267578125 0.044203927722480559 0.16703874805876945 0.25544660350373055 0.21162257656638864
173 0.21075439453125 0.044688323695140031 0.16606607083610997 0.25544271822639003 0.20923198948739599
195 0.207000732421875 0.043295852595342389 0.16370487982653262 0.25029658501721741 0.20676290785433549
220 0.2054443359375 0.042534477377779302 0.1629098585597207 0.2479788133152793 0.20423021167124325
248 0.2022705078125 0.042701234552701077 0.15956927325979892 0.24497174236520108 0.20145349016086991
279 0.19927978515625 0.042254276599556106 0.15702550855669389 0.24153406175580611 0.19847707605270423
314 0.196868896484375 0.042389336534818071 0.15447955994955692 0.23925823301919308 0.19550794666346191
354 0.195281982421875 0.04390130374459543 0.15138067867727956 0.23918328616647044 0.19222901791997465
399 0.18927001953125 0.04319604526363964 0.14607397426761037 0.23246606479488963 0.18869861038244728
450 0.18572998046875 0.041469273126019467 0.14426070734273053 0.22719925359476947 0.18510590063001925
506 0.181732177734375 0.043448607718935543 0.13828357001543945 0.22518078545331055 0.18133641277268647
571 0.17633056640625 0.041104394215787363 0.13522617219046262 0.21743496062203738 0.17718382483729336
643 0.173614501953125 0.042071056643955822 0.13154344530916917 0.21568555859708083 0.1729546400092046
724 0.168304443359375 0.042588050507393137 0.12571639285198186 0.21089249386676814 0.16856543431597654
816 0.1640625 0.042180761130982937 0.12188173886901707 0.20624326113098293 0.16385781618949422
919 0.15966796875 0.041052828708693423 0.11861514004130658 0.20072079745869342 0.15890530764069141
1035 0.1556396484375 0.039022537961496004 0.116617110476004 0.19466218639899602 0.15377086150939698
1166 0.15032958984375 0.037608978321918382 0.11272061152183162 0.1879385681656684 0.14842862060223139
1314 0.143035888671875 0.038365606856570179 0.10467028181530483 0.18140149552844517 0.14279413485736239
1480 0.135101318359375 0.038079382907457084 0.097021935451917923 0.17318070126683208 0.13695318436139892
1667 0.131103515625 0.037566923679474756 0.093536591945525244 0.16867043930447476 0.13085436453444033
1878 0.123748779296875 0.037027901162569432 0.086720878134305568 0.16077668045944443 0.12458965694632297
2116 0.118865966796875 0.0358902855322982 0.0829756812645768 0.1547562523291732 0.11808006569305354
2383 0.112396240234375 0.038072128659946414 0.074324111574428586 0.15046836889432141 0.11138429376508947
2685 0.105499267578125 0.036362458405776461 0.069136809172348546 0.14186172598390145 0.10451878156178035
3025 0.097869873046875 0.034927650156200737 0.062942222890674263 0.13279752320307575 0.09751638811848258
3407 0.089111328125 0.033054515008096835 0.056056813116903165 0.12216584313309684 0.090422935195228413
3838 0.08404541015625 0.032979393004465507 0.051066017151784493 0.11702480316071551 0.08326237943704691
4324 0.077606201171875 0.032585483046208688 0.045020718125666312 0.11019168421808369 0.07605115982334397
4871 0.069976806640625 0.03221186409175765 0.03776494254886735 0.10218867073238265 0.068858806117461119
5487 0.063323974609375 0.029902901453470177 0.033421073155904826 0.093226876062845174 0.061763551201693079
6182 0.056304931640625 0.028200269536005171 0.028104662104619829 0.084505201176630171 0.054809973825201357
6964 0.048065185546875 0.026266220039830042 0.021798965507044958 0.074331405586705035 0.048062814303298285
7845 0.0413818359375 0.024852014592458192 0.016529821345041808 0.066233850529958199 0.041584549471743469
8837 0.035919189453125 0.023186742569739037 0.012732446883385963 0.059105932022864037 0.035460616160653352
9955 0.02978515625 0.020169814408734128 0.0096153418412658724 0.049954970658734124 0.029742306942290461
11215 0.024993896484375 0.019041780412424093 0.0059521160719509074 0.044035676896799089 0.024489269134340949
12634 0.01971435546875 0.016573603446096541 0.0031407520226534591 0.036287958914846541 0.019757629659311032
14232 0.01593017578125 0.014885970113878081 0.0010442056673719193 0.030816145895128079 0.015576513619509754
16033 0.01220703125 0.012959022402148001 -0.00075199115214800126 0.025166053652148003 0.011964918471644973
18061 0.009002685546875 0.011628542170811548 -0.0026258566239365476 0.020631227717686548 0.0089317690698847065
20347 0.00665283203125 0.0099490854926484948 -0.0032962534613984948 0.016601917523898495 0.0064541595315340946
22921 0.004669189453125 0.00838842502152389 -0.00371923556839889 0.01305761447464889 0.0044984501989959744
25821 0.00347900390625 0.0075280654654199253 -0.0040490615591699253 0.011007069371669925 0.0030102079429942682
29088 0.0020751953125 0.0057403153752708519 -0.0036651200627708519 0.0078155106877708519 0.0019246195371222122
32768 0.0010986328125 0.0043424643532710824 -0.0032438315407710824 0.0054410971657710824 0.0011688819146129844
}\fixedRiskData
\pgfplotstableread{
k exact estimate std
1 14211 14371.683510148436 276.26700563678543
2 9639 9675.7870349984896 165.13225487880106
4 5421 5564.3588493096649 118.08803105578328
8 1863 1840.3055963207762 50.744599851958235
}\crossingData
\pgfplotstableread{
scaled_n normalized_risk minimax_lower
0.0009765625 3.2215871406765175 1.8703288913967557
0.00115966796875 3.1292426253418109 1.7173317323272901
0.00128173828125 3.0868841033698975 1.6335083088731031
0.00146484375 3.0466089106924117 1.5280071075629136
0.001708984375 2.9713394390140087 1.4146596927770647
0.00189208984375 2.9019132445012823 1.3444670043373437
0.002197265625 2.837277067958889 1.2476125789583832
0.00250244140625 2.7476824830766602 1.1690660990128576
0.0028076171875 2.6920661457622552 1.1037026349904806
0.00323486328125 2.5889416778348244 1.028236604611211
0.003662109375 2.5175688299649663 0.96639654816494069
0.004150390625 2.429007719308852 0.90777148992258849
0.0047607421875 2.3271988810580977 0.84758584239869295
0.00537109375 2.2336222368378036 0.79797568670459362
0.00616455078125 2.114017890494913 0.74485254902243281
0.00701904296875 2.0054327878950748 0.69804283721987415
0.0079345703125 1.9060150060473211 0.65653717041826454
0.009033203125 1.7896680881413591 0.61531873359054989
0.01031494140625 1.6696976795083487 0.57582119028848444
0.01171875 1.5710138978636683 0.54023209372948933
0.01336669921875 1.4675339015360902 0.50583507201813571
0.01519775390625 1.3765875139769803 0.47438540792718736
0.017333984375 1.291493214346797 0.44419311757192198
0.01971435546875 1.2090891714069258 0.41651412509472779
0.0224609375 1.1344609484768642 0.39021780880761481
0.02557373046875 1.0618739526180918 0.36569917765851151
0.02911376953125 0.99533678098984091 0.3427455348704036
0.03314208984375 0.93298054983755074 0.3212410823071839
0.0377197265625 0.87532115932723598 0.30111802806497501
0.04290771484375 0.82009849649284861 0.28232759766196136
0.04888916015625 0.76834625117945221 0.26449333775303069
0.05560302734375 0.72050939674527048 0.24801149299328495
0.06329345703125 0.67535499110164088 0.23245645852344907
0.07208251953125 0.6328729241949973 0.21782415924504361
0.08203125 0.59350011719031881 0.20418853860913788
0.09344482421875 0.55588730109144724 0.19131252332129295
0.1063232421875 0.52130074727314013 0.17935228739992048
0.12109375 0.48847043725304057 0.16805837554216796
0.1378173828125 0.45787218728225099 0.15753208693398382
0.15692138671875 0.4290107739376508 0.14763181427417196
0.1785888671875 0.40222059141148875 0.13838653467588177
0.203369140625 0.37691810534914505 0.12968164141751262
0.23150634765625 0.35322310804605006 0.1215456929313307
0.2635498046875 0.3310967686254529 0.11391729821816869
0.29998779296875 0.31030515786032725 0.10677491494497653
}\horizonVIIIData
\pgfplotstableread{
scaled_n mean std
0.0050048828125 2.30078125 1.2739314534303703
0.0150146484375 1.2757429432923044 0.92236112152380656
0.030029296875 0.92554658336409346 0.59687745408323556
0.08001708984375 0.60316233273340591 0.41295589665146915
}\horizonVIIIMeans
\pgfplotstableread{
scaled_n normalized_risk minimax_lower
0.001007080078125 3.201140045424002 1.842617075945574
0.0011444091796875 3.1437093905853497 1.7287426999343658
0.0012969970703125 3.0902335901398268 1.6238710076025384
0.0014801025390625 3.0303617986357683 1.5201103771414306
0.001678466796875 2.9744032909449789 1.4274623038908372
0.0019073486328125 2.904842508198302 1.3390783373446888
0.0021820068359375 2.8323049060448273 1.2519672608859465
0.002471923828125 2.764787636014912 1.1762604198334796
0.0028228759765625 2.6812337347694344 1.1007156129100422
0.003204345703125 2.6038448390375981 1.0331213665697685
0.003662109375 2.5142899469632627 0.96639654816494069
0.0041656494140625 2.4208087408337873 0.90610737946745235
0.004730224609375 2.3295413906531492 0.85031559452989702
0.0053863525390625 2.2269515839778604 0.79684460791253608
0.006134033203125 2.1244097701039171 0.74670311721378502
0.006988525390625 2.0150599796120852 0.69956528796456863
0.0079498291015625 1.9013756959894224 0.6559067937290608
0.009063720703125 1.7856713042120718 0.61428197003423146
0.01031494140625 1.6738316168585534 0.57582119028848444
0.0117340087890625 1.5683075652241731 0.53988072322485092
0.01336669921875 1.4703378464573287 0.50583507201813571
0.0152130126953125 1.3775181724858385 0.47414744181844531
0.0173187255859375 1.2911232453463801 0.44438875427710062
0.01971435546875 1.2106555436252533 0.41651412509472779
0.0224456787109375 1.1342100249896478 0.39035042318996754
0.0255584716796875 1.0629344379905417 0.36580832530387841
0.029083251953125 0.9967325465882203 0.34292531224173251
0.033111572265625 0.93412976122730884 0.32138908557802032
0.0377044677734375 0.87520579740434945 0.30117895229990599
0.0429229736328125 0.82029497703129961 0.28227741054972377
0.048858642578125 0.76898771665666488 0.26457592739993135
0.0556182861328125 0.72064261323883194 0.24797746987864608
0.063323974609375 0.6754646898138067 0.23240043816873188
0.07208251953125 0.63309717114252528 0.21782415924504361
0.082061767578125 0.59335376639222037 0.20415056770437273
0.093414306640625 0.55613006369998208 0.19134377077324841
0.106353759765625 0.52120156206756751 0.17932655351824706
0.121063232421875 0.48851193296368522 0.16807955625629106
0.1378326416015625 0.45780497438677054 0.15752336688266755
0.1569061279296875 0.42908060203956644 0.14763899254049642
0.178619384765625 0.40217502529989624 0.13837471232442916
0.203338623046875 0.37693716774589492 0.12969137252782667
0.2314910888671875 0.35326207814653077 0.12154969872165662
0.263519287109375 0.33110968926185136 0.11392389428072124
0.3000030517578125 0.3103157938743894 0.10677219951156319
}\horizonXVIData
\pgfplotstableread{
scaled_n mean std
0.0050048828125 2.291015625 0.87910234059812287
0.0149993896484375 1.3464821081471896 0.61496592498927349
0.029998779296875 0.97806544324545541 0.4472500902681909
0.0800018310546875 0.58590406156132935 0.27438067965474566
}\horizonXVIMeans
\pgfplotstableread{
scaled_n normalized_risk minimax_lower
0.00099945068359375 3.202040578162956 1.8494846001069805
0.00113677978515625 3.1501194808148623 1.7345341489872856
0.0012969970703125 3.0936423958395229 1.6238710076025384
0.001476287841796875 3.0335549773473849 1.5220730769610185
0.001678466796875 2.9728970368001768 1.4274623038908372
0.001911163330078125 2.9055626536024977 1.3377412642830022
0.002178192138671875 2.8349411973966938 1.2530630748908174
0.00247955322265625 2.7618366479137051 1.1744493942484826
0.002819061279296875 2.6835557122055351 1.1014600943025019
0.00321197509765625 2.6013672488019441 1.0318936520938011
0.00365447998046875 2.5149014558297367 0.96740478688273002
0.004161834716796875 2.4227246765727712 0.9065225489643659
0.00473785400390625 2.3276882764934039 0.84963068455607083
0.00539398193359375 2.2275205333330095 0.79628086917348118
0.00614166259765625 2.122922735856708 0.74623918233382347
0.006988525390625 2.0146740505187819 0.69956528796456863
0.00795745849609375 1.9019112434230829 0.65559228553848792
0.009059906005859375 1.7854264645678486 0.614411278944207
0.010311126708984375 1.6736299268333878 0.57592769564226476
0.01174163818359375 1.568651063235398 0.53970529487798558
0.01336669921875 1.4702010989370471 0.50583507201813571
0.0152130126953125 1.3780963492930107 0.47414744181844531
0.0173187255859375 1.2915992721922152 0.44438875427710062
0.019718170166015625 1.2103449977270855 0.41647383352267753
0.0224456787109375 1.1345326828586622 0.39035042318996754
0.025554656982421875 1.0631999926200519 0.36583562748888515
0.02909088134765625 0.99655921725152641 0.34288034137900664
0.033115386962890625 0.93398707690655836 0.32137057398133545
0.037700653076171875 0.87535401556216608 0.30119418913761087
0.042919158935546875 0.82041700650574623 0.28228995481861346
0.048858642578125 0.76896814092316412 0.26457592739993135
0.055622100830078125 0.72067591979724777 0.24796896628761167
0.063320159912109375 0.67545142219800802 0.23240743849821127
0.07208251953125 0.63308624652297685 0.21782415924504361
0.082061767578125 0.59334477254733697 0.20415056770437273
0.093418121337890625 0.55609994960454068 0.19133986400440978
0.10634994506835938 0.52119546618848434 0.17932976964768976
0.12107086181640625 0.48849152136495538 0.16807426032698666
0.13782501220703125 0.45783885467754831 0.15752772672731163
0.15690231323242188 0.42909806371158266 0.14764078727068997
0.178619384765625 0.40217222448246176 0.13837471232442916
0.20334243774414062 0.37692779054650938 0.12969015601923661
0.23148727416992188 0.35327182242928151 0.12155070023112362
0.26352691650390625 0.33110333321907587 0.11392224515766677
0.29999923706054688 0.31032239876275686 0.10677287835049414
}\horizonXXXIIData
\pgfplotstableread{
scaled_n mean std
0.005001068115234375 2.2529296875 0.68437835749915066
0.0149993896484375 1.3157866377810139 0.43922432870234335
0.029998779296875 0.99187443642123974 0.30661467424943795
0.0800018310546875 0.60673248200355512 0.18956705898972523
}\horizonXXXIIMeans
\pgfplotstableread{
scaled_n normalized_risk minimax_lower
0.0010004043579101562 3.2007713953529331 1.848623981186142
0.0011386871337890625 3.1489391785957941 1.7330808314728003
0.0012960433959960938 3.0931964965030412 1.6244683484384863
0.0014753341674804688 3.0343536421138095 1.5225649409509008
0.0016794204711914062 2.9719569195260847 1.4270569475561297
0.0019121170043945312 2.9057419235374131 1.3374076213636636
0.0021762847900390625 2.8360872383004216 1.2536120620255413
0.0024776458740234375 2.7620035522152033 1.1749013663238046
0.0028209686279296875 2.6837173065026336 1.1010876648432326
0.0032110214233398438 2.6011363054365182 1.0320468770782514
0.0036554336547851562 2.5143372858663047 0.96727858444440251
0.004161834716796875 2.4232037038839658 0.9065225489643659
0.00473785400390625 2.3275294422643147 0.84963068455607083
0.00539398193359375 2.2273835504269077 0.79628086917348118
0.0061397552490234375 2.1230618674044179 0.74635508497991088
0.0069894790649414062 2.0143446240115046 0.69951756050157843
0.00795745849609375 1.9018333816270006 0.65559228553848792
0.0090589523315429688 1.7857410525842552 0.61444361893312027
0.010313034057617188 1.6737342336148202 0.57587443557874474
0.011739730834960938 1.5687369451790421 0.53974913593202634
0.013364791870117188 1.4702718027780401 0.50587116571199997
0.015214920043945312 1.3779817995379582 0.47411772122783608
0.017320632934570312 1.2915049643915237 0.44436428555179636
0.019718170166015625 1.2104429847480238 0.41647383352267753
0.022446632385253906 1.134468763878733 0.39034213082965363
0.025553703308105469 1.0632664084024359 0.36584245399036436
0.02909088134765625 0.99654856422772742 0.34288034137900664
0.033117294311523438 0.93400520249469376 0.32136131938243701
0.037700653076171875 0.87539108036521052 0.30119418913761087
0.042919158935546875 0.82044752129721876 0.28228995481861346
0.048859596252441406 0.76894823737827211 0.26457334530227505
0.055622100830078125 0.72069660309436012 0.24796896628761167
0.063320159912109375 0.67546845081497964 0.23240743849821127
0.072084426879882812 0.63307513940886173 0.21782127742036489
0.082061767578125 0.59334252393669507 0.20415056770437273
0.093419075012207031 0.55610377528926103 0.19133888734959015
0.10634994506835938 0.52120328950462713 0.17932976964768976
0.12106895446777344 0.48849411446669816 0.16807558426238139
0.13782596588134766 0.45783465362642078 0.15752718172693375
0.15690231323242188 0.429102429423179 0.14764078727068997
0.178619384765625 0.40217152425845687 0.13837471232442916
0.20334148406982422 0.37693074963334167 0.12969046014317481
0.23148632049560547 0.35327425860987294 0.12155095061235846
0.26352596282958984 0.33110294247143812 0.11392245129413206
0.30000019073486328 0.31032306355023442 0.10677270863954756
}\horizonLXIVData
\pgfplotstableread{
scaled_n mean std
0.0050001144409179688 2.2783203125 0.44918631330036379
0.015000343322753906 1.36367854646898 0.32151382350288976
0.029999732971191406 0.96482963548502387 0.21882721305288044
0.079999923706054688 0.60138821121963426 0.13697704197310651
}\horizonLXIVMeans
\pgfplotstableread{
n process_mean process_std process_lower process_upper process_exact outcome_mean outcome_std outcome_lower outcome_upper outcome_exact
1 2.45703125 1.3100952950057054 1.1469359549942946 3.7671265450057057 2.5 3.970703125 1.399301298163856 2.5714018268361443 5.3700044231638557 3.984375
2 2.421875 1.1744799407037396 1.2473950592962604 3.5963549407037396 2.5 3.98828125 1.4265649130258045 2.5617163369741958 5.4148461630258042 3.984375
3 1.908203125 1.0805933961569467 0.82760972884305328 2.9887965211569467 1.9375 3.9140625 1.4552817294040965 2.4587807705959035 5.3693442294040965 3.9677740931510925
4 1.8359375 1.0489196287016171 0.78701787129838285 2.8848571287016171 1.9375000000000002 3.95703125 1.3940428805591216 2.5629883694408786 5.3510741305591214 3.9677740931510925
5 1.5703125 0.8640105253218433 0.7063019746781567 2.4343230253218433 1.62109375 3.798828125 1.3906870121290775 2.4081411128709225 5.189515137129078 3.9535388778548963
6 1.560546875 0.85793527104629741 0.70261160395370259 2.4184821460462973 1.6210937499999998 3.90234375 1.427379180817663 2.4749645691823368 5.3297229308176632 3.9535388778548968
7 1.326171875 0.68607807500312967 0.64009379999687033 2.0122499500031297 1.42333984375 3.81640625 1.4133430324578886 2.4030632175421114 5.2297492824578882 3.941290624133861
8 1.390625 0.70485456717046013 0.68577043282953987 2.09547956717046 1.42333984375 3.90234375 1.4052718657377479 2.4970718842622519 5.3076156157377481 3.9412906241338614
10 1.21875 0.62168888085541341 0.59706111914458659 1.8404388808554133 1.2935638427734375 3.9609375 1.455953934401705 2.504983565598295 5.4168914344017054 3.930626789186134
11 1.166015625 0.49831157559288447 0.66770404940711559 1.6643272005928844 1.2059650421142578 3.994140625 1.4463547687798493 2.547785856220151 5.440495393779849 3.9212211396055321
13 1.1171875 0.44889241821522835 0.66829508178477171 1.5660799182152283 1.1457408666610718 3.943359375 1.3773094264236558 2.5660499485763442 5.3206688014236558 3.9128184614356538
16 1.12109375 0.3661087160619324 0.7549850339380676 1.4872024660619325 1.1037990301847458 3.96484375 1.3730472256819986 2.5917965243180014 5.337890975681999 3.905220543774377
19 1.046875 0.26863065092144905 0.77824434907855089 1.3155056509214491 1.0534196758235339 3.92578125 1.4342604737820883 2.4915207762179117 5.3600417237820883 3.8918575591542766
23 1.02734375 0.21498276224530727 0.81236098775469268 1.2423265122453073 1.0278810922911816 3.935546875 1.3868780119778494 2.5486688630221508 5.3224248869778492 3.8802650742992806
27 1.013671875 0.11623830770482764 0.89743356729517232 1.1299101827048277 1.0146998010012043 3.904296875 1.4033162755512407 2.5009805994487593 5.3076131505512407 3.86990991628323
32 1.01171875 0.10772225920023014 0.90399649079976985 1.11944100920023 1.0078097523972585 3.904296875 1.3878918299542009 2.5164050450457989 5.2921887049542011 3.8604569779158386
38 1.0078125 0.088128508729472019 0.91968399127052802 1.0959410087294721 1.0030573981868838 3.9375 1.3649225980362905 2.5725774019637093 5.3024225980362907 3.8475163925180889
45 1.00390625 0.062438815452783625 0.94146743454721638 1.0663450654527837 1.0008888391765136 3.88671875 1.3900891068737009 2.4966296431262993 5.2768078568737007 3.8319316865943467
54 1 0 1 1 1.0002616414604859 3.90625 1.427641576050277 2.4786084239497228 5.3338915760502772 3.8177326445890216
64 1 0 1 1 1.0000574557643944 3.8125 1.3848495294356287 2.4276504705643713 5.1973495294356287 3.8014355419815606
76 1 0 1 1 1.0000094452402131 3.84375 1.4180138255296901 2.4257361744703099 5.2617638255296901 3.7835088622535999
91 1 0 1 1 1.0000008648057286 3.8203125 1.4399042898721333 2.3804082101278667 5.2602167898721337 3.7617097479356474
108 1 0 1 1 1.0000000802678075 3.796875 1.4313207399689847 2.3655542600310153 5.2281957399689851 3.7417570041336812
128 1 0 1 1 1.0000000041691759 3.701171875 1.4095559368432384 2.2916159381567613 5.1107278118432387 3.7188160885940609
152 1 0 1 1 1.0000000001216252 3.681640625 1.4410174038741177 2.2406232211258823 5.1226580288741177 3.6935671689122009
181 1 0 1 1 1.0000000000014901 3.634765625 1.4257220314317867 2.2090435935682136 5.0604876564317864 3.6646992131735061
215 1 0 1 1 1.0000000000000102 3.583984375 1.4337207297346444 2.1502636452653556 5.0177051047346444 3.6347672730138649
256 1 0 1 1 1 3.537109375 1.4479183531833979 2.0891910218166023 4.9850277281833977 3.6024745385076868
304 1 0 1 1 1 3.568359375 1.4194672671997983 2.1488921078002017 4.9878266421997983 3.5669508979194871
362 1 0 1 1 1 3.4140625 1.4322390542136716 1.9818234457863284 4.8463015542136718 3.5276582797982741
431 1 0 1 1 1 3.400390625 1.4203717174748125 1.9800189075251875 4.8207623424748123 3.484315318878894
512 1 0 1 1 1 3.390625 1.3904025237614437 2.0002224762385561 4.7810275237614439 3.4389978556789251
609 1 0 1 1 1 3.298828125 1.4261187436494405 1.8727093813505595 4.7249468686494405 3.388216818547872
724 1 0 1 1 1 3.296875 1.4244681776161572 1.8724068223838428 4.7213431776161574 3.3342226764529732
861 1 0 1 1 1 3.228515625 1.3906760184906792 1.8378396065093208 4.6191916434906792 3.2745097253507098
1024 1 0 1 1 1 3.19140625 1.3743827559608652 1.8170234940391348 4.5657890059608652 3.2105263768737582
1218 1 0 1 1 1 3.138671875 1.4205331658548286 1.7181387091451714 4.5592050408548284 3.1406325991608623
1448 1 0 1 1 1 3.044921875 1.3691933409286814 1.6757285340713186 4.4141152159286818 3.0651358501297685
1722 1 0 1 1 1 2.96875 1.3134111784506255 1.6553388215493745 4.2821611784506253 2.9832885070240867
2048 1 0 1 1 1 2.830078125 1.3272816981384574 1.5027964268615426 4.1573598231384574 2.8948076546856032
2435 1 0 1 1 1 2.76953125 1.3496427645775442 1.4198884854224558 4.1191740145775437 2.7992935170745836
2896 1 0 1 1 1 2.6953125 1.3566309931825253 1.3386815068174747 4.0519434931825256 2.696785125819698
3444 1 0 1 1 1 2.650390625 1.3362475732643238 1.3141430517356762 3.9866381982643238 2.5865023716943427
4096 1 0 1 1 1 2.45703125 1.2950717118165904 1.1619595381834096 3.7521029618165906 2.4683647728034064
4871 1 0 1 1 1 2.396484375 1.31565440762509 1.08082996737491 3.71213878262509 2.3422146693541643
5793 1 0 1 1 1 2.267578125 1.3005657333488578 0.96701239165114217 3.5681438583488578 2.2082887807218827
6889 1 0 1 1 1 2.146484375 1.2957960566767526 0.85068831832324743 3.4422804316767524 2.0667216348187725
8192 1 0 1 1 1 2.064453125 1.2596966730805692 0.80475645191943079 3.324149798080569 1.9180273060065101
9742 1 0 1 1 1 1.818359375 1.2083429985329985 0.61001637646700146 3.0267023735329985 1.7625953906623166
11585 1 0 1 1 1 1.66015625 1.1644331138011466 0.49572313619885344 2.8245893638011466 1.6015737609655609
13777 1 0 1 1 1 1.48046875 1.1328614753398571 0.34760727466014285 2.6133302253398574 1.4365150980444186
16384 1 0 1 1 1 1.267578125 1.0490344053978473 0.21854371960215269 2.3166125303978475 1.2692420305501857
19484 1 0 1 1 1 1.111328125 0.98586318370071846 0.12546494129928154 2.0971913087007183 1.1019520231772675
23170 1 0 1 1 1 0.978515625 0.9329410515280282 0.045574573471971802 1.9114566765280281 0.93744351996126873
27554 1 0 1 1 1 0.775390625 0.8050354271051211 -0.029644802105121104 1.5804260521051212 0.77875054179985947
32768 1 0 1 1 1 0.6484375 0.78228771590131585 -0.13385021590131585 1.4307252159013157 0.62918415946519657
38968 1 0 1 1 1 0.5625 0.72419737608633505 -0.16169737608633505 1.2866973760863352 0.4920750505440013
46341 1 0 1 1 1 0.384765625 0.63984032357855014 -0.25507469857855014 1.0246059485785501 0.37040842254275486
55109 1 0 1 1 1 0.267578125 0.53879222197782006 -0.27121409697782006 0.80637034697782006 0.26658949545314814
65536 1 0 1 1 1 0.1875 0.45545186267839671 -0.26795186267839671 0.64295186267839677 0.18199116936193271
}\learningData
\begin{groupplot}[experiment axis,scale only axis,width=0.37\linewidth,height=2.4cm,
  axis background/.style={fill=black!1.5},
  title style={font=\scriptsize\bfseries,text=black!78,
    at={(axis description cs:0.5,1.04)},anchor=south},
  major grid style={black!14,densely dashed,line width=0.25pt},
  every axis plot/.append style={line cap=round,line join=round},
  legend style={rounded corners=1.2pt,draw=black!50,line width=0.4pt,
    fill=white,fill opacity=0.97,text opacity=1,inner xsep=3pt,inner ysep=2pt},
  group style={group size=2 by 2,horizontal sep=1.55cm,vertical sep=1.85cm}]
\nextgroupplot[
  title={(a) Fixed true reward},xmode=log,
  xlabel={Training trajectories $n$},ylabel={Mean regret},
  xmin=14,xmax=38000,ymin=-0.01,ymax=0.30,
  xtick={100,1000,10000},ytick={0,0.1,0.2,0.3},
  yticklabel style={/pgf/number format/fixed,/pgf/number format/precision=2},
  legend style={at={(0.98,0.98)},anchor=north east}]
\addplot[draw=none,name path=fixedBandLower,forget plot]
  table[x=n,y=lower] {\fixedRiskData};
\addplot[draw=none,name path=fixedBandUpper,forget plot]
  table[x=n,y=upper] {\fixedRiskData};
\addplot[draw=none,fill=expBlue,fill opacity=0.14,forget plot]
  fill between[of=fixedBandLower and fixedBandUpper];
\addplot[expBlue,line width=1.1pt] table[x=n,y=exact] {\fixedRiskData};
\addlegendentry{Outcome}
\addplot[expBlue,only marks,mark=*,mark repeat=4,forget plot]
  table[x=n,y=mean] {\fixedRiskData};
\addplot[expOrange,dashed,line width=1pt] coordinates {(14,0.015625) (38000,0.015625)};
\addlegendentry{Process}
\node[font=\tiny,text=expOrange,anchor=south east,inner sep=1pt] at (axis cs:33000,0.015625) {$k=1$};
\addplot[expOrange,dashed,forget plot] coordinates {(14,0.03125) (38000,0.03125)};
\node[font=\tiny,text=expOrange,anchor=south east,inner sep=1pt] at (axis cs:6500,0.03125) {$k=2$};
\addplot[expOrange,dashed,forget plot] coordinates {(14,0.0625) (38000,0.0625)};
\node[font=\tiny,text=expOrange,anchor=south east,inner sep=1pt] at (axis cs:33000,0.0625) {$k=4$};
\addplot[expOrange,dashed,forget plot] coordinates {(14,0.125) (38000,0.125)};
\node[font=\tiny,text=expOrange,anchor=south east,inner sep=1pt] at (axis cs:33000,0.125) {$k=8$};
\nextgroupplot[
  title={(b) Effect of PRM accuracy},
  xlabel={Incorrect PRM rankings $k$},ylabel={Training trajectories},
  ylabel style={xshift=2pt},
  xmin=0.6,xmax=8.4,ymin=0,ymax=16000,
  xtick={1,2,4,8},ytick={0,5000,10000,15000},
  yticklabel style={/pgf/number format/fixed,/pgf/number format/1000 sep={\,}},
  legend style={at={(0.98,0.98)},anchor=north east}]
\addplot[expGray,dashed,line width=1pt] table[x=k,y=exact] {\crossingData};
\addlegendentry{Theory}
\addplot[expBlue,line width=1.1pt,mark=*,mark options={fill=white,line width=0.8pt},experiment interval]
  table[x=k,y=estimate,y error=std] {\crossingData};
\addlegendentry{Estimate $\pm$ std.}
\nextgroupplot[
  title={(c) Effect of horizon},xmode=log,ymode=log,
  xlabel={Scaled sample size $nb^2/H^2$},ylabel={Maximum mean regret / $b$},
  xmin=0.0009,xmax=0.35,ymin=0.09,ymax=8,
  xtick={0.001,0.01,0.1},ytick={0.1,1},
  legend columns=2,
  legend image code/.code={\draw[#1] (0cm,0cm) -- (0.25cm,0cm);},
  legend style={at={(0.02,0.02)},anchor=south west,column sep=1pt,font=\fontsize{6}{7}\selectfont}]
\addplot[black!65,dashed,forget plot] coordinates {(0.0009,1) (0.35,1)};
\addplot[expBlue,solid,line width=1.8pt]
  table[x=scaled_n,y=normalized_risk] {\horizonVIIIData};
\addlegendentry{$H=8$}
\addplot[expBlue,mark=*,mark repeat=4,mark phase=1,mark options={solid,fill=white},forget plot,experiment interval]
  table[x=scaled_n,y=mean,y error=std] {\horizonVIIIMeans};
\addplot[expOrange,dash pattern=on 4pt off 8pt,line width=1pt]
  table[x=scaled_n,y=normalized_risk] {\horizonXVIData};
\addlegendentry{$H=16$}
\addplot[expOrange,mark=square*,mark repeat=4,mark phase=2,mark options={solid,fill=white},forget plot,experiment interval]
  table[x=scaled_n,y=mean,y error=std] {\horizonXVIMeans};
\addplot[expGreen,dash pattern=on 4pt off 8pt,dash phase=4pt,line width=1pt]
  table[x=scaled_n,y=normalized_risk] {\horizonXXXIIData};
\addlegendentry{$H=32$}
\addplot[expGreen,mark=triangle*,mark repeat=4,mark phase=3,mark options={solid,fill=white},forget plot,experiment interval]
  table[x=scaled_n,y=mean,y error=std] {\horizonXXXIIMeans};
\addplot[expGray,dash pattern=on 4pt off 8pt,dash phase=8pt,line width=1pt]
  table[x=scaled_n,y=normalized_risk] {\horizonLXIVData};
\addlegendentry{$H=64$}
\addplot[expGray,mark=diamond*,mark repeat=4,mark phase=4,mark options={solid,fill=white},forget plot,experiment interval]
  table[x=scaled_n,y=mean,y error=std] {\horizonLXIVMeans};
\addplot[black,dashed,line width=0.9pt]
  table[x=scaled_n,
    y expr={(\thisrow{scaled_n}<=0.00146484375) ?
      3.375*exp(-(1024/3)*\thisrow{scaled_n}) :
      13.5*sqrt(3/(32768*\thisrow{scaled_n}))*exp(-0.5)}]
    {\horizonXXXIIData};
\addlegendentry{Lower bound}
\nextgroupplot[
  title={(d) Unknown dynamics},xmode=log,
  xlabel={Training trajectories $n$},ylabel={Mean regret / $b_\alpha$},
  xmin=0.8,xmax=80000,ymin=-0.4,ymax=5.8,
  xtick={1,10,100,1000,10000},ytick={0,1,2,3,4,5},
  legend columns=3,
  legend style={at={(0.98,0.98)},anchor=north east,font=\tiny,column sep=1pt}]
\addplot[draw=none,name path=processBandLower,forget plot]
  table[x=n,y=process_lower] {\learningData};
\addplot[draw=none,name path=processBandUpper,forget plot]
  table[x=n,y=process_upper] {\learningData};
\addplot[draw=none,fill=expOrange,fill opacity=0.14,forget plot]
  fill between[of=processBandLower and processBandUpper];
\addplot[draw=none,name path=outcomeBandLower,forget plot]
  table[x=n,y=outcome_lower] {\learningData};
\addplot[draw=none,name path=outcomeBandUpper,forget plot]
  table[x=n,y=outcome_upper] {\learningData};
\addplot[draw=none,fill=expBlue,fill opacity=0.14,forget plot]
  fill between[of=outcomeBandLower and outcomeBandUpper];
\addplot[expOrange,line width=1.1pt] table[x=n,y=process_exact] {\learningData};
\addlegendentry{Process}
\addplot[expOrange,only marks,mark=square*,mark repeat=4,forget plot]
  table[x=n,y=process_mean] {\learningData};
\addplot[expBlue,line width=1.1pt] table[x=n,y=outcome_exact] {\learningData};
\addlegendentry{Outcome}
\addplot[expBlue,only marks,mark=*,mark repeat=4,forget plot]
  table[x=n,y=outcome_mean] {\learningData};
\addplot[expGray,dashed] coordinates {(0.8,1) (80000,1)};
\addlegendentry{Process floor}
\end{groupplot}
\end{tikzpicture}
\caption{Process and outcome learning. (a) Mean regret at a fixed true reward. (b) Number of training trajectories required for outcome regret to fall below process regret. (c) Maximum expected regret of the moment estimator over reward gaps, with a minimax lower bound. (d) Mean regret under unknown transition model. Shading and error bars show one standard deviation across runs; panel (b) uses the standard deviation of bootstrap estimates.}
\label{fig:selected_experiments}
\end{figure}
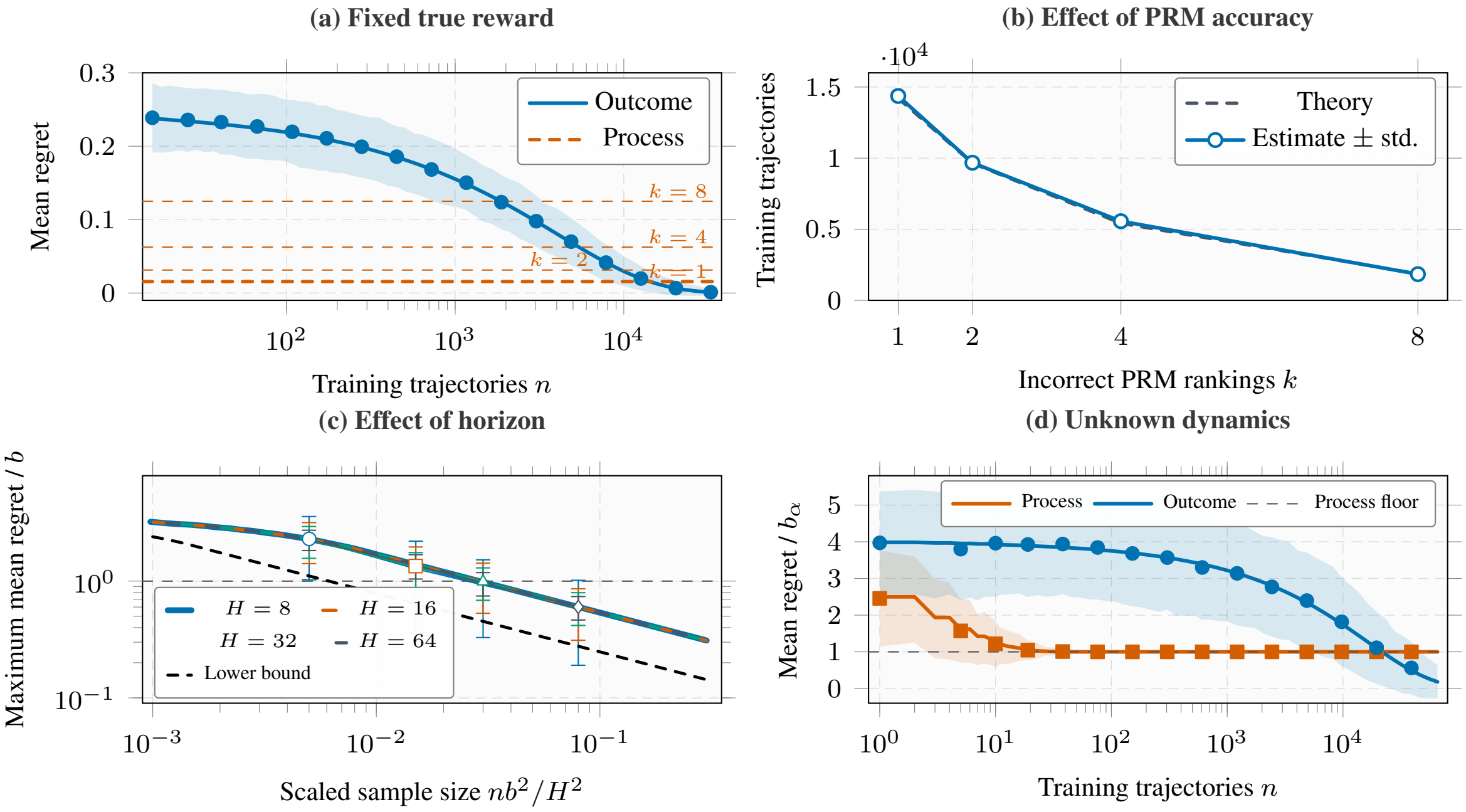

We set $H=32$ and $\alpha=1/128$ and fix one true sign vector in~\eqref{eq:informative_chain}. The PRMs have $k\in\{1,2,4,8\}$ incorrect rankings, and each larger error set contains the smaller ones. All comparisons use the same true task and the same $512$ independently generated training datasets. The process learner has regret $2k\alpha$, and the outcome learner uses the moment estimator from Appendix~\ref{app:finite_outcome_bounds}.
Fewer PRM errors lower process regret while leaving the outcome learning curve unchanged (Figure~\ref{fig:selected_experiments}(a)). The outcome learner needs an estimated $1{,}840$ training trajectories at $k=8$ and $14{,}372$ at $k=1$ to achieve lower mean regret than the process learner. Panel (b) gives the theoretical sample sizes, $1{,}863$ and $14{,}211$. We show  all four comparisons and the bootstrap procedure in Appendix~\ref{app:control_prm_accuracy}.

\subsection{Effect of Horizon Length}

For $H\in\{8,16,32,64\}$, we set $k=H/8$ and vary $\alpha$ over the fixed range $0<\alpha\le\alpha_0=1/(4H)$. The maximum process regret is $b=1/16$ at every horizon. At each sample size, we numerically maximize the expected regret of the moment estimator over this range. We generate $256$ independent datasets at the maximizing value of $\alpha$ and evaluate the estimator on these datasets. We also maximize the unified minimax lower bound in~\eqref{eq:informative_sharp_lower} over the same range and plot the result.
The regret curves nearly coincide when we divide regret by $b$ and scale the sample size to $nb^2/H^2$ (Figure~\ref{fig:selected_experiments}(c)). The outcome estimator requires $473$, $1{,}893$, $7{,}573$, and $30{,}293$ trajectories for its maximum expected regret to fall below $b$. When the horizon doubles, the estimator needs approximately four times as many trajectories, consistent with the $H^2/b^2$ dependence in Appendix~\ref{app:finite_gap_range}.

\subsection{Learning with Unknown Dynamics}

We use the family with unknown transitions from Section~\ref{sec:learning_dynamics}, with $m=8$, $k=1$, $\gamma=1/4$, and $\alpha=1/256$. We keep the true reward, transition signs, and PRM fixed across $512$ independent runs. Both learners estimate the transition signs, and the outcome learner also estimates the true reward preferences. Process regret decreases toward $b_\alpha=1/256$, while outcome regret continues to fall (Figure~\ref{fig:selected_experiments}(d)).
We estimate that the outcome learner achieves lower mean regret than the process learner after $22{,}530$ training trajectories. The expected regret formulas give $21{,}681$ trajectories. We also vary the transition strength in Appendix~\ref{app:control_unknown_dynamics} to examine its effect on process learning.




\section{Conclusion}
\label{sec:conclusion}

We compare policy learning from an informative but imperfect PRM with learning from unbiased outcome feedback under the same rollout budget. We establish matching crossover scales and exact process bias floors for known and unknown transition dynamics. With unknown dynamics, the process learner improves its transition estimates but maintains a nonzero regret floor. Our certificates relate persistent regret to accumulated reward error within the policy class, accounting for potential shaping and reward scale. For compact convex occupancy sets in finite tabular MDPs, we characterize the maximum loss in expected true return allowed by an additive tolerance in PRM value comparisons. Policy constraints can therefore yield much smaller bounds than global STARC guarantees. Our tabular experiments support the predicted learning curves and show lower mean regret for the hybrid learner than for both baselines.

\IfFileExists{main.bib}{%
  \IfFileExists{iclr2027_conference.bst}{%
    \bibliographystyle{iclr2027_conference}%
  }{%
    \PackageWarningNoLine{paper}{iclr2027_conference.bst not found; using plainnat}%
    \bibliographystyle{plainnat}%
  }%
  \bibliography{main}%
}{%
  \PackageWarningNoLine{paper}{main.bib not found; citations will be unresolved}%
}

\newpage
\appendix
\section*{\fontsize{13}{14}\selectfont Appendix}

\section{Finite-Budget Feedback Separation}
\label{app:finite_budget}

We prove Theorem~\ref{thm:finite_budget} and Corollary~\ref{cor:finite_budget_gapfree} by bounding the uncertainty left by each feedback protocol. For process learning, the unknowns are the locations of the PRM errors; for outcome learning, they are the true action preferences.

\subsection{Task Family and Minimax Risk}

Fix $H\ge4$, $1\le k\le H/4$, and $0<\alpha\le1/(4H)$. Let
\[
\Omega_{H,k}:=\left\{(\omega,z)\in\{-1,+1\}^H\times\{-1,+1\}^H:
\big|\{h\in[H]:\omega_h\ne z_h\}\big|=k\right\}.
\]
The state at stage $h$ is $s_h$, and either action leads deterministically to $s_{h+1}$. The rewards on reachable pairs are those in~\eqref{eq:informative_chain}; set both rewards to zero on unreachable pairs. Conditional on the training history and the current action trajectory, each outcome is a fresh Bernoulli observation with the parameter specified in Section~\ref{sec:finite_budget}. Thus, $\E[Y\mid x]=R_\omega(x)$ and $R_\omega(x),\widehat R_z(x)\in[1/4,3/4]$. The policy class is the full Markov class.

Both learners know $H,k,\alpha$ and the common dynamics. A process learner receives $\hat r^z$ and trajectories without true rewards or outcomes. An outcome learner receives trajectories and terminal outcomes, without $\hat r^z$. For a learner $\mathsf A_q$ using at most $n$ trajectories under protocol $q$, define
\begin{equation}
\mathcal R_q(n;\alpha):=
\inf_{\mathsf A_q}\ \sup_{(\omega,z)\in\Omega_{H,k}}
\E_{\mathsf A_q,\omega,z}
\big[J_\omega(\pistar_\omega)-J_\omega(\pihat_q)\big],
\label{eq:finite_risk_definition}
\end{equation}
where the expectation is over learner randomization and observation noise, and $J_\omega$ averages over deployment of the output policy. Training policies may depend on previous observations. Each instance has a fixed PRM, and each PRM vector is compatible with every choice of $k$ error locations.

\subsection{Process Minimax Risk}
\label{app:finite_process_risk}

\noindent\textit{Exact process minimax risk.}
The true-optimal policy follows $\omega_h$ and has value $1/2+H\alpha$.
Following the PRM signs $z_h$ gives value $1/2+(H-2k)\alpha$ and regret
$2k\alpha$. This requires no process trajectories, so
\[
\mathcal R_{\proc}(n;\alpha)\le2k\alpha.
\]

For a matching lower bound, fix $z$ and draw
$I=\{h:\omega_h\ne z_h\}$ uniformly among the $k$-subsets of $[H]$.
Process transcripts have the same distribution for every $I$. Let $p_h$ be
the probability that the output follows $z_h$ at stage $h$, averaging learner
and deployment randomization. Then $p_h$ is independent of $I$, and
\begin{equation}
\begin{aligned}
\E_I\big[J_\omega(\pistar_\omega)-J_\omega(\pihat_{\proc})\big]
&=
2\alpha\sum_{h=1}^{H}
\left[
\left(1-\frac{k}{H}\right)(1-p_h)
+
\frac{k}{H}p_h
\right]\\
&=
2k\alpha
+
2\alpha\left(1-\frac{2k}{H}\right)
\sum_{h=1}^{H}(1-p_h).
\end{aligned}
\end{equation}
The final term is nonnegative because $k/H<1/2$. This Bayes risk lower-bounds
the minimax risk, so
\[
\mathcal R_{\proc}(n;\alpha)\ge2k\alpha.
\]
Combining the two bounds gives the exact identity
\[
\mathcal R_{\proc}(n;\alpha)=2k\alpha
\qquad\text{for every }n\ge0.
\]
\hfill$\square$

The uniform policy, for comparison, has value $1/2$ and regret $H\alpha$.

\subsection{Outcome Risk Bounds}
\label{app:finite_outcome_bounds}
\paragraph{Adaptive lower bound.}

Every true sign vector $\omega$ appears in $\Omega_{H,k}$, and outcome observations depend on $\omega$ alone. We can therefore average over a uniform $\omega$ to lower-bound the outcome minimax risk. We use binary testing and the KL chain rule for adaptive observations.

Fix a learner and two sign vectors $\omega,\omega'$ that differ only at
coordinate $h$. For any action trajectory $x$, let $p=R_\omega(x)$, $q=R_{\omega'}(x)$. Then $|p-q|=2\alpha$ and $p,q\in[1/4,3/4]$. Taylor's theorem applied to $u\mapsto \operatorname{kl}(u,q)$ gives, for some $\xi$ between $p$ and $q$,
\[
\operatorname{kl}(p,q)=\frac{(p-q)^2}{2\xi(1-\xi)}\le\frac{8}{3}(p-q)^2.
\]
Hence
\begin{equation}
\operatorname{kl}\!\left(R_\omega(x),R_{\omega'}(x)\right)
\le
\frac{32}{3}\alpha^2.
\label{eq:informative_one_rollout_kl}
\end{equation}

Conditional on any training history, the learner uses the same
action-selection rule under the two tasks, so the conditional action
probabilities cancel in the KL chain rule. Let $P_\omega$ and
$P_{\omega'}$ denote the resulting transcript distributions, including
the learner's random seed. Then
\begin{equation}
\KL(P_\omega\|P_{\omega'})
\le
\sum_{i=1}^n\E_\omega\operatorname{kl}\!\left(R_\omega(x_i),R_{\omega'}(x_i)\right)
\le
\frac{32}{3}n\alpha^2
=:K_n.
\label{eq:informative_transcript_kl}
\end{equation}

Under an equal prior on this pair, any decision for the sign at stage $h$, including a randomized final action, has average error at least $(1-\TV(P_\omega,P_{\omega'}))/2$. Let $A(P,Q)=\int\sqrt{dP\,dQ}$ be the Hellinger affinity. The Jensen and Cauchy--Schwarz inequalities give $A(P,Q)\ge e^{-\KL(P\|Q)/2}$ and $\TV(P,Q)\le\sqrt{1-A(P,Q)^2}$, respectively. Thus,
\[
\TV(P_\omega,P_{\omega'})\le\sqrt{1-e^{-K_n}}.
\]
Average over the other $H-1$ signs and sum over $h$. Each wrong action costs $2\alpha$ in true return, so
\[
\mathcal R_{\out}(n;\alpha)
\ge H\alpha\left(1-\sqrt{1-e^{-32n\alpha^2/3}}\right).
\]
For $x\ge0$, let $v=\sqrt{1-e^{-x}}\in[0,1)$. Then
\[
\frac{1-\sqrt{1-e^{-x}}}{e^{-2x}}
=\frac{1}{(1-v)(1+v)^2}.
\]
The function $(1-v)(1+v)^2$ is maximized on $[0,1]$ at $v=1/3$, where it equals $32/27$. Therefore,
\begin{equation}
\mathcal R_{\out}(n;\alpha)
\ge\frac{27}{32}H\alpha e^{-64n\alpha^2/3}.
\label{eq:informative_sharp_lower}
\end{equation}

\paragraph{Constructive upper bound.}
For $n\ge0$ and $0<\beta\le1/4$, let
$Z_{n,\beta}\sim\operatorname{Bin}(n,1/2+\beta)$ and define
\begin{equation}
p_n(\beta)
:=
\Pr(Z_{n,\beta}<n/2)
+\tfrac12\Pr(Z_{n,\beta}=n/2).
\label{eq:binomial_error}
\end{equation}
In particular, $p_0(\beta)=1/2$.

\begin{lemma}[Binary testing error]
\label{lem:binary_advantage}
For $n\ge1$ and $0<\beta\le1/4$,
\begin{equation}
2p_n(\beta)
\le
(1-4\beta^2)^{n/2}
\le
e^{-2n\beta^2}.
\label{eq:binary_advantage}
\end{equation}
\end{lemma}
\begin{proof}
Let $P_+$ and $P_-$ be the laws of $n$ independent Bernoulli observations with parameters $1/2+\beta$ and $1/2-\beta$. Majority voting with fair tie breaking is Bayes optimal under equal priors, with error $p_n(\beta)$. Therefore,
\[
2p_n(\beta)
=
\sum_y\min\{P_+(y),P_-(y)\}
\le
\sum_y\sqrt{P_+(y)P_-(y)}
=
(1-4\beta^2)^{n/2}.
\]
The last equality follows by factoring over the independent observations, and $1-u\le e^{-u}$ gives the exponential bound. In particular, $p_n(\beta)<1/2$ for $n\ge1$.
\end{proof}

Sample $n$ trajectories with independent uniform actions. Set $\widehat\omega_h$ to the sign of $\sum_i x_{ih}(2Y_i-1)$, breaking ties independently and uniformly, and deploy the corresponding deterministic actions. For each $h$, the variables $V_{ih}:=\omega_hx_{ih}(2Y_i-1)$ are independent across trajectories,
take values in $\{-1,+1\}$, and satisfy
\[
\E V_{ih}
=
2\omega_h\E\!\left[x_{ih}\left(Y_i-\frac12\right)\right]
=
2\alpha.
\]
The last equality follows by averaging over the independent uniform action coordinates in $R_\omega(x)$. Thus $\Pr(V_{ih}=+1)=1/2+\alpha$, and the sign-estimation error at each coordinate is exactly $p_n(\alpha)$. Since every incorrect action incurs regret $2\alpha$,
\begin{equation}
\E\bigl[J_\omega(\pistar_\omega)
-J_\omega(\pihat_{\mathrm{mom}})\bigr]
=
2H\alpha\,p_n(\alpha)
\qquad
\text{for every }(\omega,z)\in\Omega_{H,k}.
\label{eq:exact_outcome_curve}
\end{equation}
Lemma~\ref{lem:binary_advantage}, together with $p_0(\alpha)=1/2$,
therefore gives, for every $n\ge0$,
\[
\mathcal R_{\out}(n;\alpha)
\le
2H\alpha\,p_n(\alpha)
\le
H\alpha e^{-2n\alpha^2}.
\]
Together with~\eqref{eq:informative_sharp_lower}, this proves the outcome risk bounds in~\eqref{eq:finite_budget_risks}.

\subsection{Finite-Budget Reversal}
\label{app:finite_reversal}
\paragraph{Strict minimax comparison.}
Write $\varrho=k/H\in(0,1/4]$. The lower bound in~\eqref{eq:informative_sharp_lower} exceeds the exact process risk $2k\alpha$ whenever
\begin{equation}
n<\frac{3}{64\alpha^2}\log\frac{27}{64\varrho}.
\label{eq:informative_small_budget}
\end{equation}
The outcome upper bound is strictly below $2k\alpha$ whenever
\begin{equation}
n>\frac{1}{2\alpha^2}\log\frac{1}{2\varrho}.
\label{eq:informative_large_budget}
\end{equation}
For $0<\varrho\le1/4$,
\[
\log\frac{27}{64\varrho}
\ge
\frac14\log\frac1\varrho,
\]
because $\varrho^{3/4}\le4^{-3/4}<27/64$. Consequently, $c=3/512$ and $C=1$ give the strict comparisons in Theorem~\ref{thm:finite_budget}. The outcome minimax risk is nonincreasing in $n$, since additional observations may be ignored, whereas the process risk is constant. These comparisons locate the first budget at which outcome has strictly smaller minimax risk at scale
$\Theta(\alpha^{-2}\log(H/k))$.

\paragraph{Moment-estimator comparison.}
By~\eqref{eq:exact_outcome_curve}, on every task,
\[
\E\bigl[J_\omega(\pistar_\omega)
-J_\omega(\pihat_{\mathrm{mom}})\bigr]
-2k\alpha
=
2\alpha\bigl(Hp_n(\alpha)-k\bigr).
\]
Thus this estimator has strictly smaller regret than the PRM-optimal policy exactly when $p_n(\alpha)<k/H$. As the Bayes error of the binary experiment, $p_n(\alpha)$ is nonincreasing in $n$: additional observations can be ignored. The first strict crossing for this estimator is therefore the smallest
$n$ satisfying $p_n(\alpha)<k/H$.

\subsection{A Range of Reward Gaps}
\label{app:finite_gap_range}

Smaller reward gaps make individual errors less costly but also make action preferences harder to infer from outcomes. Taking the worst case over a fixed range accounts for both effects and expresses the crossover budget in terms of the maximal process regret.

\begin{corollary}[Bias-dependent minimax crossover]
\label{cor:finite_budget_gapfree}
Fix $0<\alpha_0\le1/(4H)$ and include all amplitudes $0<\alpha\le\alpha_0$, with $\alpha$ disclosed to both learners. Let $\mathcal R_q^{\le\alpha_0}(n)$ denote the minimax risk over this family and set $b=2k\alpha_0$. For $n\ge1$,
\begin{equation}
\mathcal R_{\proc}^{\le\alpha_0}(n)=b,
\qquad
\mathcal R_{\out}^{\le\alpha_0}(n)
=\Theta\!\left(H\min\{\alpha_0,n^{-1/2}\}\right).
\label{eq:gapfree_risks}
\end{equation}
Process has strictly smaller minimax risk for $n\le H^2/(1024b^2)$, and outcome has strictly smaller minimax risk for $n\ge H^2/b^2$.
\end{corollary}

\begin{proof}[Proof of Corollary~\ref{cor:finite_budget_gapfree}]
Fix the family with $(\omega,z)\in\Omega_{H,k}$ and $0<\alpha\le\alpha_0$. The instance amplitude is disclosed to both learners. The process lower bound at $\alpha=\alpha_0$ is $b=2k\alpha_0$, and following $z$ has loss at most $b$ throughout the family. Hence, $\mathcal R_{\proc}^{\le\alpha_0}(n)=b$.

For the outcome lower bound at $n\ge1$, choose the admissible amplitude
\[
\alpha_n:=\min\{\alpha_0,1/(16\sqrt n)\}.
\]
Then $(64/3)n\alpha_n^2\le1/12$. Restricting to this amplitude and applying~\eqref{eq:informative_sharp_lower} gives
\begin{equation}
\mathcal R_{\out}^{\le\alpha_0}(n)
\ge\frac{27}{32}H\alpha_n e^{-1/12}
\ge\frac{99}{128}H\alpha_n
>\frac{3H}{4}\min\left\{\alpha_0,\frac{1}{16\sqrt n}\right\},
\label{eq:informative_gapfree_lower}
\end{equation}
where $e^{-1/12}\ge1-1/12=11/12$. For the upper bound, define
\[
\alpha_n^{\rm up}:=\min\{\alpha_0,1/(2\sqrt n)\}.
\]
The function $\alpha e^{-2n\alpha^2}$ is maximized over $(0,\alpha_0]$ at $\alpha_n^{\rm up}$. Therefore, the same moment estimator gives
\begin{equation}
\mathcal R_{\out}^{\le\alpha_0}(n)
\le H\alpha_n^{\rm up}e^{-2n(\alpha_n^{\rm up})^2}
\le H\min\left\{\alpha_0,\frac{1}{2\sqrt{en}}\right\}.
\label{eq:informative_gapfree_upper}
\end{equation}
Equations~\eqref{eq:informative_gapfree_lower}--\eqref{eq:informative_gapfree_upper} prove~\eqref{eq:gapfree_risks}, with universal constants. At $n=0$, symmetry gives the exact outcome risk $H\alpha_0$.

Because $k\le H/4$, we have $\alpha_0\ge2b/H$. If $1\le n\le H^2/(1024b^2)$, then $1/(16\sqrt n)\ge2b/H$, so
\[
\mathcal R_{\out}^{\le\alpha_0}(n)\ge\frac32b
>\mathcal R_{\proc}^{\le\alpha_0}(n).
\]
At $n=0$, the same strict comparison follows from $H\alpha_0\ge2b$. If $n\ge H^2/b^2$, Equation~\eqref{eq:informative_gapfree_upper} instead gives
\[
\mathcal R_{\out}^{\le\alpha_0}(n)\le b/(2\sqrt e)
<\mathcal R_{\proc}^{\le\alpha_0}(n).
\]
These inequalities prove the claimed budget intervals and the matching scale $\Theta(H^2/b^2)$.
\end{proof}

Over the fixed amplitude range, gaps of order $n^{-1/2}$ determine the worst-case outcome rate at large budgets. For an individual task with a fixed amplitude, Equation~\eqref{eq:exact_outcome_curve} gives an exponential decrease in expected regret. At fixed $H$ and $k$, the crossover scales as $\alpha^{-2}$; varying the number of PRM errors at a fixed amplitude gives the logarithmic dependence in Theorem~\ref{thm:finite_budget}.


\section{Feedback Separation with Unknown Dynamics}
\label{app:learning_dynamics}

In this family, the PRM ranks intermediate states, and both learners must estimate which actions reach them. The process learner uses these transition estimates to follow the PRM preferences. The outcome learner also uses terminal observations to estimate the true reward preferences.

\subsection{Task Family and Information}

Let $m\ge4$, $1\le k\le m/4$, $0<\gamma\le1/4$, and $0<\alpha\le1/(4m)$. The horizon is $H=2m$, and the policy class is the full Markov class. At stage $2j-1$, the learner chooses $x_j\in\{-1,+1\}$ at a decision state $s_j$. An unknown vector $\theta\in\{-1,+1\}^m$ determines the transition to a reward state $u_{j,v_j}$:
\begin{equation}
\Pr(v_j=v\mid x_j)=\frac12+\gamma\theta_jx_jv,
\qquad v\in\{-1,+1\}.
\label{eq:learning_transition}
\end{equation}
At stage $2j$, both actions have the same reward and lead to $s_{j+1}$, or to termination when $j=m$. The true and PRM rewards are zero at decision states and, at reward states, are
\begin{equation}
r_{2j}^\omega(u_{j,v},a)=\frac{1}{2m}+\alpha\omega_jv,
\qquad
\hat r_{2j}^z(u_{j,v},a)=\frac{1}{2m}+\alpha z_jv.
\label{eq:learning_rewards}
\end{equation}
Here $\omega,z\in\{-1,+1\}^m$ differ at exactly $k$ unknown coordinates. Conditional on the training history and the current completed trajectory, each outcome is a fresh draw
\begin{equation}
Y\mid x,v\sim\operatorname{Bernoulli}\!\left(\frac12+\alpha\langle\omega,v\rangle\right).
\label{eq:learning_outcomes}
\end{equation}
At stage $2j-1$, the reachable state is $s_j$; at stage $2j$, the reachable states are $u_{j,-1}$ and $u_{j,+1}$. Complete the MDP with a zero-reward absorbing state. At every other state--time pair, both rewards are zero and every action leads to that absorbing state.

Every true and PRM trajectory return lies in $[1/4,3/4]$. Both learners know $m,k,\alpha,\gamma$ and the form of the family. They observe all actions and state labels $v_j$; the transition signs $\theta$ are unknown. The process learner receives the complete fixed reward function $\hat r^z$ and no outcomes. The outcome learner receives terminal outcomes and no PRM. Both may adapt their training policies to the observed history. Their minimax risks, denoted by $\mathcal R_q^{\rm dyn}(n;\alpha,\gamma)$, take the infimum over learners using at most $n$ trajectories and returning a Markov policy, and the supremum over all triples $(\theta,\omega,z)$ in this family.

Conditioning on the action in~\eqref{eq:learning_transition} gives $\E[v_j\mid x_j]=2\gamma\theta_jx_j$. Thus, every Markov policy satisfies $J(\pi)=1/2+2\alpha\gamma\sum_j\theta_j\omega_j\E_\pi[x_j]$. Maximizing each summand gives the true-optimal decision $x_j=\theta_j\omega_j$; replacing $\omega_j$ by $z_j$ gives the PRM-optimal decision $x_j=\theta_jz_j$. A wrong decision costs $4\alpha\gamma$ in expected true return. The uniform policy has regret $2m\alpha\gamma$, whereas exact PRM optimization has regret
\begin{equation}
b_\alpha=4k\alpha\gamma.
\label{eq:learning_floor}
\end{equation}
To implement the PRM-optimal policy, the process learner must estimate the transition signs. Under a uniform prior on $\theta$, either action at a decision state is equally likely to be optimal before any trajectories are observed.

\subsection{Exact Process Minimax Risk}
\label{app:learning_process_risk}

For fixed $\alpha$ and $\gamma$, abbreviate the binomial errors defined
in~\eqref{eq:binomial_error} by $p_n=p_n(\alpha)$ and $q_n=p_n(\gamma)$,
and write
\[
s_n:=1-2q_n,\qquad D_n:=4m\alpha\gamma q_n.
\]
In particular, $p_0=q_0=1/2$ and $s_0=0$.

\paragraph{Exact process minimax risk.}
For block $j$ of rollout $i$, the observation $W_{ij}:=x_{ij}v_{ij}$
satisfies
\[
\Pr(W_{ij}=w\mid\theta,\mathrm{past},x_{ij})
=\frac12+\gamma\theta_jw.
\]
Thus, conditional on $\theta$, the entries of $W$ are independent,
and their law does not depend on the training actions. Let
\[
\widehat\theta_j
=\operatorname{sign}\!\left(\sum_{i=1}^{n}W_{ij}\right),
\]
with independent fair tie breaking, and deploy
$\widehat x_j=z_j\widehat\theta_j$.
The transition estimate is wrong with probability $q_n$.
Consequently, the deployed action is wrong with probability $q_n$
at each of the $m-k$ correctly ranked coordinates and $1-q_n$
at each of the $k$ reversed coordinates. Its regret is therefore
\[
4\alpha\gamma\bigl[(m-k)q_n+k(1-q_n)\bigr]
=4\alpha\gamma\bigl[k+(m-2k)q_n\bigr].
\]
This gives an upper bound on the process minimax risk.

For the matching lower bound, fix $z$, draw $\theta$ uniformly, and
draw $I=\{j:z_j\ne\omega_j\}$ uniformly among the $k$-subsets of $[m]$,
independently of $\theta$. Pad any learner using at most $n$ trajectories
to exactly $n$ without changing its output. Conditional on its
independent random seed, $W$ reconstructs the process transcript;
conversely, the transcript determines $W$. Thus $W$ contains all the
information about $\theta$, while neither $W$ nor the seed provides
information about $I$. In particular,
\[
\E[\omega_j\theta_j\mid W]
=\left(1-\frac{2k}{m}\right)z_j\E[\theta_j\mid W].
\]
Since $k<m/2$, the Bayes action is the majority-vote rule above.
Its transition-sign error is $q_n$, so
\[
\E\bigl|\E[\theta_j\mid W]\bigr|=1-2q_n=s_n.
\]
Its Bayes regret is
\[
2m\alpha\gamma
\left[1-\left(1-\frac{2k}{m}\right)s_n\right]
=4\alpha\gamma\bigl[k+(m-2k)q_n\bigr].
\]
This lower-bounds the minimax risk. Combining both directions gives
\begin{equation}
\mathcal R_{\proc}^{\rm dyn}(n;\alpha,\gamma)
=4\alpha\gamma\bigl[k+(m-2k)q_n\bigr]
=D_n+s_nb_\alpha.
\label{eq:learning_process_exact}
\end{equation}
This proves the process identity in
Theorem~\ref{thm:learning_dynamics}.

\subsection{Outcome Risk Bounds}
\label{app:learning_outcome_bounds}

\paragraph{Transition-aware adaptive lower bound.}
Draw $\theta$ and $\omega$ independently and uniformly; every pair is
compatible with a PRM having $k$ errors. Fix any learner using at
most $n$ rollouts, pad it to $n$ without changing its output, and
condition on its independent random seed $\xi$.

Generate the entire transition array $W=(W_{ij})$ in advance,
independently conditional on $\theta$, with
$\Pr(W_{ij}=w\mid\theta)=1/2+\gamma\theta_jw$, and set
$v_{ij}=x_{ij}W_{ij}$ when the learner chooses $x_{ij}$.
Then $W$ is independent of $\omega$ even under adaptive actions.
Given $(W,\xi)$ and the preceding outcomes, all actions and states
in the next rollout are determined; conversely, the transcript
recovers $W$. The likelihood therefore factors as
\begin{equation}
\begin{aligned}
\Pr(W,Y_{1:n}\mid\theta,\omega,\xi)
&=\prod_{i,j}(1/2+\gamma\theta_jW_{ij})\\
&\quad\times\prod_{i=1}^n
R_\omega(v_i)^{Y_i}[1-R_\omega(v_i)]^{1-Y_i},
\end{aligned}
\label{eq:learning_adaptive_factorization}
\end{equation}
where $R_\omega(v)=1/2+\alpha\langle\omega,v\rangle$ and
$v_i=v_i(W,Y_{<i},\xi)$ is the same function of the observed data
under every hidden parameter. The two factors depend only on
$\theta$ and $\omega$, respectively, so the product prior gives
\begin{equation}
\Pr(\theta,\omega\mid W,Y,\xi)
=\Pr(\theta\mid W)\Pr(\omega\mid W,Y,\xi).
\label{eq:learning_posterior_factorization}
\end{equation}
Write
\[
A_j(W)=\E[\theta_j\mid W],\qquad
B_j(W,Y,\xi)=\E[\omega_j\mid W,Y,\xi].
\]
The posterior mean of the optimal action $\theta_j\omega_j$ is
$A_jB_j$. A deployed action with conditional mean $a_j\in[-1,1]$
has conditional Bayes regret $2\alpha\gamma(1-a_jA_jB_j)$.
Minimizing over $a_j$ gives $2\alpha\gamma(1-|A_jB_j|)$.
The transition posterior is the same as in the process analysis;
its Bayes error is $q_n$, so
\begin{equation}
\E_W|A_j(W)|=1-2q_n=s_n.
\label{eq:learning_transition_confidence}
\end{equation}

We bound the reward uncertainty uniformly for each fixed $(W,\xi)$.
Reveal the other reward signs and define
\[
\widetilde B_j=\E[\omega_j\mid W,Y,\xi,\omega_{-j}].
\]
The tower property and conditional Jensen inequality give
\begin{equation}
\E[|B_j|\mid W,\xi]
\le\E[|\widetilde B_j|\mid W,\xi].
\label{eq:learning_genie_jensen}
\end{equation}
Fix $W=w$, $\xi$, and $\omega_{-j}=u$.
The conditional prior on $\omega_j$ remains uniform.
Let $Q_+$ and $Q_-$ be the corresponding laws of $Y_{1:n}$ when
$\omega_j=+1$ and $\omega_j=-1$. At any common outcome history
$y_{<i}$, the state vector $v_i(w,y_{<i},\xi)$ is fixed under both
laws, and their conditional success probabilities are
\[
\mu_i^\pm(y_{<i})
=\frac12+\alpha\left(\sum_{\ell\ne j}u_\ell v_{i\ell}
\pm v_{ij}\right).
\]
They lie in $[1/4,3/4]$ and differ in magnitude by $2\alpha$.
The one-rollout bound~\eqref{eq:informative_one_rollout_kl} and the
KL chain rule therefore give
\begin{equation}
\KL(Q_+\|Q_-)
=\sum_{i=1}^n\E_{Q_+}
\operatorname{kl}\!\left(\mu_i^+(Y_{<i}),\mu_i^-(Y_{<i})\right)
\le\frac{32}{3}n\alpha^2=:K_n.
\label{eq:learning_conditional_kl}
\end{equation}
This bound holds uniformly in $w,\xi,u$.
Under the equal-prior mixture of $Q_+$ and $Q_-$,
\[
\E[|\widetilde B_j|\mid W=w,\xi,\omega_{-j}=u]
=\frac12\sum_y|Q_+(y)-Q_-(y)|
=\TV(Q_+,Q_-)
\le\sqrt{1-e^{-K_n}},
\]
where the last step uses the affinity argument in Appendix~B.
Averaging over $u$ and using~\eqref{eq:learning_genie_jensen} yields
\begin{equation}
\E[1-|B_j|\mid W,\xi]\ge\ell_n,
\qquad
\ell_n:=1-\sqrt{1-e^{-32n\alpha^2/3}}.
\label{eq:learning_conditional_reward_error}
\end{equation}
Since $A_j$ is a function of $W$, the conditional bound preserves
the transition uncertainty:
\begin{align*}
\E[1-|A_jB_j|]
&=\E[1-|A_j|]
+\E\!\left[|A_j|\E[1-|B_j|\mid W,\xi]\right]\\
&\ge2q_n+s_n\ell_n.
\end{align*}
Multiplying by $2\alpha\gamma$ and summing over blocks lower-bounds
the Bayes risk of every learner. The scalar inequality used
in~\eqref{eq:informative_sharp_lower} gives
$\ell_n\ge(27/32)e^{-64n\alpha^2/3}$. Hence
\begin{equation}
\begin{aligned}
\mathcal R_{\out}^{\rm dyn}(n;\alpha,\gamma)
&\ge D_n+2s_nm\alpha\gamma\ell_n\\
&\ge D_n+\frac{27}{16}s_nm\alpha\gamma e^{-64n\alpha^2/3}.
\end{aligned}
\label{eq:learning_transition_aware_lower}
\end{equation}

\paragraph{Constructive upper bound.}
Sample trajectories with independent uniform actions. Estimate
$\theta_j$ from $\sum_i x_{ij}v_{ij}$ and $\omega_j$ from
$\sum_i v_{ij}(2Y_i-1)$, break all ties independently and fairly, and
deploy $\widehat\theta_j\widehat\omega_j$.
For a fixed task, let $U_{ij}=\theta_jx_{ij}v_{ij}$.
For one rollout, the joint law factors as
\begin{equation}
\Pr(U=u,v)=2^{-m}\prod_{j=1}^m(1/2+\gamma u_j).
\label{eq:learning_factorization}
\end{equation}
Thus $U$ is independent of $v$ and of $(v,Y)$, and $v$ is uniform on
$\{-1,+1\}^m$. Consequently,
\[
\E[\omega_jv_j(2Y-1)]
=2\alpha\omega_j\E[v_j\langle\omega,v\rangle]
=2\alpha.
\]
The reward-sign statistic is a sum of independent signs with success
probability $1/2+\alpha$, giving error $p_n$.
The transition estimate has error $q_n$ and is independent of the
reward estimate. With independent tie breaking, their product is
wrong exactly when one estimate is wrong and the other is correct.
Thus the expected regret on every task is
\begin{equation}
\begin{aligned}
R_{\rm mom}^{\rm dyn}(n;\alpha,\gamma)
&=4m\alpha\gamma\,[p_n+q_n-2p_nq_n]\\
&=D_n+4s_nm\alpha\gamma p_n.
\end{aligned}
\label{eq:learning_outcome_exact}
\end{equation}
Lemma~\ref{lem:binary_advantage}, together with $p_0=1/2$, gives
\[
\mathcal R_{\out}^{\rm dyn}(n;\alpha,\gamma)
\le D_n+2s_nm\alpha\gamma e^{-2n\alpha^2},
\qquad n\ge0.
\]
Together with~\eqref{eq:learning_transition_aware_lower}, this proves
the outcome bounds in~\eqref{eq:learning_risks_main}.
At $n=0$, both bounds equal $2m\alpha\gamma$ because $s_0=0$.

\subsection{Finite-Budget Reversal}
\label{app:learning_reversal}

\paragraph{Strict minimax comparison.}
Let $\varrho=k/m\in(0,1/4]$ and recall
$\mathcal R_{\proc}^{\rm dyn}=D_n+s_nb_\alpha$.
By Lemma~\ref{lem:binary_advantage}, $q_n<1/2$ and hence $s_n>0$
for every $n\ge1$ and $\gamma>0$.
Subtracting the process risk from the lower bound gives
\begin{equation}
\mathcal R_{\out}^{\rm dyn}(n;\alpha,\gamma)
-\mathcal R_{\proc}^{\rm dyn}(n;\alpha,\gamma)
\ge s_nm\alpha\gamma
\left[\frac{27}{16}e^{-64n\alpha^2/3}-4\varrho\right].
\label{eq:learning_minimax_difference}
\end{equation}
Thus process has strictly smaller minimax risk whenever
\[
n<\frac{3}{64\alpha^2}\log\frac{27}{64\varrho}.
\]
Similarly, the outcome upper bound gives
\[
\mathcal R_{\out}^{\rm dyn}(n;\alpha,\gamma)
-\mathcal R_{\proc}^{\rm dyn}(n;\alpha,\gamma)
\le s_nm\alpha\gamma
\left[2e^{-2n\alpha^2}-4\varrho\right],
\]
so outcome has strictly smaller minimax risk whenever
\[
n>\frac{1}{2\alpha^2}\log\frac{1}{2\varrho}.
\]
These are the same scalar comparisons as
\eqref{eq:informative_small_budget}--\eqref{eq:informative_large_budget}.
Therefore $c=3/512$ and $C=1$ give the strict comparisons in
Theorem~\ref{thm:learning_dynamics}.
At zero budget both risks equal $2m\alpha\gamma$.
The common transition term $D_n$ cancels, while $s_n$ is a positive
common factor. The resulting sufficient budget intervals are uniform
over $\gamma>0$ and have scale
$\alpha^{-2}\log(m/k)$.

\paragraph{Moment-estimator comparison.}
Subtracting~\eqref{eq:learning_process_exact} from
\eqref{eq:learning_outcome_exact} gives
\begin{equation}
R_{\rm mom}^{\rm dyn}(n;\alpha,\gamma)
-\mathcal R_{\proc}^{\rm dyn}(n;\alpha,\gamma)
=4\alpha\gamma s_n(mp_n-k).
\label{eq:learning_exact_difference}
\end{equation}
For $n\ge1$, this estimator has strictly smaller expected regret
exactly when $p_n(\alpha)<k/m$.
The binary Bayes error $p_n(\alpha)$ is nonincreasing in $n$, since
additional observations may be ignored.
Thus the first strict crossing for this estimator is the smallest
$n$ satisfying this inequality; it is independent of $\gamma$.
This is an estimator-level identity, not an exact characterization
of the outcome minimax risk.



\section{Properties and Proofs of Bias Certificates}
\label{app:span_geometry}

This appendix proves the identities and geometric properties used in the bias bounds and gives algorithms for computing the certificates in a finite tabular MDP.

\subsection{Reward and Optimization Errors}
\label{app:reward_optimization_errors}

Reward error is the difference between PRM scores and true per-step rewards. A uniform bound controls its effect under every policy. The maximum per-step error is $\eprm=\max_{h\in[H]}\|\varepsilon_h\|_\infty$, where the supremum is over all state--action pairs. Summing the stagewise error norms gives the bound
\begin{equation}
    \ebar \;=\; \sum_{h=1}^{H}\|\varepsilon_h\|_\infty \;\le\; H\,\eprm .
    \label{eq:total_error}
\end{equation}
Summing the per-step bounds controls the absolute error in the return of every trajectory. Averaging over trajectories then gives the same bound on the error in any policy value.

Optimization error measures the gap between the achieved value and the best value in the candidate class $\Pi$ under the training objective. The class may consist of fixed candidates or policies subject to constraints on action probabilities.

\begin{definition}[$\zeta$-optimal policy]
\label{def:PRM_opt}
Given a nonempty policy class $\Pi$, a reward $r$, and a tolerance $\zeta\ge0$, a policy $\pihat\in\Pi$ is $\zeta$-optimal for $r$ if $J^{r}(\pihat)\ge \sup_{\pi\in\Pi}J^{r}(\pi)-\zeta$. For $r=\hat r$, we call it $\zeta$-PRM-optimal.
\end{definition}

A finite-sample RL guarantee bounds the optimization error by $\zeta_{\mathrm{stat}}(n)$ after $n$ rollouts. Setting $\zeta=0$ isolates the loss caused by optimizing the PRM preferences. We keep $\zeta$ explicit to account for incomplete optimization when translating a PRM value guarantee into true policy regret.

\subsection{Potential Shaping}
\label{app:potential_shaping}

\begin{definition}[Potential shaping]
\label{def:shaping}
A collection of per-step functions $\{g_h:\cS\times\cA\to\R\}$ is a potential shaping term if there exist bounded, measurable functions $\{\Phi_h:\cS\to\R\}_{h=1}^{H+1}$ with $\Phi_{H+1}\equiv0$ such that $g_h(s,a)=\E_{s'\sim P_h(\cdot|s,a)}[\Phi_{h+1}(s')]-\Phi_h(s)$ for every $(h,s,a)$. This is the expected-reward, finite-horizon analogue of classical potential shaping~\citep{ng1999policy}. We denote the resulting linear subspace of per-step reward functions by $\mathcal G:=\{g^\Phi:\Phi_{H+1}\equiv0\}$.
\end{definition}

Setting the terminal potential to zero removes the contribution of the final state. The intermediate potentials cancel after taking expectations and summing over steps. For every policy,
\begin{equation}
    \mathcal{E}(\pi)= -\E_{s_1\sim\rho}[\Phi_1(s_1)]+\sum_{h=1}^H\E_{\dpi{\pi}}\big[\varepsilon_h-g_h^\Phi\big].
    \label{eq:shaping_inv}
\end{equation}
The first term depends only on the initial distribution, so it cancels in policy comparisons. Subtracting a potential shaping term therefore preserves the error difference.

\subsection{Certificate Properties}
\label{app:certificate_properties}

\begin{lemma}[Reward-difference identity]
\label{lem:reward_diff}
For any two reward functions $r,r'$ on the same dynamics and any policy $\pi$,
\begin{equation}
    J^{r}(\pi)-J^{r'}(\pi) \;=\; \sum_{h=1}^{H}\E_{(s,a)\sim\dpi{\pi}}\big[r_h(s,a)-r'_h(s,a)\big].
    \label{eq:reward_diff}
\end{equation}
In particular, taking $r=\hat r$ and $r'=\rstar$ gives $J^{\hat r}(\pi)-J(\pi)=\mathcal{E}(\pi)$, where $\mathcal{E}(\pi):=\sum_h\E_{\dpi{\pi}}[\varepsilon_h]$ is the expected accumulated PRM error along $\pi$.
\end{lemma}

\begin{proof}[Proof of Lemma~\ref{lem:reward_diff}]
Fix a policy $\pi$. The trajectory law is determined by $(\rho,\pi,\{P_h\})$ and is the same under evaluation with $r$ and $r'$. Linearity of expectation gives
\begin{align}
J^r(\pi)-J^{r'}(\pi)
&=\E_{\tau\sim\pi}\!\left[\sum_{h=1}^H r_h(s_h,a_h)-\sum_{h=1}^H r'_h(s_h,a_h)\right] \\
&=\sum_{h=1}^H\E_{\tau\sim\pi}[r_h(s_h,a_h)-r'_h(s_h,a_h)] \\
&=\sum_{h=1}^H\int_{\cS\times\cA}[r_h(s,a)-r'_h(s,a)]\,d_h^\pi(\mathrm d s,\mathrm d a).
\end{align}
This proves~\eqref{eq:reward_diff}. Substituting $r=\hat r$, $r'=r^\star$, and $\hat r-r^\star=\varepsilon$ gives the expression for $\mathcal E(\pi)$.
\end{proof}

\begin{lemma}[Shaping invariance of error differences]
\label{lem:shaping_inv}
For any bounded potential $\{\Phi_h\}$ with $\Phi_{H+1}\equiv0$, every policy satisfies Equation~\eqref{eq:shaping_inv}. Subtracting the identities for two policies gives
$\mathcal{E}(\pihat)-\mathcal{E}(\pistar)=\sum_h\big(\E_{\dpi{\pihat}}-\E_{\dpi{\pistar}}\big)[\varepsilon_h-g_h^\Phi]$.
This expression is the same for every $\Phi$. The residual in Equation~\eqref{eq:residual} is the summed $\ell_\infty$ distance from the error to the shaping subspace and satisfies $\ebarsh\le\ebar$, with the latter inequality obtained by choosing $\Phi\equiv0$.
\end{lemma}

\begin{proof}[Proof of Lemma~\ref{lem:shaping_inv}]
Let $\mu_h^\pi$ be the state marginal of $d_h^\pi$, so $\mu_1^\pi=\rho$. If $(s_h,a_h)\sim d_h^\pi$ and $s_{h+1}\sim P_h(\cdot\mid s_h,a_h)$, the marginal law of $s_{h+1}$ is $\mu_{h+1}^\pi$. By the tower property and Definition~\ref{def:shaping},
\begin{align}
\E_{d_h^\pi}[g_h^\Phi]
&=\E_{d_h^\pi}\!\left[\E[\Phi_{h+1}(s_{h+1})\mid s_h,a_h]-\Phi_h(s_h)\right] \\
&=\E_{\mu_{h+1}^\pi}[\Phi_{h+1}]-\E_{\mu_h^\pi}[\Phi_h].
\end{align}
Telescoping over $h$ gives
\begin{equation}
\sum_{h=1}^H\E_{d_h^\pi}[g_h^\Phi]
=\E_{\mu_{H+1}^\pi}[\Phi_{H+1}]-\E_{\mu_1^\pi}[\Phi_1]
=-\E_\rho[\Phi_1],
\end{equation}
because $\Phi_{H+1}\equiv0$. Substituting $\varepsilon_h=(\varepsilon_h-g_h^\Phi)+g_h^\Phi$ into $\mathcal E(\pi)$ and applying the telescoping identity proves~\eqref{eq:shaping_inv}. The term $-\E_\rho[\Phi_1]$ is independent of $\pi$ and cancels when the identities for two policies are subtracted.
\end{proof}

\begin{proposition}[Span geometry]
\label{prop:span_geometry}
For every nonempty $\Pi$, $\Fpi$ is a seminorm whose kernel is exactly the set of errors for which $\mathcal E(\pi)$ is constant over $\Pi$. Its kernel contains every potential shaping term, and
\begin{equation}
    \Fpi(\varepsilon)
    \le 2\sum_{h=1}^H\|\varepsilon_h-g_h^\Phi\|_\infty,
    \qquad\text{hence}\qquad
    \Fpi(\varepsilon)\le 2\ebarsh\le2\ebar.
    \label{eq:span_certificate}
\end{equation}
The first inequality is tight in general.
\end{proposition}

\begin{proof}[Proof of Proposition~\ref{prop:span_geometry}]
For fixed dynamics, define $L_\pi(\varepsilon)=\mathcal E(\pi)$. This functional is linear in the error table, and
\[
\Fpi(\varepsilon)=\sup_{\pi,\pi'\in\Pi}
\big(L_\pi-L_{\pi'}\big)(\varepsilon).
\]
This quantity is nonnegative because pairs with $\pi=\pi'$ are allowed, and $\Fpi(0)=0$. Positive homogeneity follows directly for every scalar $c\ge0$. For $c<0$,
\[
\sup_{\pi,\pi'}c(L_\pi-L_{\pi'})(\varepsilon)
=|c|\sup_{\pi,\pi'}(L_{\pi'}-L_\pi)(\varepsilon)
=|c|\Fpi(\varepsilon),
\]
because the indexing set is invariant under exchanging $(\pi,\pi')$ and $(\pi',\pi)$. For any second error table $\varepsilon'$, linearity and the inequality $\sup_x(f_x+g_x)\le\sup_x f_x+\sup_x g_x$ give
\[
\Fpi(\varepsilon+\varepsilon')
\le \Fpi(\varepsilon)+\Fpi(\varepsilon'),
\]
so $\Fpi$ is a seminorm. If all $L_\pi(\varepsilon)$ are equal, every pairwise difference is zero, and hence $\Fpi(\varepsilon)=0$. Conversely, suppose that $\Fpi(\varepsilon)=0$. For every pair, both $L_\pi(\varepsilon)-L_{\pi'}(\varepsilon)\le0$ and, after exchanging the policies, $L_{\pi'}(\varepsilon)-L_\pi(\varepsilon)\le0$. The two values must therefore be equal, which proves the kernel statement. Lemma~\ref{lem:shaping_inv} gives $L_\pi(g^\Phi)=-\E_\rho[\Phi_1]$ for every $\pi$, so every shaping term belongs to the kernel. More directly, for every pair $\pi,\pi'$, the two shaping contributions cancel:
\begin{align*}
(L_\pi-L_{\pi'})(\varepsilon+g^\Phi)
&=(L_\pi-L_{\pi'})(\varepsilon)
+(L_\pi-L_{\pi'})(g^\Phi)\\
&=(L_\pi-L_{\pi'})(\varepsilon).
\end{align*}
Taking the supremum over the same set of pairs proves $\Fpi(\varepsilon+g^\Phi)=\Fpi(\varepsilon)$.

For any fixed $\Phi$ and any $\pi,\pi'\in\Pi$, shaping invariance and the fact that each $d_h^\pi$ is a probability measure give
\begin{align}
\mathcal E(\pi)-\mathcal E(\pi')
&=\sum_{h=1}^H(\E_{d_h^\pi}-\E_{d_h^{\pi'}})[\varepsilon_h-g_h^\Phi] \\
&\le\sum_{h=1}^H\left(
\big|\E_{d_h^\pi}[\varepsilon_h-g_h^\Phi]\big|
+\big|\E_{d_h^{\pi'}}[\varepsilon_h-g_h^\Phi]\big|\right) \\
&\le 2\sum_{h=1}^H\|\varepsilon_h-g_h^\Phi\|_\infty.
\end{align}
Taking the supremum over pairs of policies and then the infimum over $\Phi$ proves~\eqref{eq:span_certificate}. The aligned binary-chain error in Theorem~\ref{thm:lower} attains equality.

\end{proof}

The following auxiliary quantities record the zero-tolerance certificate in Section~\ref{sec:exact_class} and the scale-optimized residuals used in Appendices~\ref{app:family_certificates} and~\ref{app:lower}.

\begin{definition}[Scale-aware policy and residual certificates]
\label{def:scale_cert}
For each PRM scale $c>0$, define
\begin{equation}
\varepsilon^{(c)}:=c^{-1}\hat r-r^\star,
\qquad
D_{\rm sh}(c):=\inf\nolimits_{g^\Phi\in\mathcal G}
\sum\nolimits_{h=1}^H\|\varepsilon_h^{(c)}-g_h^\Phi\|_\infty.
\label{eq:scale_residual}
\end{equation}
We define $\Fpiord(\hat r,r^\star):=\inf_{c>0}\Fpi(\varepsilon^{(c)})$ and
$\ebarord(\hat r,r^\star):=\inf_{c>0}D_{\rm sh}(c)$. Thus, $\Fpiord(\hat r,r^\star)=\Bpi(0)$, and $D_{\rm sh}(1)=\ebarsh$. The first certificate measures policy-value differences. The second bounds these differences through per-step residuals. Both certificates account for the PRM scale and use true-return units.
\end{definition}

\begin{corollary}[Scale- and shaping-invariant certificates]
\label{cor:scale_invariance}
The scale-aware certificates satisfy
\begin{equation}
\Fpiord(\hat r,r^\star)\le2\ebarord(\hat r,r^\star),
\label{eq:scale_certificate}
\end{equation}
and both certificates are unchanged by multiplying $\hat r$ by a positive constant or adding a potential shaping term to either reward. In particular, both vanish if $\hat r=c_0r^\star+g^\psi$ for some $c_0>0$.
\end{corollary}

\begin{proof}[Proof of Corollary~\ref{cor:scale_invariance}]
For each $c>0$, Proposition~\ref{prop:span_geometry} gives
\begin{equation}
\Fpi(\varepsilon^{(c)})\le2D_{\rm sh}(c).
\label{eq:app_pointwise_scale_certificate}
\end{equation}
Taking the infimum over $c>0$ proves $\Fpiord(\hat r,r^\star)\le2\ebarord(\hat r,r^\star)$.

Consider the transformed rewards
\[
\widetilde r=a\hat r+g^\psi,\qquad \widetilde r^\star=r^\star+g^\chi,\qquad a>0.
\]
For every $c>0$,
\begin{equation}
\frac{a\hat r+g^\psi}{c}-(r^\star+g^\chi)
=\varepsilon^{(c/a)}+g^{\psi/c-\chi}.
\label{eq:app_transformed_scale_error}
\end{equation}
The shaping term belongs to the kernel of $\Fpi$ by Proposition~\ref{prop:span_geometry}. Since $\mathcal G$ is a linear subspace, adding an element of $\mathcal G$ also leaves the distance to $\mathcal G$ unchanged. Finally, $c\mapsto c/a$ is a bijection of $(0,\infty)$. Taking infima in~\eqref{eq:app_transformed_scale_error} therefore proves positive-PRM-rescaling invariance and shaping invariance of both certificates.

\pagebreak
If $\hat r=c_0r^\star+g^\psi$ with $c_0>0$, then at $c=c_0$,
\begin{equation}
\varepsilon^{(c_0)}=c_0^{-1}(c_0r^\star+g^\psi)-r^\star
=g^{\psi/c_0}\in\mathcal G.
\end{equation}
Both $\Fpi(\varepsilon^{(c_0)})$ and $D_{\rm sh}(c_0)$ are therefore zero. Since the two certificates are infima of nonnegative quantities, both scale-aware certificates equal zero.

\end{proof}

\begin{corollary}[Finite-tabular computation]
\label{cor:tabular_computation}
In a finite tabular MDP, $\ebarsh$ is the value of a linear program. For the full Markov policy class, $\Fpi=\max_\pi J^\varepsilon(\pi)-\min_\pi J^\varepsilon(\pi)$ can be computed by solving the MDP twice, with rewards $\varepsilon$ and $-\varepsilon$.
\end{corollary}

\begin{proof}[Proof of Corollary~\ref{cor:tabular_computation}]
In a finite tabular MDP, the shaping-corrected residual is the optimal value of the linear program
\begin{align}
\min_{\{\Phi_h\},\{t_h\}}\quad &\sum_{h=1}^H t_h \nonumber\\
\text{subject to}\quad
&-t_h\le \varepsilon_h(s,a)-\sum_{s'}P_h(s'\mid s,a)\Phi_{h+1}(s')+\Phi_h(s)\le t_h,
\quad \forall(h,s,a), \nonumber\\
&t_h\ge0,\qquad \Phi_{H+1}\equiv0.
\label{eq:residual_lp}
\end{align}
The middle expression in the constraint is
$\varepsilon_h(s,a)-g_h^\Phi(s,a)$. For fixed $\Phi$, the inequalities require $t_h$ to bound its absolute value at every $(s,a)$. The smallest feasible value is $\|\varepsilon_h-g_h^\Phi\|_\infty$. Minimizing $\sum_h t_h$ over $\Phi$ yields~\eqref{eq:residual}. Choosing $\Phi\equiv0$ and $t_h=\|\varepsilon_h\|_\infty$ establishes feasibility. The objective is bounded below by zero, so the finite-dimensional linear program attains its optimum at a pair $(\Phi,t)$.

For the full Markov class,
\[
\Fpi(\varepsilon)=\max_\pi J^\varepsilon(\pi)-\min_\pi J^\varepsilon(\pi)
=\max_\pi J^\varepsilon(\pi)+\max_\pi J^{-\varepsilon}(\pi),
\]
where $-\min_\pi J^\varepsilon(\pi)=\max_\pi J^{-\varepsilon}(\pi)$. To compute the two maxima, set $V^+_{H+1}=V^-_{H+1}=0$ and apply backward induction:
\begin{align}
V_h^+(s)&=\max_a\left\{\varepsilon_h(s,a)+\E_{s'\sim P_h(\cdot|s,a)}V_{h+1}^+(s')\right\},\\
V_h^-(s)&=\max_a\left\{-\varepsilon_h(s,a)+\E_{s'\sim P_h(\cdot|s,a)}V_{h+1}^-(s')\right\}.
\end{align}
A maximizing action exists at every state because the action set is finite. The resulting deterministic Markov policies attain both maxima. Consequently, $\max_\pi J^\varepsilon(\pi)=\E_\rho V_1^+$ and $\max_\pi J^{-\varepsilon}(\pi)=\E_\rho V_1^-$, which gives the required computation.
\end{proof}

\subsection{Proofs of the Bias Bounds}
\label{app:upper}
\begin{proof}[Proof of Theorem~\ref{thm:upper}]
By Lemma~\ref{lem:reward_diff}, $J^{\hat r}(\pi)-J(\pi)=\mathcal{E}(\pi)$, where $\mathcal{E}(\pi) \coloneqq \sum_{h=1}^{H}\E_{\dpi{\pi}}[\varepsilon_h]$. We decompose the suboptimality as follows:
\begin{align}
J(\pistar)-J(\pihat)
&= \big[J(\pistar)-J^{\hat r}(\pistar)\big] + \big[J^{\hat r}(\pistar)-J^{\hat r}(\pihat)\big] + \big[J^{\hat r}(\pihat)-J(\pihat)\big] \nonumber\\
&= -\mathcal{E}(\pistar) + \big[J^{\hat r}(\pistar)-J^{\hat r}(\pihat)\big] + \mathcal{E}(\pihat). \label{eq:app_decomp}
\end{align}
Because $\pistar\in\Pi$, Definition~\ref{def:PRM_opt} gives
$J^{\hat r}(\pihat)\ge\sup_{\pi\in\Pi}J^{\hat r}(\pi)-\zeta\ge J^{\hat r}(\pistar)-\zeta$, or, equivalently,
$J^{\hat r}(\pistar)-J^{\hat r}(\pihat)\le\zeta$. Substituting this into~\eqref{eq:app_decomp} yields
\begin{equation}
J(\pistar)-J(\pihat)\le \zeta + \mathcal{E}(\pihat)-\mathcal{E}(\pistar). \label{eq:app_floor}
\end{equation}
By Definition~\ref{def:floor_span},
\begin{equation}
\mathcal E(\pihat)-\mathcal E(\pistar)\le\Fpi(\varepsilon).
\label{eq:app_span}
\end{equation}
Proposition~\ref{prop:span_geometry} gives $\Fpi(\varepsilon)\le2\ebarsh\le2\ebar$. The pairwise inequality holds for every potential, so taking the infimum in~\eqref{eq:residual} establishes the result on a general state space.

Combining~\eqref{eq:app_floor}, \eqref{eq:app_span}, and~\eqref{eq:span_certificate} establishes every inequality in~\eqref{eq:upper}:
\begin{equation*}
J(\pistar)-J(\pihat) \le \zeta+\Fpi(\varepsilon)\le \zeta + 2\ebarsh\le\zeta+2\ebar.
\end{equation*}

Setting $\zeta=\zeta_{\mathrm{stat}}(n)$ gives the finite-sample bound on the event where the PRM-optimization guarantee holds. For fixed dynamics and a fixed policy class, the error span and shaping-corrected residual are deterministic functions of the PRM error and remain constant as $n$ varies.
\end{proof}

\begin{proof}[Proof of Equation~\eqref{eq:upper_scale} and the invariance properties of $\Bpi$]
Fix $c>0$. By linearity of policy value in the reward and positivity of $c$, a policy that is $\zeta$-optimal for $\hat r$ is $(\zeta/c)$-optimal for $\hat r/c$. Applying Theorem~\ref{thm:upper} with error $\varepsilon^{(c)}=\hat r/c-r^\star$ gives
\begin{equation}
J(\pistar)-J(\pihat)\le\frac{\zeta}{c}+\Fpi(\varepsilon^{(c)}).
\label{eq:app_upper_at_scale}
\end{equation}
Taking the infimum over $c>0$, and then using $c=1$ as a feasible choice, proves~\eqref{eq:upper_scale}:
\[
J(\pistar)-J(\pihat)\le\Bpi(\zeta)\le\zeta+\Fpi(\varepsilon).
\]

For $a>0$, simultaneously replace $(\hat r,\zeta)$ by $(a\hat r,a\zeta)$. With $u=c/a$,
\begin{equation}
\inf_{c>0}\left\{\frac{a\zeta}{c}+\Fpi\!\left(\frac{a\hat r}{c}-r^\star\right)\right\}
=\inf_{u>0}\left\{\frac{\zeta}{u}+\Fpi\!\left(\frac{\hat r}{u}-r^\star\right)\right\}.
\end{equation}
Thus positive rescaling preserves the certificate only when the PRM and its optimization tolerance are rescaled together.

If potential shaping terms are added to either reward, then for every $c>0$ the transformed error differs from $\varepsilon^{(c)}$ by an element of $\mathcal G$, as in~\eqref{eq:app_transformed_scale_error} with $a=1$. Proposition~\ref{prop:span_geometry} therefore leaves the span term unchanged at every scale, while $\zeta/c$ is unchanged. Hence $\Bpi(\zeta)$ is invariant to potential shaping of either reward for every $\zeta\ge0$.

At zero tolerance, Definition~\ref{def:scale_cert} and Corollary~\ref{cor:scale_invariance} give
\[
\Bpi(0)=\Fpiord\le2\ebarord.
\]
The same corollary shows that both zero-tolerance certificates vanish when $\hat r=c_0r^\star+g^\psi$ for some $c_0>0$.
\end{proof}

\section{Exact Certificates and the STARC Separation}
\label{app:exact_class}

For compact convex occupancy sets, policy-comparison loss is a convex optimization problem with a linear objective. The scale-aware certificate is its dual value. This representation also explains how constraints on occupancy differences produce the separation in Theorem~\ref{thm:starc_separation}.

\subsection{Exact Comparison Loss}
\label{app:exact_comparison_loss}

Stack the occupancies and rewards over $(h,s,a)$, so $J^r(\pi)=\langle r,d^\pi\rangle$. Define the difference set
\begin{equation}
D_\Pi:=K_\Pi-K_\Pi=\{x-y:x,y\in K_\Pi\}.
\label{eq:occupancy_difference_set}
\end{equation}
Under the assumptions of Theorem~\ref{thm:exact_comparison}, this set is compact, convex, and symmetric about zero. Its support function is the policy span: for every reward table $e$,
\begin{equation}
\Fpi(e)=\max_{v\in D_\Pi}\langle e,v\rangle.
\label{eq:span_support_function}
\end{equation}

\begin{proof}[Proof of Theorem~\ref{thm:exact_comparison}]
Writing $v=d^{\pi'}-d^\pi$, the right-hand side of~\eqref{eq:exact_comparison} is
\begin{equation}
W_\Pi(\zeta)
:=\max_{v\in D_\Pi:\,\langle\hat r,v\rangle\le\zeta}
\langle r^\star,v\rangle.
\label{eq:comparison_primal}
\end{equation}
The feasible set contains zero and is compact, so the maximum exists. Its Lagrangian, with multiplier $t\ge0$, is
\[
\mathcal L(v,t)=\langle r^\star,v\rangle
+t\big(\zeta-\langle\hat r,v\rangle\big).
\]
Maximizing over $D_\Pi$ and using symmetry gives the dual objective
\begin{equation}
\max_{v\in D_\Pi}\mathcal L(v,t)
=t\zeta+\Fpi(r^\star-t\hat r)
=t\zeta+\Fpi(t\hat r-r^\star).
\label{eq:comparison_dual}
\end{equation}

If $\zeta>0$, zero is strictly feasible for the inequality in~\eqref{eq:comparison_primal}. It lies in the relative interior of $D_\Pi$, since $D_\Pi$ is convex and symmetric. If $\zeta=0$ and $\Fpi(\hat r)>0$, symmetry gives a point $v_0\in D_\Pi$ with $\langle\hat r,v_0\rangle<0$. A convex combination of $v_0$ and zero with positive weights gives a strictly feasible point in the relative interior. Strong duality therefore applies in both cases. If $\Fpi(\hat r)=0$, then $\langle\hat r,v\rangle=0$ for every $v\in D_\Pi$. The constraint then holds throughout $D_\Pi$, so the primal value is $\Fpi(r^\star)$ and the dual infimum is $\inf_{t\ge0}\{t\zeta+\Fpi(r^\star)\}=\Fpi(r^\star)$. Hence, for every $\zeta\ge0$,
\begin{equation}
W_\Pi(\zeta)
=\inf_{t\ge0}\{t\zeta+\Fpi(t\hat r-r^\star)\}
=\inf_{c>0}\{\zeta/c+\Fpi(\hat r/c-r^\star)\}
=\Bpi(\zeta).
\label{eq:comparison_strong_duality}
\end{equation}
Compactness of $D_\Pi$ makes its support function continuous, so including $t=0$ does not change the infimum over $t>0$. The substitution $t=1/c$ then gives the second equality. A zero minimizing multiplier corresponds to the limit $c\to\infty$; the positive-scale infimum need not be attained. The primal maximum is attained because its feasible set is compact. Every feasible $v$ is the difference of two occupancies in $K_\Pi$, so a maximizing pair of policies attains $W_\Pi(\zeta)$. This proves~\eqref{eq:exact_comparison}.
\end{proof}

Equation~\eqref{eq:exact_comparison} characterizes loss over all admissible policy comparisons. A $\zeta$-PRM-optimal output satisfies its comparison condition with every reference policy in $\Pi$, including a true-optimal policy when one is present. The maximum over approximately optimal outputs can be smaller because their PRM values must be close to the class maximum. Equation~\eqref{eq:class_separation} computes both quantities on the separation family.

Convexity determines which policy comparisons the identity covers. Policy values are linear in occupancies, so replacing an arbitrary occupancy set by its closed convex hull leaves every span, and therefore $\Bpi$, unchanged. The exact characterization applies to this convex hull. For example, take three actions with $r^\star=(1,1/2,0)$ and $\hat r=(1,9/10,0)$, and let $\Pi$ contain only the three deterministic policies. Their orderings agree, so the largest loss of a PRM-improving comparison within $\Pi$ is zero. The certificate is $\Bpi(0)=2/5$: over the convex hull, the mixture $(9/10,0,1/10)$ and the second action have the same PRM value $9/10$ and true values $9/10$ and $1/2$, respectively. This comparison attains the certificate. Allowing mixtures thus changes the set of comparisons described by the identity.

For a polytope $K_\Pi=\operatorname{conv}\{d_1,\ldots,d_K\}$, the exact certificate can be computed by a linear program. Let $q_i=\langle\hat r,d_i\rangle$ and $r_i=\langle r^\star,d_i\rangle$. Then
\begin{equation}
\Bpi(\zeta)
=\min_{t\ge0,\,u,\ell\in\R}
\big\{t\zeta+u-\ell:\ \ell\le tq_i-r_i\le u,\ i=1,\ldots,K\big\}.
\label{eq:exact_certificate_lp}
\end{equation}
For fixed $t$, minimizing $u-\ell$ gives the span of the vertex values. Linear rewards attain their extrema at vertices, which proves the identity. Allowing $t=0$ preserves the infimum by continuity, as in~\eqref{eq:comparison_strong_duality}.

\subsection{Return-Span Normalization}
\label{app:return_span_normalization}

We compare scale optimization with return-span normalization on a fixed policy class. For rewards $r$ and $q$, write $\mathcal B_\Pi(0;q,r)=\inf_{t>0}\Fpi(tq-r)$ and $\Delta_\Pi(r)=\Fpi(r)$. Define $s_\Pi(r)=r/\Delta_\Pi(r)$ when $\Delta_\Pi(r)>0$ and $s_\Pi(r)=0$ otherwise, and let
\begin{equation}
\mathcal D_\Pi(r,q)
:=\Delta_\Pi(r)\,\Fpi\big(s_\Pi(q)-s_\Pi(r)\big).
\label{eq:span_normalized_distance}
\end{equation}

\begin{proposition}[Equivalence to span normalization]
\label{prop:starc_span_equivalence}
For every nonempty policy class with bounded returns,
\begin{equation}
\tfrac12\mathcal D_\Pi(r,q)
\le\mathcal B_\Pi(0;q,r)
\le\mathcal D_\Pi(r,q).
\label{eq:starc_span_equivalence}
\end{equation}
In the setting of STARC, with $\Pi$ equal to the full policy class, using the return span both as the normalization norm and as the final norm on canonical reward differences gives the distance $\Fpi(s_\Pi(q)-s_\Pi(r))$.
\end{proposition}

\begin{proof}
Suppose first that $a=\Fpi(r)>0$ and $b=\Fpi(q)>0$. Then $\mathcal D_\Pi(r,q)=\Fpi((a/b)q-r)$, so the scale $t=a/b$ proves the upper bound. For any $t>0$, the triangle and reverse triangle inequalities for the seminorm give
\begin{align*}
\mathcal D_\Pi(r,q)
&\le\Fpi(tq-r)+\Fpi((a/b-t)q)\\
&=\Fpi(tq-r)+|a-tb|\\
&\le2\Fpi(tq-r).
\end{align*}
Taking the infimum over $t$ proves the lower bound. If $a=0$, then $\Fpi(tq-r)=t\Fpi(q)$ and both quantities in~\eqref{eq:starc_span_equivalence} are zero. If $a>0$ and $b=0$, both are equal to $a$.

For the full policy class in the STARC setting, the return span is a norm on the image of a canonicalization~\citep[Proposition~4]{skalse2023starc}. Canonicalization preserves policy-value differences. Thus, applying that norm to normalized canonical rewards gives $\Fpi(s_\Pi(q)-s_\Pi(r))$, including the specified convention for zero spans. Multiplication by $\Delta_\Pi(r)$ expresses the distance in true-return units.
\end{proof}

\subsection{Four-Action Separation}
\label{app:four_action_separation}

For a finite policy class or a compact class of occupancy measures, define
\begin{equation}
\Ccov(\Pi)
:=\inf_{\mu=\{\mu_h\}}
\max_{h\in[H]}\sup_{\pi\in\Pi}\max_{s,a}
\frac{d_h^\pi(s,a)}{\mu_h(s,a)},
\label{eq:coverability}
\end{equation}
where a positive numerator and zero denominator are interpreted as $+\infty$, while $0/0$ is interpreted as zero. In the one-step construction below, this definition reduces to the coverage coefficient of a class of action distributions.

\begin{theorem}[Separation from global STARC guarantees]
\label{thm:starc_separation}
There is a one-step, four-action MDP with fixed rewards $r^\star,\hat r\in[0,1]^4$ and compact convex policy classes $\Pi_\eta$, $0<\eta\le1/8$. Each class contains a true-optimal policy, has true-return range one, and satisfies $\Ccov\le4$, with $\Ccov$ defined in~\eqref{eq:coverability}. For $0\le\zeta\le1/8$,
\begin{equation}
\mathcal B_{\Pi_\eta}(\zeta)=2\eta+2\zeta,
\qquad
\max_{\substack{\pi\in\Pi_\eta:\\ \pi\text{ is }\zeta\text{-PRM-optimal}}}
\big[J(\pistar)-J(\pi)\big]=\eta/2+2\zeta.
\label{eq:class_separation}
\end{equation}
Every STARC metric $d$ on the absorbing-state extension satisfies $U_d\Delta_{\rm all}(r^\star)d(r^\star,\hat r)\ge1/2$, where $U_d$ is its global soundness constant and $\Delta_{\rm all}(r^\star)$ is the full-class true-return range.
\end{theorem}

\begin{proof}[Proof of Theorem~\ref{thm:starc_separation}]
Consider one initial state and four actions, each followed by termination. The reward vectors are fixed throughout the construction:
\begin{equation}
r^\star=(1,0,1/2,1/2),
\qquad
\hat r=(3/4,1/4,1,0).
\label{eq:separation_rewards}
\end{equation}
Identify a policy with its action distribution $p\in\Delta_4$ and, for $0<\eta\le1/8$, set
\begin{equation}
\Pi_\eta:=\{p\in\Delta_4:|p_3-p_4|\le\eta\}.
\label{eq:separation_class}
\end{equation}
This class is compact and convex. The uniform policy $u=(1/4,1/4,1/4,1/4)$ lies in its interior relative to the simplex because all its coordinates are positive and $|u_3-u_4|<\eta$. The deterministic policies selecting the first and second actions both belong to the class. They have true values one and zero, respectively, so the true-return range is one and the first action is globally true-optimal.

Using the uniform policy as the reference distribution gives $p_i/u_i\le4$ for every action and every policy in $\Pi_\eta$. The exact coverability coefficient in~\eqref{eq:coverability} is
\begin{equation}
\Ccov(\Pi_\eta)=\sum_{i=1}^4\max_{p\in\Pi_\eta}p_i
=1+1+(1+\eta)/2+(1+\eta)/2
=3+\eta.
\label{eq:separation_coverage}
\end{equation}
To obtain the first equality, write $m_i=\max_{p\in\Pi_\eta}p_i$. Any reference distribution $\mu$ with $m_i\le C\mu_i$ must have $\sum_i m_i\le C$, and $\mu_i=m_i/\sum_jm_j$ attains equality. The coordinate maxima follow from the simplex constraint and $|p_3-p_4|\le\eta$.

Let $v(p)=p_3-p_4$. Direct calculation gives
\begin{equation}
J^{\hat r}(p)=\tfrac12J(p)+\tfrac14+\tfrac12v(p),
\qquad
J^{2\hat r-r^\star}(p)=\tfrac12+v(p).
\label{eq:separation_value_relation}
\end{equation}
Since $v(p)$ ranges from $-\eta$ to $\eta$, the choice $c=1/2$ gives
\begin{equation}
\mathcal B_{\Pi_\eta}(\zeta)
\le2\zeta+\mathrm F_{\Pi_\eta}(2\hat r-r^\star)
=2\zeta+2\eta.
\label{eq:separation_certificate_upper}
\end{equation}
For the reverse inequality, consider
\begin{equation}
p'=(1-\eta,0,0,\eta),
\qquad
p=(1-3\eta-2\zeta,2\eta+2\zeta,\eta,0).
\label{eq:separation_comparison_pair}
\end{equation}
For the stated ranges of $\eta$ and $\zeta$, these are probability distributions in $\Pi_\eta$. They satisfy $J^{\hat r}(p)=J^{\hat r}(p')-\zeta$ and $J(p')-J(p)=2\eta+2\zeta$. Theorem~\ref{thm:exact_comparison}, together with~\eqref{eq:separation_certificate_upper}, proves the first equality in~\eqref{eq:class_separation}.

To compute the loss under approximate PRM optimization, observe that
\[
J^{\hat r}(p)=\tfrac34-\tfrac12p_2-\tfrac12p_4+\tfrac14v(p)
\le\tfrac34+\tfrac14\eta.
\]
Equality holds only at $p_0=(1-\eta,0,\eta,0)$, so the PRM optimum within the class is unique. If $p$ is $\zeta$-PRM-optimal, then~\eqref{eq:separation_value_relation} implies
\[
\tfrac12J(p)+\tfrac14+\tfrac12v(p)
\ge\tfrac34+\tfrac14\eta-\zeta,
\qquad\text{and hence}\qquad
J(p)\ge1-\eta/2-2\zeta.
\]
The policy $p_\zeta=(1-\eta-2\zeta,2\zeta,\eta,0)$ belongs to $\Pi_\eta$ and has PRM value exactly $\zeta$ below the optimum. Its true loss is $\eta/2+2\zeta$, proving the second equality in~\eqref{eq:class_separation}. The PRM-return range over the class is $(1+\eta)/2$, since its minimum is $1/4-\eta/4$ at $(0,1-\eta,0,\eta)$.

For comparison with the original discounted formulation of STARC, add an absorbing terminal state with zero reward after the first action and choose any fixed discount factor in $(0,1)$. All policy returns remain those in~\eqref{eq:separation_rewards}, and both states are reachable. The full-class true-return range is $\Delta_{\rm all}(r^\star)=1$. Let $e_i$ denote the deterministic policy selecting action $i$ at the initial state. The PRM prefers $e_3$ to $e_1$, while their true values differ by $1/2$. Applying STARC soundness~\citep[Definition~5 and Theorem~1]{skalse2023starc} to this policy pair therefore gives
\begin{equation}
\tfrac12=J(e_1)-J(e_3)
\le U_d\Delta_{\rm all}(r^\star)d(r^\star,\hat r).
\label{eq:separation_starc_lower}
\end{equation}
The rewards, dynamics, and discount factor are fixed as $\eta$ varies, so this global certificate is independent of $\eta$. At zero tolerance, its ratio to $\mathcal B_{\Pi_\eta}(0)$ is at least $1/(4\eta)$, which diverges as $\eta\to0$. The actual optimization loss is $\eta/2$ and the class-specific certificate is $2\eta$.
\end{proof}

The product $U_d\Delta_{\rm all}(r^\star)d(r^\star,\hat r)$ in~\eqref{eq:separation_starc_lower} expresses the global guarantee in true-return units and accounts for rescaling of the metric. Computing return spans on the restricted occupancy set gives the corresponding class-specific comparison in Proposition~\ref{prop:starc_span_equivalence}.

\section{Reward Certificates for the Unknown-Transition Family}
\label{app:family_certificates}
\label{app:unknown_family_certificates}

The following calculations use the family defined in Appendix~\ref{app:learning_dynamics}.

\paragraph{Reward certificates.}
For $I=\{j:z_j\ne\omega_j\}$, the nonzero reward errors are
$\varepsilon_{2j}(u_{j,v},a)=2\alpha z_jv$ for $j\in I$.
Thus $\ebar=2k\alpha$, and
\[
\mathcal E(\pi)
=4\alpha\gamma\sum_{j\in I}z_j\theta_j\E_\pi[x_j].
\]
The full Markov class can choose each decision independently, giving
\[
\Fpi(\varepsilon)
=4k\alpha\gamma-(-4k\alpha\gamma)
=8k\alpha\gamma=2b_\alpha.
\]
For the shaping correction, set
$\Phi_{2j}(u_{j,v})=-\varepsilon_{2j}(u_{j,v},a)$ and all other
potential values to zero. Then, for $j\in I$,
\[
(\varepsilon-g^\Phi)_{2j}=0,
\qquad
(\varepsilon-g^\Phi)_{2j-1}(s_j,x_j)
=4\alpha\gamma z_j\theta_jx_j,
\]
with zero residual elsewhere. Hence $\ebarsh\le b_\alpha$;
the reverse inequality follows from
$\Fpi(\varepsilon)\le2\ebarsh$.

For inverse PRM scale $t>0$,
\[
\Fpi(t\hat r-r^\star)
=4\alpha\gamma\left[(m-k)|t-1|+k(t+1)\right].
\]
Since $k<m/2$, this expression is minimized at $t=1$, giving
$\Bpi(0)=2b_\alpha$. Applying the span--residual inequality at each
scale gives $\Bpi(0)/2\le\ebarord\le\ebarsh=b_\alpha$. Consequently,
\begin{equation}
\ebar=2k\alpha,\qquad
\ebarsh=\ebarord=b_\alpha,\qquad
\Fpi(\varepsilon)=\Bpi(0)=2b_\alpha.
\label{eq:learning_certificates}
\end{equation}
Thus the corrected residuals equal the limiting process regret,
whereas~\eqref{eq:learning_process_exact} also includes finite-budget
transition-estimation error.

\section{Horizon Dependence and Tightness of Reward-Error Bounds}
\label{app:horizon_tightness}

\subsection{Bias-Floor Lower Bound and Horizon Dependence}
\label{app:lower}

\begin{theorem}[Bias-floor lower bound]
\label{thm:lower}
Fix $H\ge1$ and $\eprm\in(0,\tfrac{1}{2H}]$, and let $\Pi$ be the full Markov policy class. There is a family $\{\cM_\omega\}_{\omega\in\{+,-\}^H}$ with $|\cA|=2$ and deterministic transitions, together with a single PRM $\hat r$ shared across the family. The construction satisfies the normalization $R\in[0,1]$ in Section~\ref{sec:setup}. On every instance, $\ebarord=\ebarsh=\ebar=H\eprm$ and $\Fpiord=\Fpi(\varepsilon^\omega)=2H\eprm$. Under the process-only protocol, the observation consists of $\hat r$ and the common state transitions; $r^\star$ and the outcomes are latent. Writing $J_\omega$ for the true value on $\cM_\omega$, any possibly randomized procedure $\mathsf A$ with output $\pihat\in\Pi$ satisfies
\begin{equation}
    \sup_{\omega}\E_{\mathsf A}\!\left[J_\omega(\pistar_\omega)-J_\omega(\pihat)\right]\;\ge\; H\,\eprm \;=\;\ebarsh.
    \label{eq:lower}
\end{equation}
The expectation is over the internal randomization of the procedure; $J_\omega$ already averages over the trajectory generated by its output policy.
\end{theorem}

\begin{proof}[Proof of Theorem~\ref{thm:lower}]
Let $H\ge1$ and $\eprm\in(0,\tfrac1{2H}]$. Consider a deterministic chain with state space $\cS=\{s_1,\dots,s_{H+1}\}$, initial distribution $\rho=\delta_{s_1}$, and two actions $\cA=\{a_+,a_-\}$. For every $h\in[H]$ and either action, set $P_h(s_{h+1}\mid s_h,a)=1$; the state $s_{H+1}$ is terminal. Define transitions from unreachable state--time pairs arbitrarily, but identically across the family. Thus, $s_h$ is the unique reachable state at decision step $h$, and the transitions are action-independent on the reachable chain. The per-step rewards $\rstar_h$ and $\hat r_h$ are defined below on the reachable state--action pairs $(s_h,a)$. On all unreachable pairs, both rewards are set to zero. Consequently, the $\ell_\infty$ norms $\|\varepsilon_h\|_\infty$ in the definition of $\ebar$ are attained on reachable pairs. We index the family by $\omega=(\omega_1,\dots,\omega_H)\in\{+,-\}^H$ and write $J_\omega$ for the true value on $\cM_\omega$. In instance $\cM_\omega$, the true per-step rewards are
\begin{equation}
\rstar_h(s_h,a_{\omega_h})=2\eprm, \qquad \rstar_h(s_h,a_{-\omega_h})=0, \qquad h=1,\dots,H,
\end{equation}
where $a_{-\omega_h}$ denotes the action other than $a_{\omega_h}$. The return satisfies the required bound because $R(\tau)\le\sum_h 2\eprm=2H\eprm\le1$ (Section~\ref{sec:setup}), and each per-step reward satisfies $2\eprm\le1/H\le1$. In $\cM_\omega$, the optimal policy selects $a_{\omega_h}$ at step $h$, and hence
\begin{equation}
J_\omega(\pistar_\omega)=\sum_{h=1}^H 2\eprm=2H\eprm \qquad\text{for every }\omega.
\end{equation}

We use a single constant process reward for all instances:
\begin{equation}
\hat r_h(s_h,a_+)=\hat r_h(s_h,a_-)=\eprm,\qquad h=1,\dots,H.
\end{equation}
In every $\cM_\omega$, the absolute per-step error is $|\eprm-2\eprm|=\eprm$ on the good action and $|\eprm-0|=\eprm$ on the bad action. Thus, $\max_h\|\hat r_h-\rstar_h\|_\infty=\eprm$ and $\ebar=H\eprm$ uniformly over the family. Because $\hat r$ is independent of $\omega$ and constant across actions, it contains no information about which action is good.

For any policy $\pi$, $J^{\hat r}(\pi)=H\eprm$, so every policy is PRM-optimal. Every instance supplies the same observed input $(\hat r,P)$ to $\mathsf A$, and the output-policy distribution is therefore identical across $\omega$. Let $p_h=\E_{\mathsf A}[\pihat_h(a_+\mid s_h)]$, where the expectation averages the internal randomization of the procedure. Because $s_h$ is the unique reachable state at step $h$, this marginal determines the expected reward of the deployed policy at that step.

To average over the family, let $\omega\sim\mathrm{Unif}(\{+,-\}^H)$, so the coordinates are independent and $\Pr(\omega_h=+)=\tfrac12$. At step $h$, the expected true reward collected by $\pihat$ is
\begin{align}
\E_\omega\E_{\mathsf A}\E_{a_h\sim\pihat_h(\cdot\mid s_h)}[\rstar_h(s_h,a_h)]
&= 2\eprm\Big(\Pr(\omega_h=+)p_h+\Pr(\omega_h=-)(1-p_h)\Big)\nonumber\\
&= 2\eprm\Big(\tfrac12p_h+\tfrac12(1-p_h)\Big)=\eprm,
\end{align}
which is independent of $p_h$. Summing over $h$ gives $\E_\omega\E_{\mathsf A}[J_\omega(\pihat)]=H\eprm$. Because $J_\omega(\pistar_\omega)=2H\eprm$ for all $\omega$,
\begin{equation}
\sup_\omega\E_{\mathsf A}\!\left[J_\omega(\pistar_\omega)-J_\omega(\pihat)\right]
\;\ge\;\E_\omega\E_{\mathsf A}\!\left[J_\omega(\pistar_\omega)-J_\omega(\pihat)\right]
=2H\eprm-H\eprm=H\eprm.
\end{equation}
This establishes the worst-case persistent floor $H\eprm=\ebar$ for every process-only procedure, including exact PRM optimization. The residual calculation below gives $\ebarsh=\ebar=H\eprm$. Hence, the floor is $\Theta(\ebarsh)$ and matches the sharp upper bound $2\ebarsh$ of Theorem~\ref{thm:upper} up to a factor of $2$.

For a fixed instance $\omega$, the all-bad policy accumulates error $+H\eprm$, whereas the all-good policy accumulates error $-H\eprm$. Therefore, $\Fpi(\varepsilon)\ge2H\eprm$. Conversely, the accumulated error of every policy lies in $[-H\eprm,H\eprm]$, so no pair can differ by more than $2H\eprm$. It follows that $\Fpi(\varepsilon)=2H\eprm=2\ebarsh$, which attains~\eqref{eq:span_certificate} with equality.

The scale-aware certificates have the same values. The construction gives $J^{\hat r}(\pi)=H\eprm$ for every policy, while the full Markov class contains the all-good and all-bad policies and has attainable true-return range $[0,2H\eprm]$. Therefore, for every $c>0$,
\begin{equation}
\Fpi(\varepsilon^{(c)})=\operatorname{span}_{\pi\in\Pi}\left\{\frac{H\eprm}{c}-J_\omega(\pi)\right\}=2H\eprm.
\end{equation}
Taking the infimum gives $\Fpiord=2H\eprm$. Corollary~\ref{cor:scale_invariance}, feasibility of $c=1$, and feasibility of the zero potential yield
\begin{equation}
H\eprm=\frac12\Fpiord\le\ebarord\le\ebarsh\le\ebar=H\eprm.
\end{equation}
Thus all inequalities are equalities, so $\ebarord=\ebarsh=\ebar=H\eprm$ and positive scale optimization does not improve the certificate in this construction.

\end{proof}

\section{Hybrid Policy Learning}
\label{app:combined_feedback}

\subsection{Hybrid Reward Objectives}
\label{app:hybrid_objectives}

\begin{proof}[Proof of Corollary~\ref{cor:hybrid}]
The assumed $\zeta$-optimality and $\pistar\in\Pi$ imply
\begin{align}
J_\lambda(\pihat_\lambda)
&\ge\sup_{\pi\in\Pi}J_\lambda(\pi)-\zeta
\ge J_\lambda(\pistar)-\zeta,
\end{align}
and hence
\begin{equation}
J_\lambda(\pistar)-J_\lambda(\pihat_\lambda)\le\zeta.
\label{eq:app_hybrid_gap}
\end{equation}
Substituting $J_\lambda(\pi)=J(\pi)+\lambda\mathcal E(\pi)$ for both policies and rearranging gives
\begin{align}
J(\pistar)-J(\pihat_\lambda)
&=J_\lambda(\pistar)-J_\lambda(\pihat_\lambda)
+\lambda\big[\mathcal E(\pihat_\lambda)-\mathcal E(\pistar)\big].
\label{eq:app_hybrid_decomposition}
\end{align}
Both policies belong to $\Pi$, so Definition~\ref{def:floor_span} gives
$\mathcal E(\pihat_\lambda)-\mathcal E(\pistar)\le\Fpi(\varepsilon)$. Combining this inequality with~\eqref{eq:app_hybrid_gap} and~\eqref{eq:app_hybrid_decomposition}, and using $\lambda\ge0$, yields
\begin{equation}
J(\pistar)-J(\pihat_\lambda)
\le\zeta+\lambda\Fpi(\varepsilon).
\end{equation}
Proposition~\ref{prop:span_geometry} gives $\Fpi(\varepsilon)\le2\ebarsh$. Multiplication by $\lambda\ge0$ preserves this inequality and proves the second bound in~\eqref{eq:hybrid}.
\end{proof}

\subsection{Finite-Budget Hybrid Learning}
\label{app:hybrid_learning}

We now analyze an empirical hybrid objective on the unknown-dynamics family in Section~\ref{sec:learning_dynamics}. The learner receives the fixed PRM preferences $z$ and terminal outcomes from the same $n\ge1$ training trajectories. It knows the public parameters $m,k,\alpha,\gamma$ and samples actions independently and uniformly at every decision block. It computes
\begin{equation}
S_j=\sum_{i=1}^n v_{ij}(2Y_i-1),
\qquad
\widehat\theta_j=\operatorname{sign}\!\left(\sum_{i=1}^n x_{ij}v_{ij}\right),
\label{eq:hybrid_statistics}
\end{equation}
and selects
\begin{equation}
\widehat x_j^{\rm hyb}=\widehat\theta_j\operatorname{sign}(S_j+t_{\rm prm}z_j),
\qquad
t_{\rm prm}=\frac{\log((m-k)/k)}{\log((1/2+\alpha)/(1/2-\alpha))}.
\label{eq:hybrid_estimator}
\end{equation}
All sign ties use independent uniform randomization. The rule keeps the PRM preference at block $j$ when $z_jS_j>-t_{\rm prm}$ and reverses it when $z_jS_j<-t_{\rm prm}$. The threshold follows from a likelihood-ratio comparison of the outcome distributions for correct and incorrect PRM preferences, weighted by $1-k/m$ and $k/m$, respectively; see the proof of Proposition~\ref{prop:hybrid_learning}.

The statistic $S_j/(2n)$ is an unbiased estimate of the true reward coefficient $\alpha\omega_j$. The PRM supplies the coefficient $\alpha z_j$. Set
\begin{equation}
\lambda_n=\frac{t_{\rm prm}}{2n\alpha+t_{\rm prm}}.
\label{eq:hybrid_weight}
\end{equation}
Their weighted estimate satisfies
\begin{equation}
(1-\lambda_n)\frac{S_j}{2n}+\lambda_n\alpha z_j
=\frac{\alpha}{2n\alpha+t_{\rm prm}}(S_j+t_{\rm prm}z_j).
\label{eq:hybrid_empirical_coefficient}
\end{equation}
Under the estimated transition model $\widehat P(v_j=v\mid x_j=x)=1/2+\gamma\widehat\theta_jxv$, each action in~\eqref{eq:hybrid_estimator} maximizes the expected reward with this coefficient. Thus the rule optimizes an empirical version of~\eqref{eq:hybrid_objective}. The weight $\lambda_n$ decreases with the training budget, so outcome evidence gradually replaces the initial PRM preference.

\begin{algorithm}[htbp]
\caption{PRM-guided hybrid learning}
\label{alg:hybrid_learning}
\begin{algorithmic}[1]
\Require PRM preferences $z$; public parameters $m,k,\alpha$; budget $n\ge1$.
\State Collect $n$ trajectories and terminal outcomes with independent uniform actions at each block.
\State Set $t_{\rm prm}=\log((m-k)/k)/\log((1/2+\alpha)/(1/2-\alpha))$.
\State Use independent uniform randomization for all sign ties.
\For{each block $j=1,\ldots,m$}
  \State Compute $S_j=\sum_{i=1}^n v_{ij}(2Y_i-1)$ and $\widehat\theta_j=\operatorname{sign}(\sum_{i=1}^n x_{ij}v_{ij})$.
  \State Set $\widehat x_j^{\rm hyb}=\widehat\theta_j\operatorname{sign}(S_j+t_{\rm prm}z_j)$.
\EndFor
\State \Return The policy with decision actions $\widehat x_j^{\rm hyb}$.
\end{algorithmic}
\end{algorithm}

To state the exact risk, write $\varrho=k/m$ and let
\begin{equation}
f_n^\pm(b)=\Pr\!\left[\operatorname{Bin}(n,1/2\pm\alpha)=b\right],
\qquad
e_n^{\rm hyb}=\sum_{b=0}^n\min\{(1-\varrho)f_n^+(b),\varrho f_n^-(b)\}.
\label{eq:hybrid_reward_error}
\end{equation}
The quantity $e_n^{\rm hyb}$ is the mean probability of an incorrect reward preference across the $m$ blocks. We retain $p_n=p_n(\alpha)$, $q_n=p_n(\gamma)$, $s_n=1-2q_n$, and $D_n=4m\alpha\gamma q_n$ from Appendix~\ref{app:learning_process_risk}.

\begin{proposition}[Finite-budget hybrid improvement]
\label{prop:hybrid_learning}
Under the parameter conditions of Theorem~\ref{thm:learning_dynamics}, fix any task $(\theta,\omega,z)$ and an integer $n\ge1$. Let $R_{\rm hyb}^{\rm dyn}(n;\alpha,\gamma)$ be the expected regret of~\eqref{eq:hybrid_estimator} under the sampling procedure above. Then
\begin{equation}
\begin{aligned}
e_n^{\rm hyb}&\le\min\{k/m,p_n\},\\
R_{\rm hyb}^{\rm dyn}(n;\alpha,\gamma)
&=D_n+4s_nm\alpha\gamma e_n^{\rm hyb}\\
&\le\min\{\mathcal R_{\proc}^{\rm dyn}(n;\alpha,\gamma),
R_{\rm mom}^{\rm dyn}(n;\alpha,\gamma)\}.
\end{aligned}
\label{eq:hybrid_exact_risk}
\end{equation}
The last inequality is strict for $n>t_{\rm prm}$. The outcome comparator is the moment estimator in~\eqref{eq:learning_outcome_exact}; the process comparator is the majority estimator that attains~\eqref{eq:learning_process_exact}.
\end{proposition}

\begin{proof}
Fix a block $j$. Equation~\eqref{eq:learning_factorization} makes $v_i$ uniform on $\{-1,+1\}^m$ and gives
\[
\E[v_{ij}(2Y_i-1)]
=2\alpha\E[v_{ij}\langle\omega,v_i\rangle]
=2\alpha\omega_j.
\]
Since $v_{ij}(2Y_i-1)$ is a sign, $z_jv_{ij}(2Y_i-1)=1$ has probability $1/2+\alpha$ when $z_j=\omega_j$ and $1/2-\alpha$ when $z_j=-\omega_j$. The count $B_j=(n+z_jS_j)/2$ therefore has mass function $f_n^+$ or $f_n^-$, respectively.

Every fixed task has $m-k$ correct PRM preferences and $k$ incorrect ones. After averaging the preference error over blocks, a rule that keeps $z_j$ at count $b$ contributes $\varrho f_n^-(b)$, while a rule that reverses it contributes $(1-\varrho)f_n^+(b)$. These weights follow from the fixed counts of the two types of blocks. For $\kappa_\alpha=(1/2+\alpha)/(1/2-\alpha)>1$, the likelihood ratio is
\[
\frac{f_n^+(b)}{f_n^-(b)}=\kappa_\alpha^{2b-n}.
\]
The smaller contribution comes from keeping $z_j$ exactly when $2b-n\ge-t_{\rm prm}$, with either decision optimal at equality. Hence~\eqref{eq:hybrid_estimator} has mean preference error $e_n^{\rm hyb}$. The rule that always keeps $z_j$ has mean error $\varrho$, and the rule that uses $\operatorname{sign}(S_j)$ has mean error $p_n$. The pointwise minimum in~\eqref{eq:hybrid_reward_error} cannot exceed the error of either rule, which proves the first inequality in~\eqref{eq:hybrid_exact_risk}.

Equation~\eqref{eq:learning_factorization} also makes the transition statistics independent of all $(v_i,Y_i)$. With independent tie randomization, the transition error at each block is independent of the reward-preference error. If the latter has probability $a_j$, the action error has probability $q_n(1-a_j)+(1-q_n)a_j=q_n+s_na_j$. Each wrong action costs $4\alpha\gamma$, and $\sum_j a_j=me_n^{\rm hyb}$. The expected regret is therefore $D_n+4s_nm\alpha\gamma e_n^{\rm hyb}$. Substituting $e_n^{\rm hyb}\le\varrho$ and $e_n^{\rm hyb}\le p_n$ gives the two comparisons.

For strictness relative to process learning, suppose $n>t_{\rm prm}$. At $b=0$, the weighted error contribution of reversing the PRM preference is strictly smaller than that of retaining it. Both binomial laws assign positive mass to this event, so $e_n^{\rm hyb}<\varrho$.

For the outcome comparison, the parameter conditions imply
\[
\frac{1-\varrho}{\varrho}\ge3,
\qquad
1<\kappa_\alpha\le\frac{9}{7},
\qquad
t_{\rm prm}>1.
\]
If $n$ is even, $b=n/2$ has positive mass under both laws. At this count, the hybrid rule keeps $z_j$ and has smaller weighted error than the uniform tie rule of the outcome estimator. If $n$ is odd, the count $b=(n-1)/2$ gives $z_jS_j=-1$. Since $t_{\rm prm}>1$, the hybrid rule again keeps $z_j$, while the outcome estimator reverses it and incurs strictly larger weighted error. Thus $e_n^{\rm hyb}<p_n$ for every $n\ge1$. Finally, $\gamma>0$ implies $q_n<1/2$ and hence $s_n>0$. Both regret comparisons are strict when $n>t_{\rm prm}$.
\end{proof}

\section{Experimental Details and Additional Results}
\label{app:experiments_all}

\subsection{Experimental Details}
\label{app:control_details}

\subsubsection{Effect of PRM Accuracy}
\label{app:control_prm_accuracy}

We use the family in~\eqref{eq:informative_chain} with $H=32$, $\alpha=1/128$, and one true sign vector $\omega$ drawn using seed $20260911$. A random permutation of the stages determines the PRM errors: the model with $k$ errors flips the first $k$ coordinates in this permutation. The true rewards, transitions, and outcome distribution are identical across $k\in\{1,2,4,8\}$, and each PRM remains fixed during training.

For each of $512$ independent runs, we sample actions uniformly and generate terminal outcomes from the Bernoulli model. All four PRM comparisons use the same training data. We evaluate $65$ logarithmically spaced sample sizes from $16$ to $32{,}768$, rounding to integers and removing duplicates. At sample size $n$, the moment estimator uses the first $n$ observations and breaks ties independently and uniformly at random. We compute the regret of the learned policy from the known task parameters. Variation across runs comes from the sampled training data and random tie breaking.

At each sample size, we report the mean and sample standard deviation of regret across the $512$ runs. We estimate the number of training trajectories needed for mean outcome regret to fall below process regret by locating the first such sample size and interpolating linearly in log sample size between adjacent measurements. We compute the standard deviation of this estimate from $2{,}000$ bootstrap resamples with seed $20260924$. Each resample retains the measurements of each selected run at all sample sizes and for all PRMs. Table~\ref{tab:fixed_task_controls} reports this bootstrap standard deviation and the first integer sample size at which expected outcome regret is strictly below process regret.

\begin{table}[htbp]
\centering
\begin{tabular}{rrrrr}
\toprule
$k$ & Process regret & Theory & Estimate & Std. \\
\midrule
1 & 0.015625 & 14,211 & 14,372 & 276 \\
2 & 0.031250 & 9,639 & 9,676 & 165 \\
4 & 0.062500 & 5,421 & 5,564 & 118 \\
8 & 0.125000 & 1,863 & 1,840 & 51 \\
\bottomrule
\end{tabular}
\caption{Effect of PRM accuracy on a fixed true task. The theory and estimate columns give the number of training trajectories needed for outcome regret to fall below process regret. The last column reports the standard deviation of the bootstrap estimates.}
\label{tab:fixed_task_controls}
\end{table}

\subsubsection{Effect of Horizon Length}
\label{app:control_horizon}

For each $H\in\{8,16,32,64\}$, set $k=H/8$ and $\alpha_0=1/(4H)$. At every sample size, we consider the same range $0<\alpha\le\alpha_0$, with process minimax regret $b=2k\alpha_0=1/16$. The maximum expected regret of the moment estimator over this range and the outcome minimax lower bound are
\[
U_H(n)=\max_{0<\alpha\le\alpha_0}2H\alpha p_n(\alpha),
\qquad
L_H(n)=\max_{0<\alpha\le\alpha_0}
\frac{27}{32}H\alpha e^{-64n\alpha^2/3}.
\]
For fixed $n$, both objectives extend continuously to $\alpha=0$ with value zero. To compute each maximum, we evaluate the objective on a logarithmic grid of $\alpha$, refine the search near the best grid point by bounded one-dimensional optimization, and retain the largest value found. The bounds satisfy $L_H(n)\le\mathcal R_{\out}^{\le\alpha_0}(n)\le U_H(n)$.

The theoretical curves use $45$ logarithmically spaced values of the scaled sample size $nb^2/H^2$ between $0.001$ and $0.3$, with $n$ rounded to an integer. We run the experiment at scaled sample sizes $0.005$, $0.015$, $0.03$, and $0.08$. At each sample size, we find the value of $\alpha$ that maximizes expected regret, then generate $256$ independent training datasets at that value. Each horizon uses a fixed true sign vector, and seed $20260912$ determines the task instances and training data. Table~\ref{tab:envelope_controls} reports the first sample size at which $U_H(n)$ falls below $b$.

\begin{table}[htbp]
\centering
\begin{tabular}{rrr}
\toprule
$H$ & $k$ & Training trajectories \\
\midrule
8 & 1 & 473 \\
16 & 2 & 1,893 \\
32 & 4 & 7,573 \\
64 & 8 & 30,293 \\
\bottomrule
\end{tabular}
\caption{Training trajectories needed for the maximum expected regret of the moment estimator to fall below $b$, with $b=1/16$ and $k/H=1/8$.}
\label{tab:envelope_controls}
\end{table}

\subsubsection{Learning with Unknown Dynamics}
\label{app:control_unknown_dynamics}

We use the $H=2m$ family from Section~\ref{sec:learning_dynamics} with $m=8$, $k=1$, $\gamma=1/4$, and $\alpha=1/256$. The vectors $\theta$, $\omega$, and $z$ are drawn once using seed $20260913$ and then kept fixed. The process learner receives $z$ and estimates $\theta$ from the observed transitions. The outcome learner uses transitions and terminal outcomes to estimate $\theta$ and $\omega$. Both learners use the same trajectories, generated with uniform actions and independent transition draws at every block.

We perform $512$ independent runs at $60$ sample sizes, obtained by rounding $65$ logarithmically spaced values from $1$ to $65{,}536$ and removing duplicates. The transition estimator uses $\operatorname{sign}\sum_i x_{ij}v_{ij}$, and the reward estimator uses $\operatorname{sign}\sum_i v_{ij}(2Y_i-1)$. Ties are broken independently and uniformly at random. We compute the regret of each learned policy from the known task parameters. The limiting process regret is $b_\alpha=1/256$. We report the sample standard deviation of regret across the runs. The estimated sample requirement is the point at which the mean difference between outcome and process regret becomes negative, with interpolation in log sample size. Figure~\ref{fig:selected_experiments}(d) compares the experimental means with the expected regrets in~\eqref{eq:learning_process_exact} and~\eqref{eq:learning_outcome_exact}.

\begin{figure}[htbp]
\centering
\begin{tikzpicture}
\pgfplotstableread{
scaled_n mean std lower upper exact
0.00390625 3.671875 1.4422171179348093 2.2296578820651907 5.1140921179348098 3.625
0.0078125 3.705078125 1.3795166322660377 2.3255614927339625 5.0845947572660375 3.625
0.01171875 3.443359375 1.3273853630005203 2.1159740119994797 4.7707447380005199 3.4404296875
0.015625 3.33203125 1.3901770906773809 1.9418541593226191 4.7222083406773807 3.4404296875000009
0.01953125 3.216796875 1.3292844527455945 1.8875124222544055 4.5460813277455943 3.3041648864746094
0.0234375 3.298828125 1.380092807845944 1.918735317154056 4.6789209328459442 3.3041648864746094
0.02734375 3.109375 1.3270297011704937 1.7823452988295063 4.4364047011704937 3.1923851668834686
0.03515625 3.029296875 1.3378141377165829 1.6914827372834171 4.3671110127165829 3.0961061505950056
0.04296875 2.951171875 1.3474476102534343 1.6037242647465657 4.2986194852534343 3.0108089596019454
0.05078125 2.904296875 1.4323017664057123 1.4719951085942877 4.3365986414057121 2.9338415724168012
0.06640625 2.73046875 1.3277150210431898 1.4027537289568102 4.0581837710431898 2.7985631919236127
0.08203125 2.642578125 1.314968615457405 1.327609509542595 3.957546740457405 2.6817565559498653
0.1015625 2.556640625 1.2325950080083576 1.3240456169916424 3.7892356330083574 2.5786833060850487
0.125 2.435546875 1.1619144123026592 1.2736324626973408 3.597461287302659 2.4435953049720647
0.15625 2.333984375 1.1084876881344226 1.2254966868655774 3.4424720631344226 2.2907814328151632
0.19140625 2.103515625 1.0921474491276386 1.0113681758723614 3.1956630741276388 2.131796232613536
0.23828125 1.970703125 1.0695579009448628 0.9011452240551372 3.0402610259448628 1.9751140073757223
0.296875 1.83984375 0.98408787125752362 0.85575587874247638 2.8239316212575236 1.826571457743086
0.37109375 1.67578125 0.89811684644205048 0.77766440355794952 2.5738980964420506 1.6601712064910266
0.45703125 1.544921875 0.81445694257055101 0.73046493242944899 2.3593788175705512 1.5211900476780504
0.5703125 1.392578125 0.69114018061905858 0.70143794438094142 2.0837183056190587 1.3902751317968811
0.70703125 1.28515625 0.59080890434060052 0.69434734565939948 1.8759651543406006 1.2727024370872599
0.87890625 1.1796875 0.48352252409908952 0.69616497590091053 1.6632100240990895 1.178499298149343
1.08984375 1.115234375 0.38106137661735118 0.73417299838264882 1.4962957516173512 1.1077104373102173
1.35546875 1.0625 0.30648566654327813 0.75601433345672187 1.3689856665432782 1.0579515955450587
1.68359375 1.01953125 0.22471851276748547 0.79481273723251455 1.2442497627674856 1.0274174383288699
2.08984375 1.005859375 0.098743791451885943 0.90711558354811406 1.1046031664518861 1.0110525824237588
2.59375 1 0.062561124708985436 0.93743887529101455 1.0625611247089854 1.003681380221044
3.22265625 1 0 1 1 1.0009343325099931
4 1 0 1 1 1.0001785040745712
}\strengthXVIData
\pgfplotstableread{
scaled_n mean std lower upper exact
0.015625 3.3046875 1.3823522523259992 1.9223352476740008 4.6870397523259992 3.25
0.03125 3.23828125 1.3741602577189915 1.8641209922810085 4.6124415077189918 3.25
0.046875 2.99609375 1.3197225791468374 1.6763711708531626 4.3158163291468377 2.8984375
0.0625 2.955078125 1.3092825277702524 1.6457955972297476 4.264360652770252 2.8984375
0.078125 2.65234375 1.3108886063873484 1.3414551436126516 3.9632323563873486 2.6512451171875
0.09375 2.595703125 1.2708615710720772 1.3248415539279228 3.8665646960720772 2.6512451171874996
0.109375 2.4609375 1.2221206025279534 1.2388168974720466 3.6830581025279532 2.4581260681152344
0.125 2.408203125 1.2320615365688388 1.1761415884311612 3.640264661568839 2.4581260681152344
0.15625 2.33203125 1.1997673351582465 1.1322639148417535 3.5317985851582465 2.2997080981731415
0.171875 2.19921875 1.1240823067238574 1.0751364432761426 3.3233010567238574 2.166042936034501
0.203125 2.103515625 1.1134418631137624 0.99007376188623764 3.2169574881137626 2.0511744373216061
0.25 1.955078125 1.0726695459206423 0.88240857907935766 3.0277476709206423 1.9511773067456493
0.296875 1.791015625 0.93070967165172758 0.86030595334827242 2.7217252966517274 1.78547161246237
0.359375 1.708984375 0.87991134568887996 0.82907302931112004 2.5888957206888801 1.6541440644653143
0.421875 1.5625 0.79381168188769424 0.76868831811230576 2.3563116818876941 1.5481914740598262
0.5 1.45703125 0.75470434264955044 0.70232690735044956 2.2117355926495503 1.461630281868918
0.59375 1.392578125 0.67393722505662612 0.71864089994337388 2.0665153500566262 1.3592510547208256
0.703125 1.271484375 0.57553458834173543 0.69594978665826457 1.8470189633417355 1.2597377159862597
0.84375 1.181640625 0.4848132407687083 0.69682738423129176 1.6664538657687082 1.1893957398100716
1 1.12109375 0.3968865806822347 0.7242071693177653 1.5179803306822346 1.1287640872923921
1.1875 1.080078125 0.31813053750673614 0.76194758749326386 1.398208662506736 1.0818430149094009
1.421875 1.0546875 0.23603355594138026 0.8186539440586198 1.2907210559413802 1.0452801069621827
1.6875 1.03515625 0.19468066833229539 0.84047558166770464 1.2298369183322955 1.025313048034465
2 1.01953125 0.15199062374520977 0.86754062625479023 1.1715218737452098 1.0123685652433818
2.375 1.005859375 0.076396610038929821 0.92946276496107016 1.0822559850389297 1.0052989091912838
2.828125 1 0 1 1 1.0018609895295996
3.359375 1 0 1 1 1.0005758584311784
4 1 0 1 1 1.0001467377249071
}\strengthVIIIData
\pgfplotstableread{
scaled_n mean std lower upper exact
0.0625 2.53125 1.2366706139616965 1.2945793860383035 3.7679206139616968 2.5
0.125 2.59375 1.2350871682239866 1.3586628317760134 3.8288371682239868 2.5
0.1875 2.04296875 1.0422152827965614 1.0007534672034386 3.0851840327965614 1.9375
0.25 1.9375 1.0241697510963039 0.91333024890369607 2.9616697510963039 1.9375000000000002
0.3125 1.642578125 0.9504266184687451 0.6921515065312549 2.5930047434687449 1.62109375
0.375 1.666015625 0.86900157735090222 0.79701404764909778 2.5350172023509021 1.6210937499999998
0.4375 1.455078125 0.79006402781852914 0.66501409718147086 2.2451421528185289 1.42333984375
0.5 1.45703125 0.76500602750141977 0.69202522249858023 2.2220372775014199 1.42333984375
0.5625 1.326171875 0.62015921330996038 0.70601266169003962 1.9463310883099605 1.2935638427734375
0.625 1.3125 0.63183638794788433 0.68066361205211567 1.9443363879478843 1.2935638427734375
0.75 1.22265625 0.52083251793804408 0.70182373206195592 1.743488767938044 1.2059650421142578
0.8125 1.185546875 0.46264162558938027 0.72290524941061973 1.6481885005893804 1.1457408666610718
0.9375 1.1328125 0.42653831188634078 0.70627418811365916 1.5593508118863408 1.1037990301847458
1.0625 1.103515625 0.36882866337316572 0.73468696162683433 1.4723442883731657 1.0743086764123291
1.25 1.064453125 0.29633457738081748 0.76811854761918252 1.3607877023808175 1.0534196758235339
1.4375 1.033203125 0.21867572823560866 0.81452739676439134 1.2518788532356087 1.0278810922911816
1.625 1.0234375 0.16385014154568228 0.85958735845431766 1.1872876415456823 1.020222688413206
1.8125 1.015625 0.12414088329035519 0.89148411670964478 1.1397658832903552 1.0107055699264531
2.0625 1.005859375 0.076396610038929821 0.92946276496107016 1.0822559850389297 1.0057057599737029
2.375 1.001953125 0.044194173824159223 0.95775895117584076 1.0461472988241591 1.0030573981868838
2.6875 1 0 1 1 1.0012088652823428
3.0625 1 0 1 1 1.0004816048698011
3.5 1 0 1 1 1.0001930171419982
4 1 0 1 1 1.0000574557643944
}\strengthIVData
\begin{axis}[experiment axis,height=3.45cm,width=0.65\linewidth,
  title={Effect of transition strength},xmode=log,
  xlabel={Scaled sample size $n\gamma^2$},ylabel={Process regret / $b_\alpha$},
  xmin=0.003,xmax=5,ymin=0.5,ymax=5.4,
  xtick={0.01,0.1,1},ytick={1,2,3,4,5},
  legend style={draw=black!65,line width=0.45pt,fill=white,fill opacity=0.96,
    text opacity=1,inner sep=2pt},legend pos=north east]
\addplot[draw=none,name path=strength16Lower,forget plot]
  table[x=scaled_n,y=lower] {\strengthXVIData};
\addplot[draw=none,name path=strength16Upper,forget plot]
  table[x=scaled_n,y=upper] {\strengthXVIData};
\addplot[draw=none,fill=expBlue,fill opacity=0.14,forget plot]
  fill between[of=strength16Lower and strength16Upper];
\addplot[draw=none,name path=strength8Lower,forget plot]
  table[x=scaled_n,y=lower] {\strengthVIIIData};
\addplot[draw=none,name path=strength8Upper,forget plot]
  table[x=scaled_n,y=upper] {\strengthVIIIData};
\addplot[draw=none,fill=expOrange,fill opacity=0.14,forget plot]
  fill between[of=strength8Lower and strength8Upper];
\addplot[draw=none,name path=strength4Lower,forget plot]
  table[x=scaled_n,y=lower] {\strengthIVData};
\addplot[draw=none,name path=strength4Upper,forget plot]
  table[x=scaled_n,y=upper] {\strengthIVData};
\addplot[draw=none,fill=expGreen,fill opacity=0.14,forget plot]
  fill between[of=strength4Lower and strength4Upper];
\addplot[expBlue,solid] table[x=scaled_n,y=exact] {\strengthXVIData};
\addlegendentry{$\gamma=1/16$}
\addplot[expBlue,only marks,mark=*,mark repeat=4,forget plot]
  table[x=scaled_n,y=mean] {\strengthXVIData};
\addplot[expOrange,dashed] table[x=scaled_n,y=exact] {\strengthVIIIData};
\addlegendentry{$\gamma=1/8$}
\addplot[expOrange,only marks,mark=square*,mark repeat=4,forget plot]
  table[x=scaled_n,y=mean] {\strengthVIIIData};
\addplot[expGreen,dashdotted] table[x=scaled_n,y=exact] {\strengthIVData};
\addlegendentry{$\gamma=1/4$}
\addplot[expGreen,only marks,mark=triangle*,mark repeat=4,forget plot]
  table[x=scaled_n,y=mean] {\strengthIVData};
\end{axis}
\end{tikzpicture}
\caption{Effect of transition strength on process regret. Lines show expected regret, markers show means across $512$ independent runs, and shading shows the mean $\pm$ one standard deviation across runs.}
\label{fig:learning_details}
\end{figure}
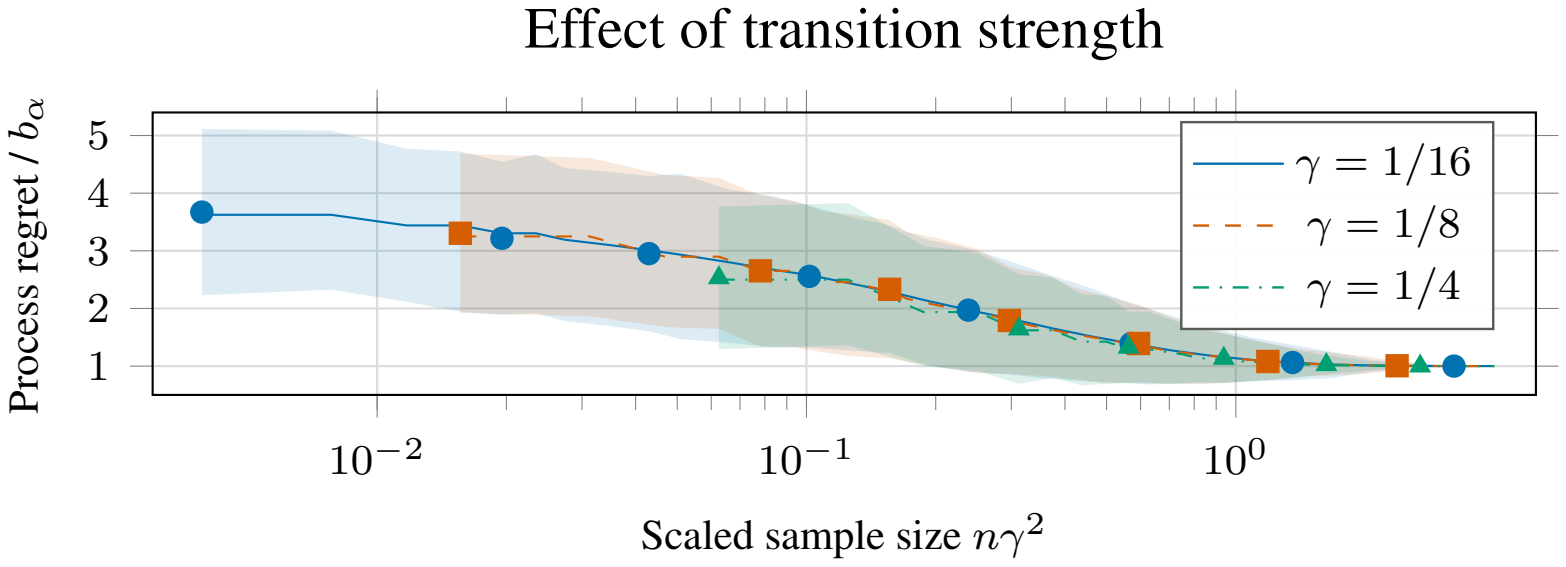

To examine how transition strength affects learning, we fix $\alpha=1/1024$ and vary $\gamma\in\{1/16,1/8,1/4\}$. For each value, we perform $512$ independent runs at logarithmically spaced sample sizes up to $4/\gamma^2$, using the same fixed sign vectors. Figure~\ref{fig:learning_details} plots process regret divided by $b_\alpha$ against $n\gamma^2$ and compares it with the expected regret formula. As the transition estimates improve, process regret approaches the limit set by the PRM errors.

\subsubsection{Hybrid Reward Learning}
\label{app:control_hybrid_learning}

We evaluate the hybrid estimator in~\eqref{eq:hybrid_estimator} on the same fixed task as Appendix~\ref{app:control_unknown_dynamics}, with $m=8$, $k=1$, $\alpha=1/256$, and $\gamma=1/4$. We generate $2{,}048$ independent training runs using seed $20260925$ and evaluate budgets $n\in\{4096,8192,16384,32768,65536\}$. Within each run, the three methods use the same trajectory prefixes. Each method uses $n$ rollouts in total, and the hybrid method receives both the fixed PRM and the observed outcomes.

The process baseline estimates transition signs and follows the PRM preferences. The outcome baseline estimates both transition signs and reward preferences from its observations. The hybrid estimator uses the same transition estimate and applies the threshold $t_{\rm prm}=124.5357157611$, which follows directly from the public task parameters. We select each policy using only its permitted observations and compute true regret from the fixed environment after training.

\begin{figure}[htbp]
\centering
\begin{tikzpicture}
\pgfplotstableread{
N process_mean process_std process_exact outcome_mean outcome_std outcome_exact joint_mean joint_std joint_exact
4096 0.00390625 0 0.00390625 0.00969696044921875 0.0050839471929036324 0.0096420498937633062 0.0038318634033203125 0.0012871499795225284 0.0038143483251450688
8192 0.00390625 0 0.00390625 0.0076274871826171875 0.0047949807304907138 0.0074922941640879299 0.0034618377685546875 0.0022020237200686653 0.0034318652179727085
16384 0.00390625 0 0.00390625 0.00498199462890625 0.0040575836503665566 0.0049579766818366629 0.0026397705078125 0.0025564144323774549 0.0025740200203696138
32768 0.00390625 0 0.00390625 0.0024127960205078125 0.0028812009601895355 0.0024577506229109241 0.00140380859375 0.0021662021401950269 0.0013992539018504767
65536 0.00390625 0 0.00390625 0.0006847381591796875 0.0015733154935656662 0.00071090300532004966 0.0004405975341796875 0.0012657985951382068 0.00043054670734426071
}\hybridLearningData
\begin{axis}[experiment axis,width=0.68\linewidth,height=3.7cm,
  xmode=log,log basis x=2,xmin=3600,xmax=75000,ymin=-0.0015,ymax=0.016,
  xlabel={Training trajectories $n$},ylabel={Mean regret},
  xtick={4096,8192,16384,32768,65536},
  xticklabels={$2^{12}$,$2^{13}$,$2^{14}$,$2^{15}$,$2^{16}$},
  ytick={0,0.004,0.008,0.012,0.016},
  yticklabel style={/pgf/number format/fixed,/pgf/number format/precision=3},
  legend style={draw=black!65,line width=0.45pt,fill=white,fill opacity=0.96,
    text opacity=1,inner sep=2pt},legend pos=north east]
\addplot[expOrange,dashed] table[x=N,y=process_exact] {\hybridLearningData};
\addlegendentry{Process}
\addplot[expOrange,mark=square*,forget plot,experiment interval]
  table[x=N,y=process_mean,y error=process_std] {\hybridLearningData};
\addplot[expBlue,solid] table[x=N,y=outcome_exact] {\hybridLearningData};
\addlegendentry{Outcome}
\addplot[expBlue,mark=*,forget plot,experiment interval]
  table[x=N,y=outcome_mean,y error=outcome_std] {\hybridLearningData};
\addplot[expGreen,dashdotted] table[x=N,y=joint_exact] {\hybridLearningData};
\addlegendentry{Hybrid}
\addplot[expGreen,mark=triangle*,forget plot,experiment interval]
  table[x=N,y=joint_mean,y error=joint_std] {\hybridLearningData};
\end{axis}
\end{tikzpicture}
\caption{Hybrid learning on the fixed unknown-dynamics task. All methods receive the same total training budget. Lines give exact expected regret, and markers give means across $2{,}048$ independent runs with error bars of one standard deviation. The hybrid rule uses the fixed PRM and outcome statistics from the same trajectories.}
\label{fig:hybrid_learning}
\end{figure}
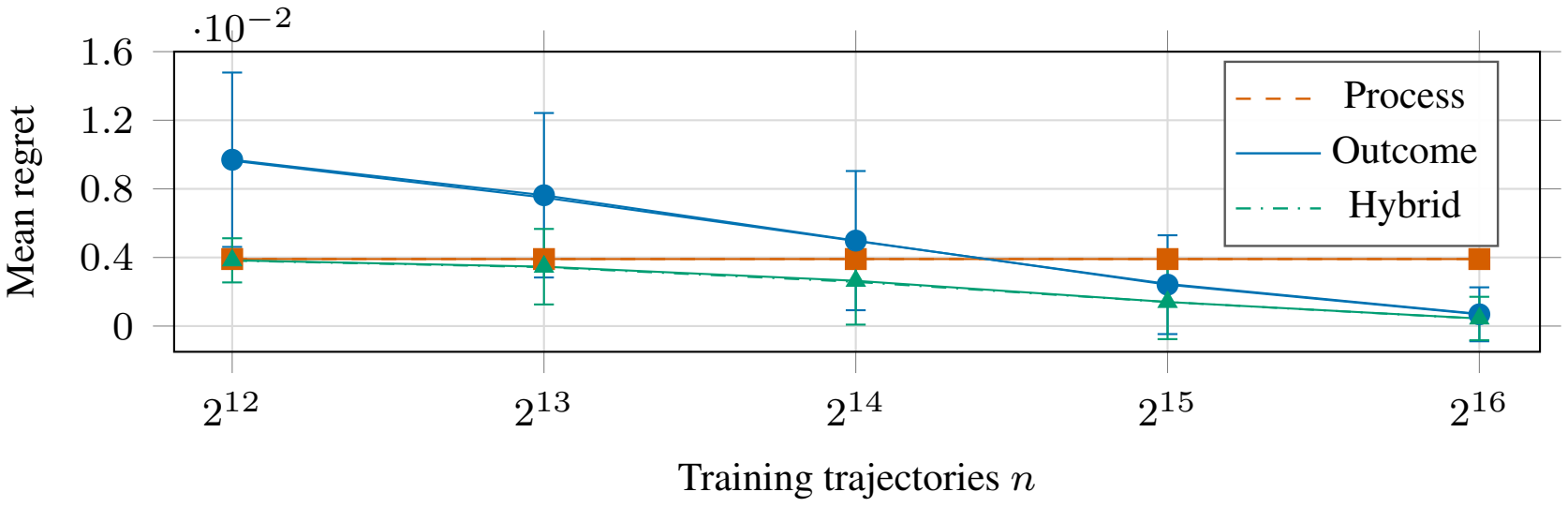

Figure~\ref{fig:hybrid_learning} compares the empirical means with the exact expected regrets in~\eqref{eq:learning_process_exact},~\eqref{eq:learning_outcome_exact}, and~\eqref{eq:hybrid_exact_risk}. Each error bar shows one sample standard deviation across independent runs. We also compute the regret difference between the hybrid method and each baseline within every run. These paired differences have negative means at all five budgets. At $n=32{,}768$, the hybrid mean regret is $0.001404$, compared with $0.003906$ for process and $0.002413$ for outcome.

\subsection{Effect of Potential Shaping}
\label{app:additional_shaping}

We add the same reward to both actions at each step and measure the change in reward error and regret.

The action-independent chain has $H=16$, true rewards $(1.5e_0,0)$, and base errors $(-e_0,+e_0)$, with $e_0=0.001$. The PRM rewards $(0.5e_0,e_0)$ favor the suboptimal action. We add $c_\Phi e_0$ to both actions for $c_\Phi\in\{0,1,2,4,8,16,32\}$ through the potential $\Phi_h=-(H-h+1)c_\Phi e_0$. The difference between the action errors stays at $2e_0$, so the shaping-corrected residual remains $e_0$ per step. All true and PRM trajectory returns lie in $[0,1]$; their maxima are $0.024$ and $0.528$, respectively.

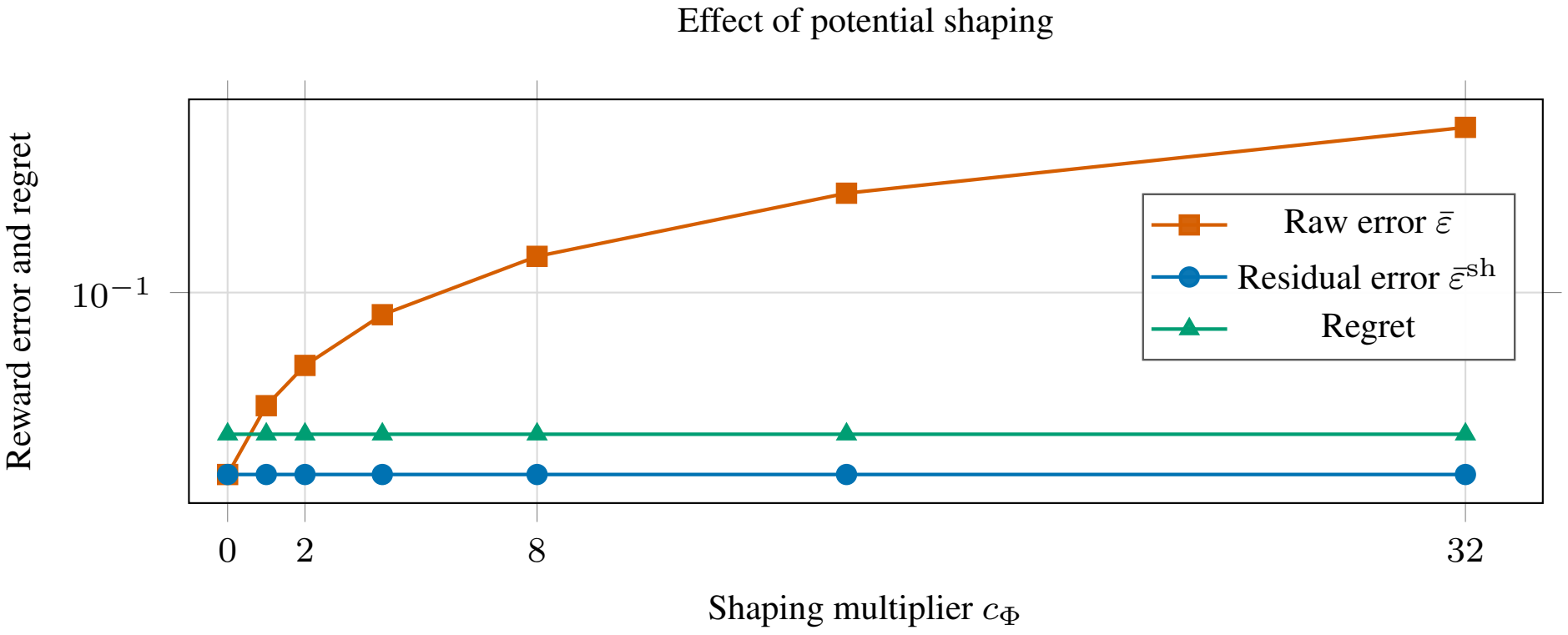
\begin{figure}[htbp]
\centering
\begin{tikzpicture}[baseline=(current bounding box.north)]
\begin{semilogyaxis}[
  experiment axis,
  scale only axis,width=0.65\linewidth,height=3.2cm,
  title={Effect of potential shaping},
  title style={font=\scriptsize,at={(axis description cs:0.5,1.04)},anchor=south},
  xlabel={Shaping multiplier $c_\Phi$},
  ylabel={Reward error and regret},
  label style={font=\scriptsize},tick label style={font=\scriptsize},
  xmin=-1,xmax=34,ymin=0.012,ymax=0.7,
  xtick={0,2,8,32},grid=major,
  legend style={draw=black!65,line width=0.45pt,fill=white,fill opacity=0.96,text opacity=1,
    inner sep=1.5pt,
    at={(0.98,0.56)},anchor=east}]
\addplot[expOrange,thick,mark=square*] coordinates {
  (0,0.016) (1,0.032) (2,0.048) (4,0.080)
  (8,0.144) (16,0.272) (32,0.528)};
\addlegendentry{Raw error $\ebar$}
\addplot[expBlue,thick,mark=*] coordinates {
  (0,0.016) (1,0.016) (2,0.016) (4,0.016)
  (8,0.016) (16,0.016) (32,0.016)};
\addlegendentry{Residual error $\ebarsh$}
\addplot[expGreen,thick,mark=triangle*] coordinates {
  (0,0.024) (1,0.024) (2,0.024) (4,0.024)
  (8,0.024) (16,0.024) (32,0.024)};
\addlegendentry{Regret}
\end{semilogyaxis}
\end{tikzpicture}
\caption{Effect of a common potential shaping shift on reward error and policy regret. The raw error increases, while the shaping-corrected residual and regret remain unchanged.}
\label{fig:shaping_control}
\end{figure}

Raw reward error increases from $0.016$ to $0.528$, while the residual and regret remain at $0.016$ and $0.024$, respectively (Figure~\ref{fig:shaping_control}). Removing the base error gives zero regret at every shaping multiplier. The common reward shift changes the raw error but preserves the preferred action, so both regret and the residual remain constant. Appendix~\ref{app:random_mdp} compares the regret bounds on randomly generated MDPs.

\subsection{Regret Bounds on Random MDPs}
\label{app:random_mdp}

We compare the regret bounds on $512$ randomly generated finite-horizon MDPs with $H=5$, $|\cS|=6$, and $|\cA|=3$, using seed $20260925$. For each instance, the initial distribution and the transition rows at stages $h<H$ are independent $\operatorname{Dirichlet}(1)$ draws. The final transition leads to a fixed terminal state. We generate each true reward entry as $(0.45+0.10X)/H$, with independent $X\sim\operatorname{Beta}(2,2)$.

We draw a noise level $\nu\sim\operatorname{Unif}[0.0075/H,0.04/H]$ and sample $\xi_h(s,a)\sim\operatorname{Unif}[-\nu,\nu]$ independently. For the shaping component, the potential scale $s_\Phi$ is log-uniform on $[0.005/H,0.15/H]$, and $\Phi_h(s)\sim\operatorname{Unif}[-s_\Phi,s_\Phi]$ independently, with $\Phi_{H+1}=0$. The PRM is $\hat r=r^\star+\xi+g^\Phi$, with the two error components sampled independently. These ranges place each true reward in $[0.45/H,0.55/H]$ and each PRM reward in $[0.11/H,0.89/H]$. Every trajectory therefore has a cumulative true reward in $[0.45,0.55]$ and a cumulative PRM reward in $[0.11,0.89]$.

\begin{figure}[htpb]
\centering
\begin{tikzpicture}[baseline=(current bounding box.north)]
\begin{axis}[
  experiment axis,
  scale only axis,width=0.65\linewidth,height=3.2cm,
  title={Correlation with regret},
  title style={font=\scriptsize,at={(axis description cs:0.5,1.04)},anchor=south},
  ylabel={Spearman correlation},
  label style={font=\scriptsize},tick label style={font=\scriptsize},
  ybar,bar width=20pt,xmin=0.5,xmax=3.5,ymin=0,ymax=0.9,
  xtick={1,2,3},xticklabels={$2\ebar$,$2\ebarsh$,$\Fpi$},
  ytick={0,0.2,0.4,0.6,0.8},xmajorgrids=false,
  nodes near coords,nodes near coords style={font=\scriptsize,text=expGray,
    /pgf/number format/fixed,/pgf/number format/precision=3}]
\addplot[fill=expOrange!80,draw=expOrange,bar shift=0pt] coordinates {(1,0.143211)};
\addplot[fill=expBlue!80,draw=expBlue,bar shift=0pt] coordinates {(2,0.847698)};
\addplot[fill=expGreen!80,draw=expGreen,bar shift=0pt] coordinates {(3,0.853487)};
\end{axis}
\end{tikzpicture}
\caption{Spearman correlation between each regret bound and policy regret across $512$ randomly generated MDPs. The bounds account for raw reward error ($2\ebar$), potential shaping ($2\ebarsh$), or policy occupancies ($\Fpi$).}
\label{fig:random_mdp}
\end{figure}
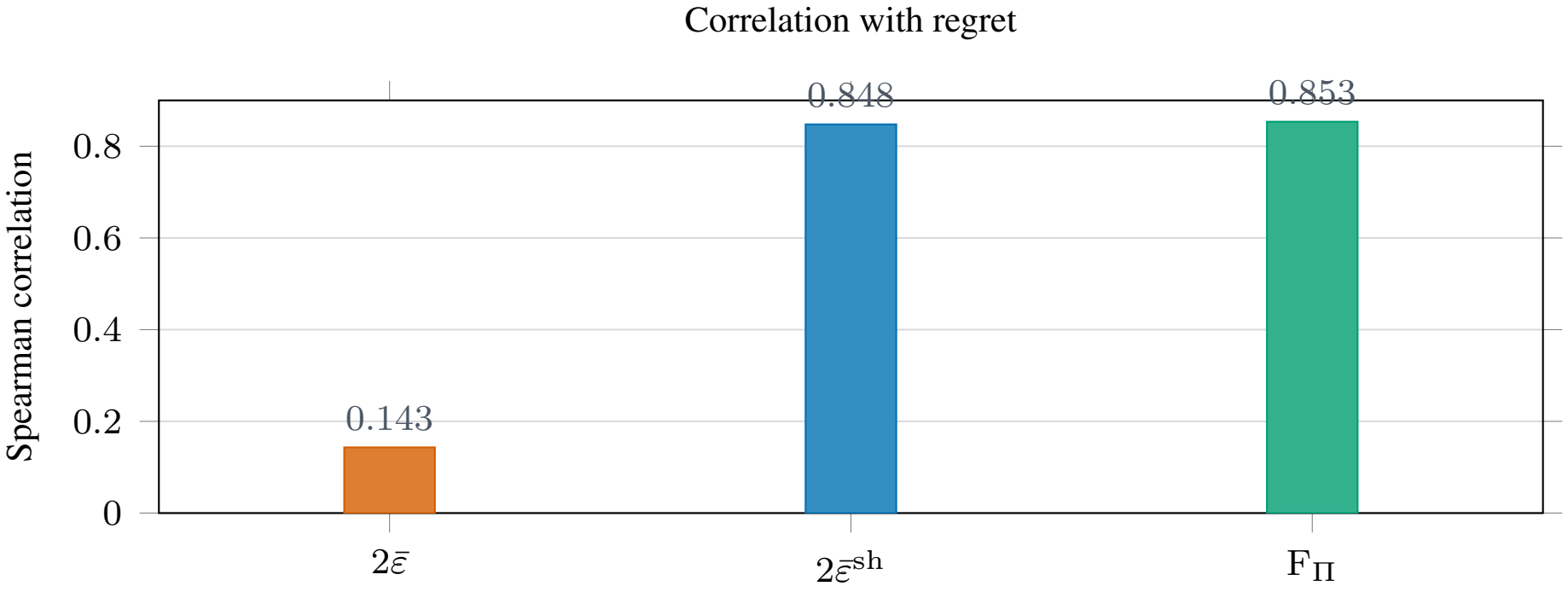

For the full Markov policy class, we use backward induction to compute the optimal policies under the true and PRM rewards, together with $\Fpi(\varepsilon)=\max_\pi J^\varepsilon(\pi)+\max_\pi J^{-\varepsilon}(\pi)$. The linear program in~\eqref{eq:residual_lp} gives $\ebarsh$. We compare regret, $L=J(\pistar)-J(\pihat)$, with the raw-error bound $2\ebar$, the shaping-corrected bound $2\ebarsh$, and the error span $\Fpi(\varepsilon)$. All $512$ instances satisfy $L\le\Fpi(\varepsilon)\le2\ebarsh\le2\ebar$.

Spearman correlations with regret are $0.143$ for the raw-error bound, $0.848$ for the shaping-corrected bound, and $0.853$ for the error span (Figure~\ref{fig:random_mdp}). Removing potential shaping accounts for most of the increase in correlation; using policy occupancies gives a smaller further increase.


\subsection{Exact Policy-Comparison Certificates}
\label{app:exact_policy_certificates}

We use the same $512$ random MDPs, full Markov policy class, and saved reward tables as above. For each instance, we solve the primal problem in~\eqref{eq:comparison_primal} and the dual problem in~\eqref{eq:comparison_dual} at four tolerances, $\zeta/\Delta_\Pi(\hat r)\in\{0,0.05,0.10,0.20\}$. The primal LP optimizes the true-return loss over two occupancy measures subject to the PRM comparison constraint. The dual LP optimizes over the nonnegative multiplier $t$ and the two finite-horizon value-function potentials. We include $t=0$, so the computation also covers a minimizing sequence whose corresponding positive PRM scale tends to infinity.

For each tolerance, we compare $\mathcal B_\Pi(\zeta)$ with four bounds: $\zeta+2\bar{\varepsilon}$, $\zeta+2\bar{\varepsilon}^{\mathrm{sh}}$, the fixed-scale span bound $\zeta+\Fpi(\hat r-r^\star)$, and the return-span-normalized bound. We clip every bound at the true-return span before comparing them. The best standard bound is the minimum of these four values. The exact certificate is smaller than the best standard bound on all $512$ instances at every tolerance. The mean reduction is $5.9\%$, $6.8\%$, $7.8\%$, and $9.5\%$ at the four tolerances, respectively. The maximum absolute difference between the primal and dual values over all $2{,}048$ settings is $1.02\times10^{-9}$.

\end{document}